\pdfoutput=1
\documentclass{article}

\usepackage{microtype}
\usepackage{graphicx}
\usepackage{subcaption}
\usepackage{booktabs}
\usepackage{hyperref}

\PassOptionsToPackage{noend}{algorithmic}
\usepackage[preprint]{icml2027}

\usepackage{xurl}

\usepackage{amsmath}
\usepackage{amssymb}
\usepackage{mathtools}
\usepackage{amsthm}
\usepackage{algorithm}
\usepackage{algorithmic}
\usepackage[capitalize,noabbrev]{cleveref}
\usepackage{tikz}  \usetikzlibrary{arrows.meta, positioning, fit, calc}

\theoremstyle{plain}

\theoremstyle{definition}

\theoremstyle{remark}

\usepackage[disable]{todonotes}

\newcommand{\method}{SphereSplint}

\DeclareMathOperator*{\argmin}{arg\,min}
\DeclareMathOperator{\Mean}{mean}
\DeclareMathOperator{\Enc}{Enc}
\DeclareMathOperator{\Dec}{Dec}
\DeclareMathOperator{\LPIPS}{LPIPS}

\newcommand{\nside}{N_{\mathrm{side}}}
\newcommand{\Id}{\mathrm{Id}}
\newcommand{\xh}{\hat x_0}
\newcommand{\eh}{\hat\varepsilon}
 
\icmltitlerunning{SphereSplint: Fuse the Signal, Not the Noise}

\begin{document}

\twocolumn[
\icmltitle{SphereSplint: Fuse the Signal, Not the Noise,\texorpdfstring{\\}{}
    for 360\textdegree{} Panorama Generation}

  \begin{icmlauthorlist}
    \icmlauthor{Mathis Koroglu}{obvious,isir}
    \icmlauthor{Hugo Caselles-Dupr\'e}{obvious}
    \icmlauthor{Matthieu Cord}{isir,valeo}
  \end{icmlauthorlist}
  \icmlaffiliation{obvious}{Obvious Research, Paris, France}
  \icmlaffiliation{isir}{Sorbonne Universit\'e, CNRS, ISIR, F-75005 Paris, France}
  \icmlaffiliation{valeo}{Valeo.ai, Paris, France}
  \icmlcorrespondingauthor{Mathis Koroglu}{mathis.koroglu@sorbonne-universite.fr}

  \icmlkeywords{Diffusion models, Flow matching, Panorama generation, Video generation, Training-free sampling, Sphere}

  \vskip 0.3in

\begin{center}
    \captionsetup{type=figure}
    \setlength{\tabcolsep}{1pt}
    \begin{tabular}{@{}ccccc@{}}
      {\begin{tabular}[b]{@{}c@{}}\includegraphics[width=0.196\textwidth]{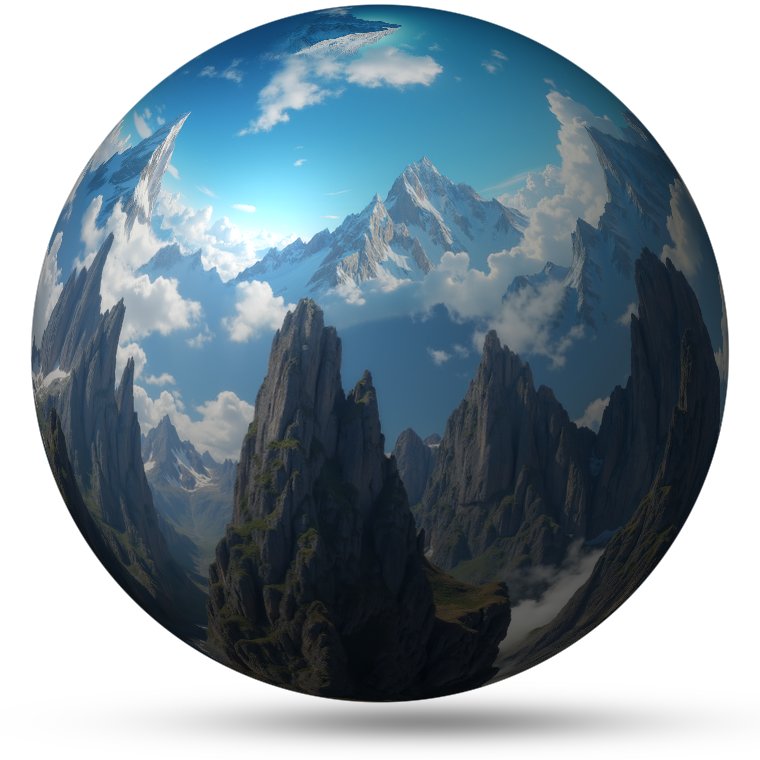}\\ \includegraphics[width=0.196\textwidth]{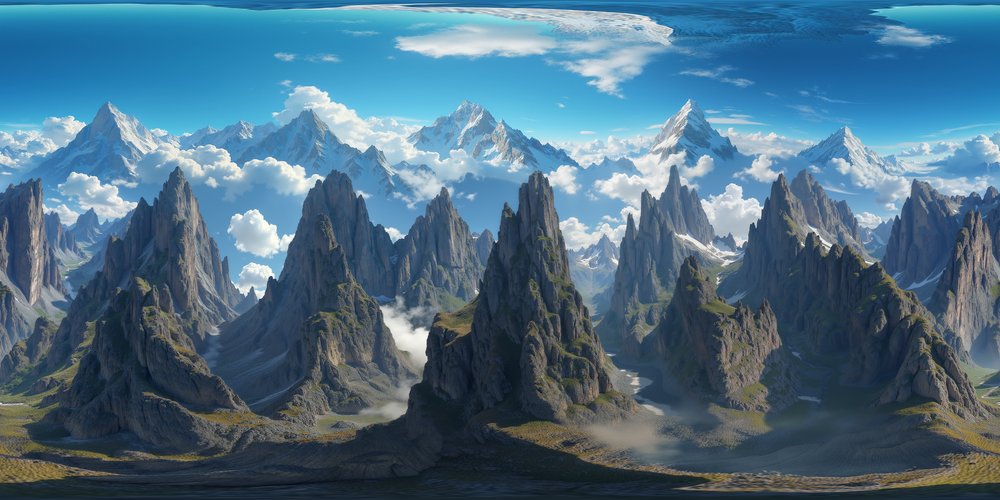}\end{tabular}} & {\begin{tabular}[b]{@{}c@{}}\includegraphics[width=0.196\textwidth]{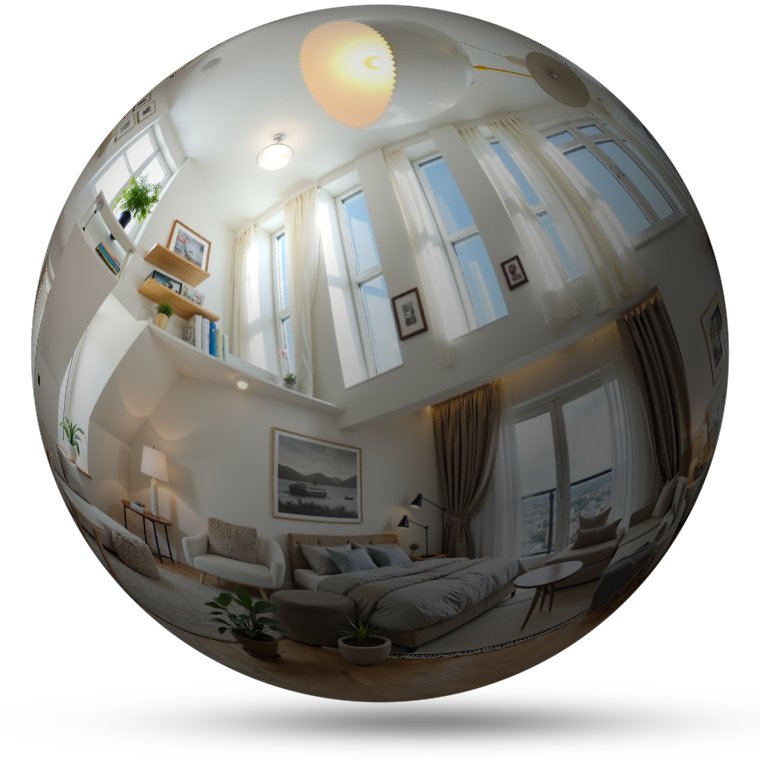}\\ \includegraphics[width=0.196\textwidth]{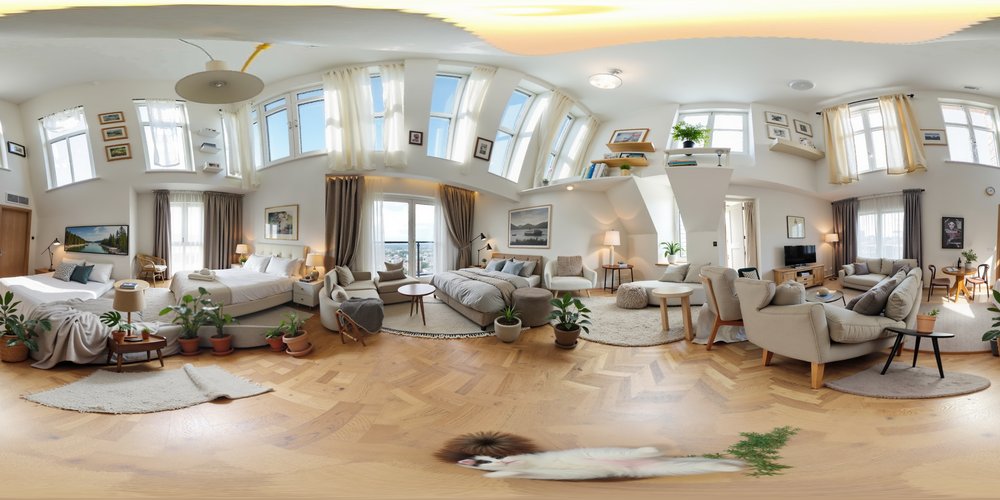}\end{tabular}} & {\begin{tabular}[b]{@{}c@{}}\includegraphics[width=0.196\textwidth]{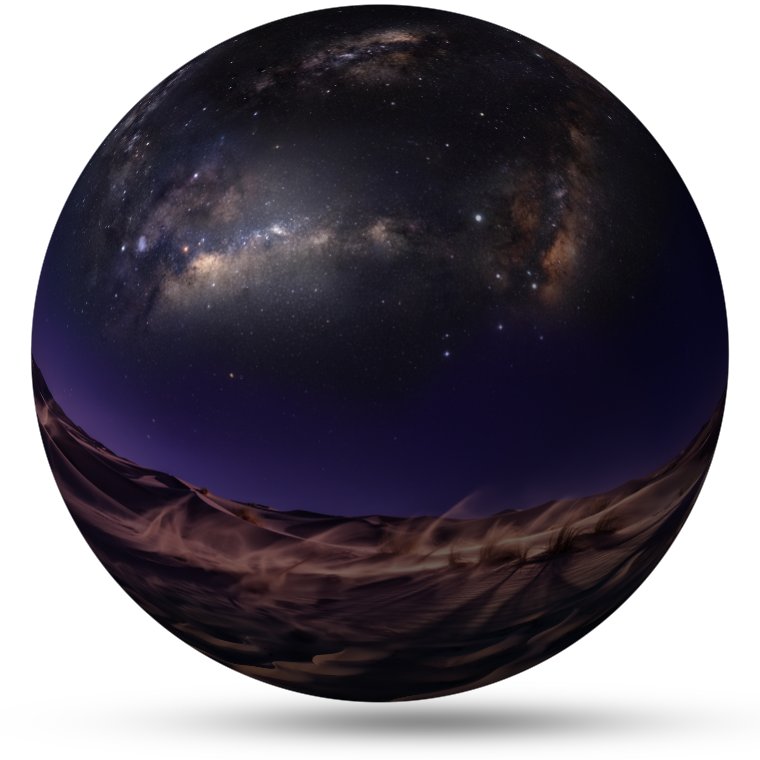}\\ \includegraphics[width=0.196\textwidth]{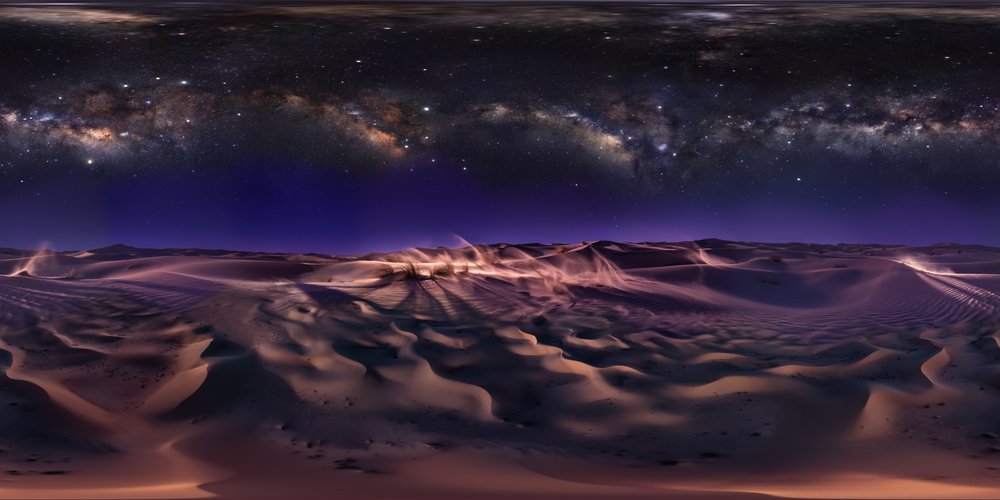}\end{tabular}} & {\begin{tabular}[b]{@{}c@{}}\includegraphics[width=0.196\textwidth]{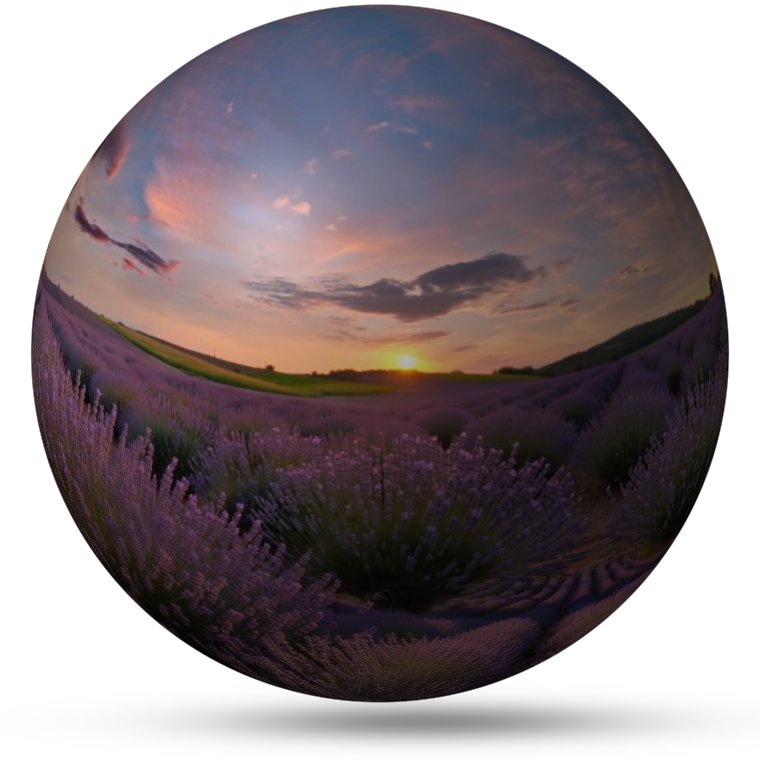}\\ \includegraphics[width=0.196\textwidth]{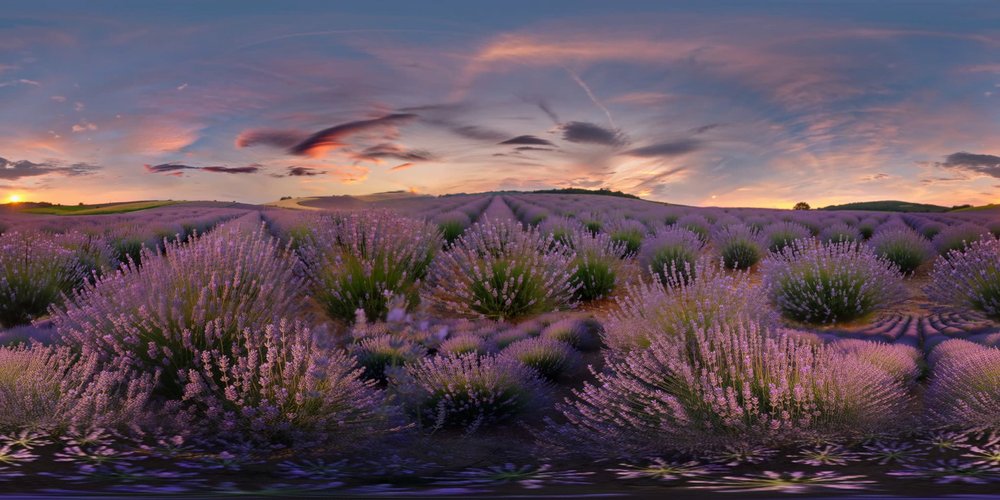}\end{tabular}}
        & {\begin{tabular}[b]{@{}c@{}}\includegraphics[width=0.196\textwidth]{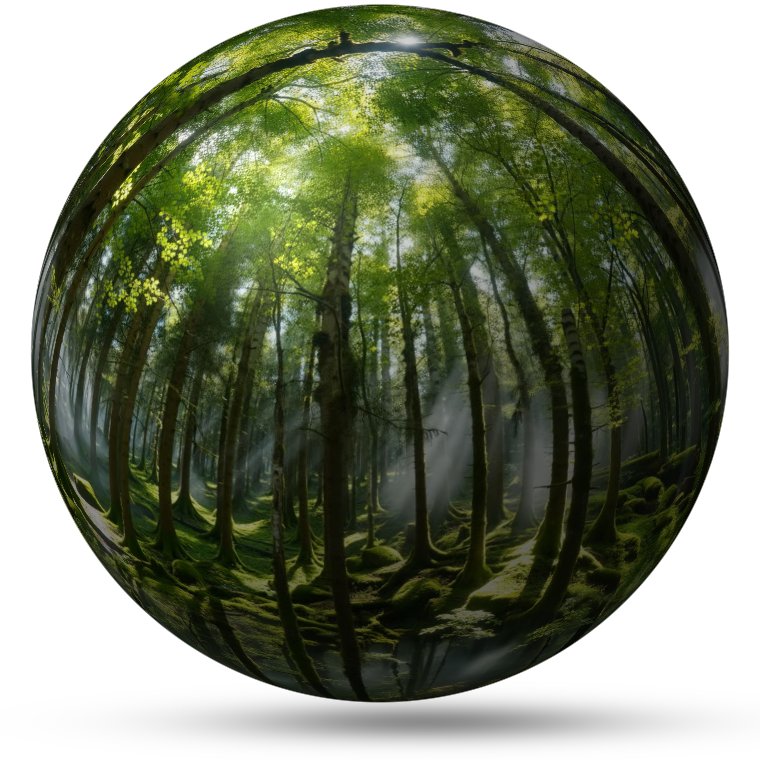}\\ \includegraphics[width=0.196\textwidth]{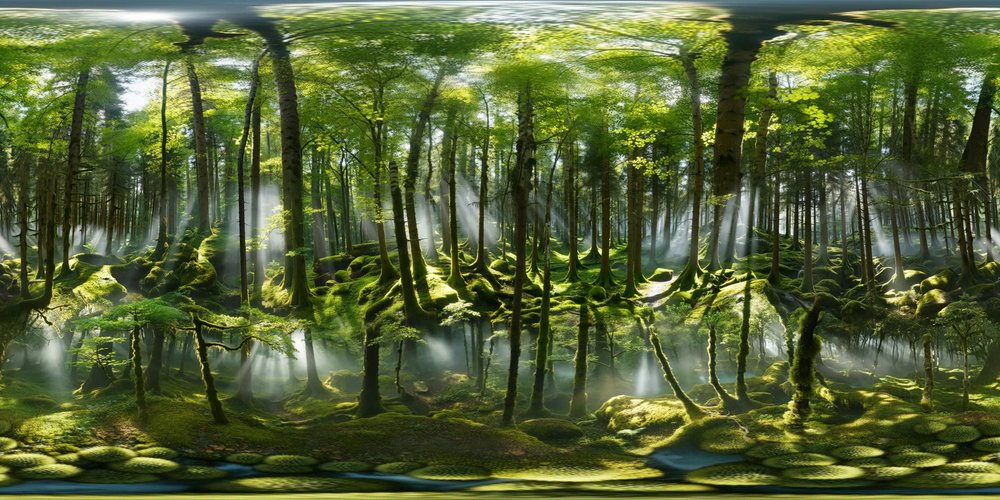}\end{tabular}} \\
      \footnotesize FLUX.1 & \footnotesize FLUX.1 & \footnotesize FLUX.2 & \footnotesize Wan 2.2 T2V, video
        & \footnotesize Wan 2.2 T2V, video
    \end{tabular}
    \caption{\method{} generates $360^\circ$ panoramas and panoramic videos with a frozen diffusion model.
      Each panorama is shown on a shaded sphere, seen from outside, and unrolled as an equirectangular image; the last two are frames of videos generated from text.
      Each prompt describes the sphere band by band, from the zenith to the nadir: rocky mountains, an apartment, a desert under the Milky Way, a lavender field at dusk and a forest seen from within.}
    \label{fig:teaser}
  \end{center}
\vskip 0.26in
]

\printAffiliationsAndNotice{}

\begin{abstract}
  Training-free methods generate $360^\circ$ panoramas with a frozen diffusion model: they denoise overlapping perspective views of the sphere and fuse them at every step.
  Two operations of this loop damage what the model receives: averaging views whose noises differ leaves less noise than the model expects, and interpolating latents blurs them a little more at every step.
  \method{} keeps the diffusion model and its autoencoder frozen and splits its state on the sphere into a signal and a noise: only the clean estimates of the views are fused, and every view draws its noise from one shared white field, so that each view receives exactly white noise and overlapping pixels share the noise of their common area.
  A memory term, which we derive, carries a part of the gap between the signal of each view and its clean estimate to the next step, as a step of the model's own sampler does.
  Plain interpolation is replaced by a linear resampler of latents, the only trained part, trained once per autoencoder without the diffusion model.
  On the 20 prompt sets of SphereDiff, with FLUX.1 and FLUX.2, \method{} agrees better with the prompts than SphereDiff, LF-MD and DynamicScaler, and with Wan 2.2 it generates panoramic videos.
\end{abstract}
 \section{Introduction}
\label{sec:intro}

A $360^\circ$ panorama shows a scene in every direction at once; it is the format of virtual reality, immersive video and environment maps.
Diffusion models, however, are trained on perspective images and videos, and panoramic data are scarce, for videos even more than for images.
Training-free methods avoid the need for such data: they cover the sphere with a \emph{rig} of overlapping perspective views, pinhole cameras at its centre, which a frozen model denoises, and make the views agree during sampling \citep{yeo2025stochsync,hayakawa2026linear,park2026spherediff,liu2025dynamicscaler}, as MultiDiffusion \citep{bartal2023multidiffusion} does for the overlapping windows of a flat canvas.

At every step, these methods \textbf{resample} the views from a common field on the sphere, denoise them, and \textbf{fuse} them back into the field.
Both operations damage what the model receives at the next step.
\begin{itemize}
  \item \textbf{Noise.} Fusion averages the views.
    Where their noises differ, as they do once a noisy field is interpolated or a view draws its own noise, the average holds less noise than their noise level indicates, and the model receives states that it was never trained on (\cref{sec:problem}).
  \item \textbf{Signal.} Resampling interpolates, and interpolation blurs; moreover, latents do not resample as images do \citep{kouzelis2025eqvae,razin2026lua}.
    Every view is resampled at every step, so the loss compounds over the generation.
\end{itemize}

\begin{figure*}[t]
  \centering
  \colorlet{learnedop}{red!75!black}
  \colorlet{fixedop}{blue!70!black}
  \begin{tikzpicture}[x=1cm, y=1cm, >={Stealth[length=2.2mm]}, font=\footnotesize,
      img/.style={inner sep=0pt, outer sep=1pt},
      lab/.style={align=center, inner sep=1pt},
      flow/.style={->, thick, draw=black!75}]
\node[img] (X) at (1.5, 0.1) {\includegraphics[width=2.0cm]{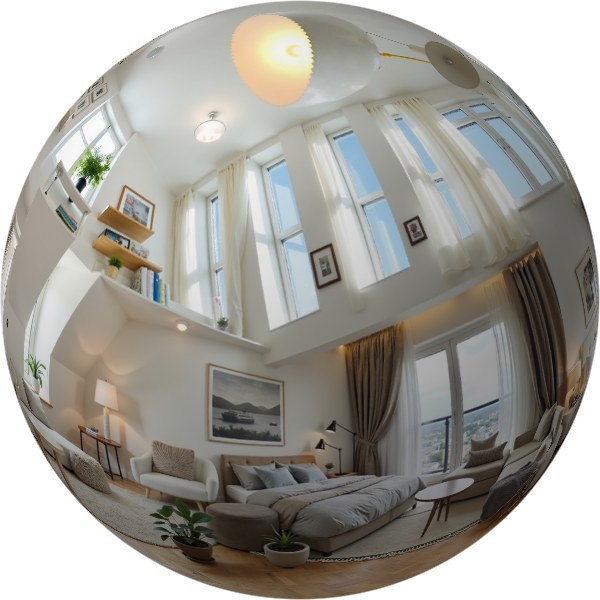}};
    \node[img] (E) at (0.8, -1.85) {\includegraphics[width=1.0cm]{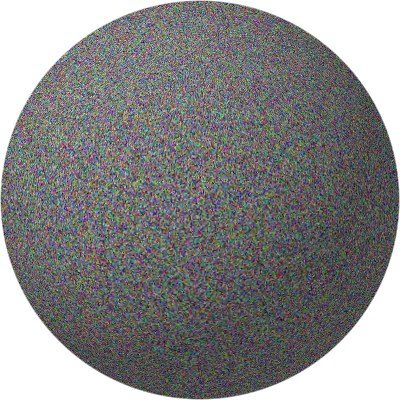}};
    \node[img] (C) at (2.2, -1.85) {\includegraphics[width=1.0cm]{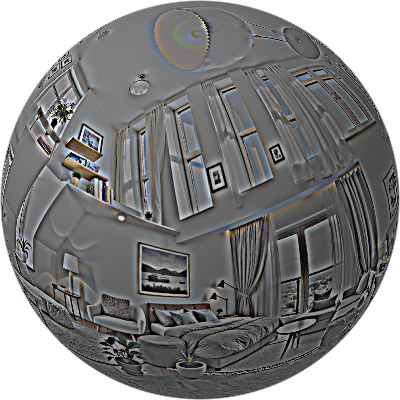}};
    \node[lab, below=0pt of X.south] (Xl) {signal $X$ (lattice)};
    \node[lab, below=0pt of E.south] (El) {noise $E$};
    \node[lab, below=0pt of C.south] (Cl) {memory $C$};
    \node[draw=black!50, dashed, rounded corners, inner sep=3pt, fit=(X) (Xl) (E) (C) (El) (Cl)] (state) {};
    \node[lab, below=1pt of state.south] {state on the sphere};

\node[draw=learnedop, fill=learnedop!8, rounded corners, minimum width=1.55cm, minimum height=1.0cm, lab,
      font=\scriptsize] (R) at (4.05, 0.7)
      {$\textcolor{learnedop}{S_v} X + \textcolor{fixedop}{A_v} C$\\[1pt] $\textcolor{fixedop}{K_v} E$};
    \node[lab, above=2pt of R.north] {(1) resample};
          \node[img, draw=white, line width=0.6pt] (N1) at (6.05+0, 0.56+0) {\includegraphics[width=1.45cm]{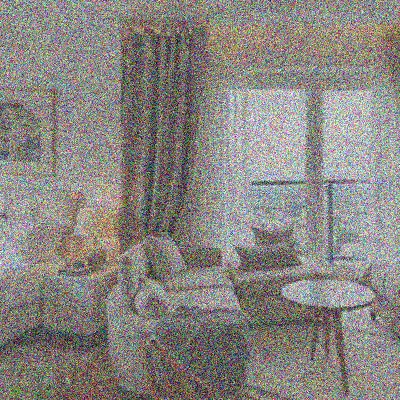}};
      \node[img, draw=white, line width=0.6pt] (K1) at (10.6+0, 0.56+0) {\includegraphics[width=1.45cm]{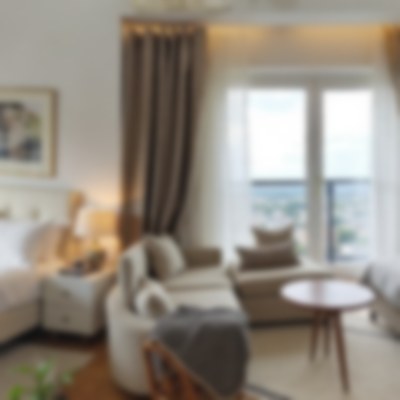}};
    
      \node[img, draw=white, line width=0.6pt] (N2) at (6.05+0.14, 0.56+0.14) {\includegraphics[width=1.45cm]{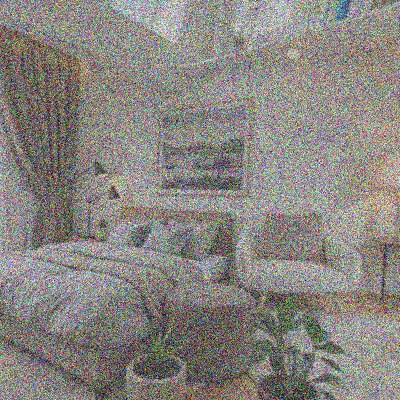}};
      \node[img, draw=white, line width=0.6pt] (K2) at (10.6+0.14, 0.56+0.14) {\includegraphics[width=1.45cm]{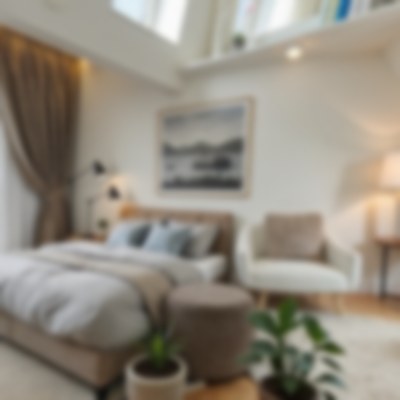}};
    
      \node[img, draw=white, line width=0.6pt] (N3) at (6.05+0.28, 0.56+0.28) {\includegraphics[width=1.45cm]{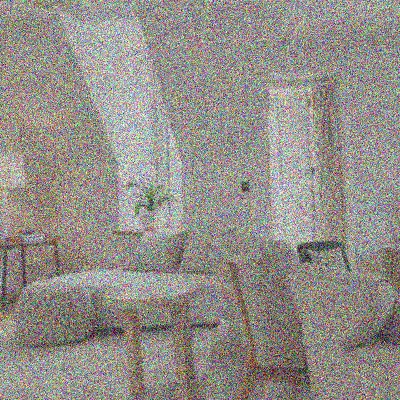}};
      \node[img, draw=white, line width=0.6pt] (K3) at (10.6+0.28, 0.56+0.28) {\includegraphics[width=1.45cm]{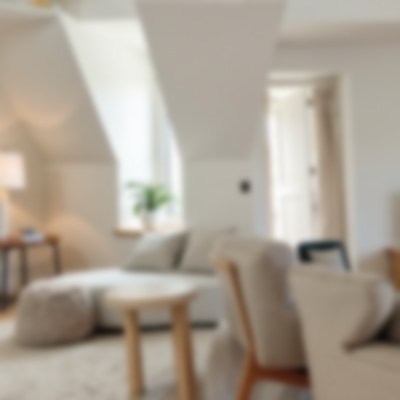}};
    
    \node[lab, anchor=south] at ($(N2.center |- N3.north) + (0, 1pt)$) {noisy views $x_v$};
    \node[lab, anchor=south] at ($(K2.center |- K3.north) + (0, 1pt)$) {clean estimates $\hat x_{0,v}$};
    \node[draw=black!70, fill=black!6, rounded corners, minimum width=1.8cm, minimum height=1.3cm, lab]
      (M) at (8.7, 0.7) {frozen\\diffusion\\model};
    \node[lab, above=2pt of M.north] {(2) denoise};

    \draw[flow] (state.east |- 0, 0.7) -- (R.west);
    \draw[flow] (R.east) -- (N1.west |- 0, 0.7);
    \draw[flow] (N3.east |- 0, 0.7) -- (M.west);
    \draw[flow] (M.east) -- (K1.west |- 0, 0.7);
    \draw[flow, rounded corners=6pt] (K1.south) -- (K1.south |- 0, -0.6)
      -- node[lab, below=2pt] {(3) fuse: least squares with $\textcolor{learnedop}{S_v}$ and $\textcolor{learnedop}{S_v^\top}$}
      (state.east |- 0, -0.6);
    \draw[flow, rounded corners=6pt] (K1.south) -- (K1.south |- 0, -1.85)
      -- node[lab, below=2pt] {(4) update the memory, the noise and the rig} (state.east |- 0, -1.85);

\draw[black!40, dashed] (12.2, -3.0) -- (12.2, 2.1);
    \node[img] (P) at (14.65, 0.7) {\includegraphics[width=4.4cm]{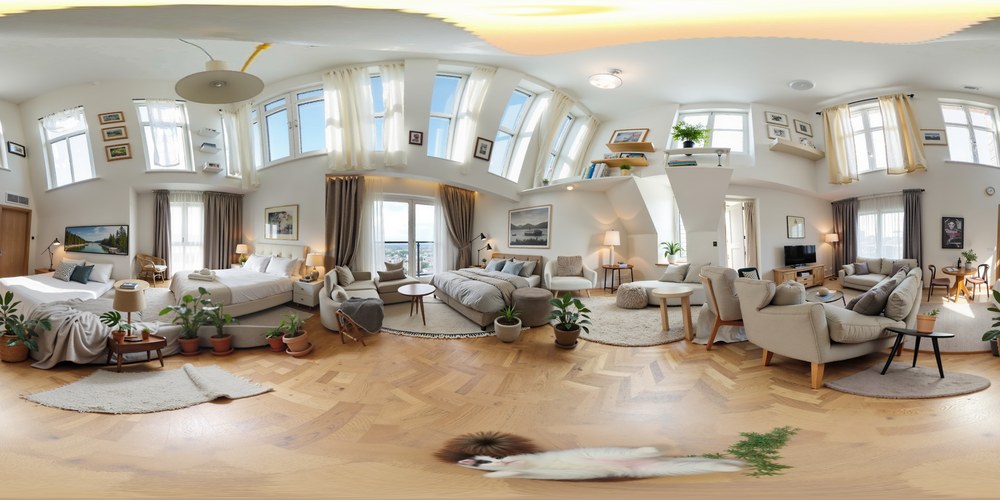}};
    \node[lab, above=3pt of P.north] {after the last step};
    \node[lab, below=3pt of P.south] {each view $S_v X$ decoded,\\ then blended into the panorama};
  \end{tikzpicture}
  \caption{\method{}.
    The state lives on the sphere, and the frozen model denoises flat views.
    One step (left): the resampler computes the noisy views from the state (1), the model denoises them (2), the fusion fits the signal to their clean estimates by least squares (3), and the memory, the noise and, above the freeze level $\sigma^\star$, the rig are updated (4).
    After the last step (right), the views are decoded and blended into the panorama.
    The signal $X$ lives on a lattice of the sphere, the noise $E$ and the memory $C$ on finer cells; the learned resampler $S_v$ (red) and the fixed operators $A_v$ and $K_v$ (blue) carry them into view $v$, whose noisy latent $x_v$ the model turns into a clean estimate $\hat x_{0,v}$; $\sigma_i$ is the noise level at step $i$ (\cref{sec:method}).
    The images illustrate in pixel space a state that holds latents.}
  \label{fig:overview}
\end{figure*}

\method{} addresses each defect with one ingredient (\cref{fig:teaser,fig:overview}).
The first is a \textbf{split state}: the signal and the noise are separate fields on the sphere.
Only the clean estimates of the views are fused, as \citet{kim2024synctweedies} recommend, into a shared signal $X$.
The noise $E$ is neither fused nor interpolated: every view integrates one shared white field over the \emph{footprints} of its latent pixels, the patches of the sphere that they cover \citep{chang2024warped}.
Each view thus receives exactly white noise, and two pixels of overlapping views share the noise of the area common to their footprints.
For an update of this state to reproduce a step of the model's own sampler, the signal needs a second part, which we derive: the \textbf{memory} $C$, a part of the gap between the signal that a view received and the model's clean estimate, carried to the next step.

The second ingredient is a \textbf{learned interpolation}, a resampler made for latents.
It stays linear, so that the fusion, a least-squares fit of the signal to all the views, can apply it and its exact transpose, and its weights depend on the geometry of each view on the sphere, never on the content.
It is the only trained part of \method{}, which is thus training-free with respect to the denoiser: the resampler is trained once per autoencoder, with the diffusion model and the autoencoder frozen, on the task that it meets in a generation, fusing the views and resampling them after the cameras move.
The rig rotates between denoising steps so that the borders of the views leave no seam, and it stops early, once the model no longer regenerates the detail that a move costs.

\paragraph{Contributions.}
Our contributions are:
\begin{itemize}
  \item A split state on the sphere, in which only clean estimates are fused and every view integrates exact white noise from one shared field (\cref{sec:state,sec:intnoise}).
  \item The memory, which makes the update of a view a step of the model's sampler, derived for the DDIM family (\cref{sec:update}).
  \item Cameras that move between steps and stop early, at a noise level set once per model (\cref{sec:cameras}).
  \item A learned linear resampler of latents with an exact transpose, trained once per autoencoder (\cref{sec:learned,sec:training}).
  \item A comparison with four training-free methods on FLUX.1 and FLUX.2, measured on the 20 prompt sets of SphereDiff, and panoramic videos with Wan 2.2 (\cref{sec:experiments}).
\end{itemize}
 \section{Related Work}
\label{sec:related}

\paragraph{Panoramic images and videos.}
Trained generators adapt a model to panoramic data, for images \citep{tang2023mvdiffusion,zhang2024taming,kalischek2025cubediff,capuk2025tandit,feng2026dit360} and for videos \citep{wang2024360dvd,tan2025imagine360,xie2025videopanda,xia2025panowan}; they need data that are scarce, and must be trained again for every model.
Training-free methods instead keep the model frozen and synchronise its views.
MultiDiffusion \citep{bartal2023multidiffusion} and SyncDiffusion \citep{lee2023syncdiffusion} do so for overlapping windows of a flat canvas.
On the sphere, LF-MD \citep{hayakawa2026linear} fuses the views by least squares into an equirectangular latent, SphereDiff \citep{park2026spherediff} keeps a latent on a Fibonacci lattice, for images and videos, and StochSync \citep{yeo2025stochsync} draws fresh noise at every step.
SpotDiffusion \citep{frolov2025spotdiffusion} and, for videos, DynamicScaler \citep{liu2025dynamicscaler} shift their windows between steps.
SyncTweedies \citep{kim2024synctweedies} compares what can be synchronised and finds that clean estimates work best; we follow it for the signal, and keep the noise out of the synchronisation altogether.
SpheRoPE \citep{hirschorn2026spherope} takes another route: it gives a diffusion transformer spherical position encodings and generates the whole equirectangular panorama in one pass, at the native resolution of the model.

\paragraph{Noise and samplers.}
Integral noise is due to \citet{chang2024warped}, who carry a noise along the motion of a video, as do \citet{burgert2025gowiththeflow}.
We use it across space instead of time: it gives the many views of a static sphere one consistent noise.
Our update belongs to the DDIM family \citep{song2021denoising,ho2020denoising}, written for a flow model \citep{lipman2023flow,esser2024scaling} and for a state split into signal and noise, which brings out the memory.
Stopping the cameras relies on a general observation: diffusion models decide coarse scales before fine ones \citep{rissanen2023generative,dieleman2024spectral}.

\paragraph{Resampling latents.}
The latent of a resampled image is not the resampled latent, because autoencoders are not equivariant to scaling and rotation.
EQ-VAE \citep{kouzelis2025eqvae} regularises the autoencoder towards equivariance, and LUA \citep{razin2026lua} trains a network to upscale latents.
We leave the autoencoder as it is and learn the resampling operator itself, in the spirit of spatial transformers \citep{jaderberg2015spatial} and LIIF \citep{chen2021learning}.
Our operator is linear, with weights that depend on the geometry and never on the content, so that the least-squares fusion can apply it and its exact transpose, and it is trained on the task that it meets in a generation.
 \section{Preliminaries}
\label{sec:background}

\subsection{Flow Models and Their Samplers}
\label{sec:flow}

A latent diffusion model \citep{rombach2022latent} generates a latent, which an autoencoder decodes into pixels.
A latent is a grid of latent pixels, each a vector of channels, with one grid per latent frame for a video.
We write the model as a flow model \citep{lipman2023flow}: at the noise level $\sigma \in [0, 1]$, a clean latent $x_0$ is mixed with a white noise $\varepsilon$,
\begin{equation}
  x_\sigma = (1-\sigma)\,x_0 + \sigma\,\varepsilon, \qquad \varepsilon \sim \mathcal N(0, \Id).
  \label{eq:forward}
\end{equation}
From $x_\sigma$, the model estimates the clean latent.
Its \textbf{clean estimate} $\xh(x_\sigma, \sigma, y)$, under a condition $y$ such as a prompt, is $x_\sigma$ minus $\sigma$ times the velocity it predicts.
The rest is the noise $\eh$ that the model implicitly estimates in the state:
\begin{equation}
  x_\sigma = (1-\sigma)\,\xh + \sigma\,\eh .
  \label{eq:x0hat}
\end{equation}
Sampling goes down the noise levels $\sigma_1 = 1 > \dots > \sigma_{n+1} = 0$.
A step of the DDIM family \citep{song2021denoising} keeps the clean estimate and a share $\kappa \in [0, 1]$ of the model's noise, and completes this noise with fresh white noise $Z$:
\begin{equation}
  x_{i+1} = (1-\sigma_{i+1})\,\hat x_{0,i} + \sigma_{i+1}\bigl(\kappa\,\eh_i + \textstyle\sqrt{1-\kappa^2}\,Z\bigr).
  \label{eq:sampler}
\end{equation}
With $\kappa = 1$ it is the Euler step of the ODE, and with $\kappa = 0$ all the noise is fresh at every step, as in StochSync \citep{yeo2025stochsync}; we use a step in between (\cref{sec:update}).

\subsection{Views of the Sphere: Resampling and Fusion}
\label{sec:views}

A view is a pinhole camera at the centre of the sphere, and a \emph{rig} is a set of views that covers the sphere with overlaps.
\textbf{Resampling} computes the latent pixels of a view from a field stored on the sphere; \textbf{fusion} goes the other way, and finds the field whose resampling agrees best with all the views.

\paragraph{Fusing noisy views.}
\label{sec:problem}
MultiDiffusion and the methods that follow it fuse noisy views \citep{bartal2023multidiffusion,hayakawa2026linear}.
Where the noises of overlapping views differ, their average holds less noise: independent noises of unit variance, fused with positive weights $w_v$ that sum to one, keep only the variance $\sum_v w_v^2 < 1$.
The fused state then leaves the form of \cref{eq:forward}, the only one the model was trained on, by an amount that changes with the number of overlapping views.
Interpolating a noise lowers its variance in the same way, and interpolating the signal blurs it at every step.
 \section{Method}
\label{sec:method}

\method{} denoises a rig of overlapping views, all at the same noise level, and keeps what they share in a state on the sphere (\cref{fig:overview}).
The \textbf{split state} holds a signal in two parts, the fused clean signal $X$ and the memory $C$, and a white noise $E$, updated so that the update of a view is a step of the model's own sampler (\cref{sec:state,sec:intnoise}).
The \textbf{learned resampler} carries the signal into the views, where plain interpolation would blur it a little more at every step (\cref{sec:learned,sec:training}).
Between denoising steps, the camera rig rotates, and it stops below a noise level $\sigma^\star$ (\cref{sec:cameras}).

\subsection{A Split State and One Step}
\label{sec:state}

\paragraph{The state.}
The three fields live on HEALPix grids \citep{gorski2005healpix}, which divide the sphere into cells of equal area at any resolution.
The \textbf{clean signal} $X$, the clean latent fitted to all the views, holds one latent vector $X_j$ at the centre $j$ of every cell of a coarse grid; joined into triangles, these centres form the \emph{lattice}, with about two points per latent pixel of the views.
The \textbf{memory} $C$, the second part of the signal, is a correction that each step leaves to the next (\cref{sec:update}), and the \textbf{noise} $E$ is the white noise that all the views share.
They hold one vector each, $C_k$ and $e_k$, in every cell $k$ of a fine grid, the \emph{fine cells}, many times smaller than a latent pixel.
For a video, each vector spans all the latent frames.
Unlike an equirectangular grid, which crowds its cells at the poles, HEALPix keeps a uniform density over the whole sphere; unlike the Fibonacci lattice of SphereDiff \citep{park2026spherediff}, a set of points, it has cells, which the noise and the memory need (\cref{sec:intnoise}).

\begin{algorithm}[t]
  \caption{\method{}, with the noise levels $\sigma_1 = 1 > \dots > \sigma_{n+1} = 0$.}
  \label{alg:method}
  \begin{algorithmic}
    \STATE $X \leftarrow 0$; $C \leftarrow 0$; $E \sim \mathcal N(0, \Id)$ on the fine cells
    \FOR{$i = 1$ {\bfseries to} $n$}
      \FOR{every view $v$}
        \STATE $s_v \leftarrow S_v X + A_v C$; \ $x_v \leftarrow (1-\sigma_i)\,s_v + \sigma_i K_v E$
        \STATE $\hat x_{0,v} \leftarrow \xh(x_v, \sigma_i, y_v)$
      \ENDFOR
      \STATE $X \leftarrow$ the fusion of \cref{eq:fuse}, from the previous $X$
      \STATE $C \leftarrow$ the mean of the proposals $q_i^2\,(s_v - \hat x_{0,v})$ (\cref{eq:update})
      \STATE $E \leftarrow q_i E + \sqrt{1-q_i^2}\,Z$, \ $Z \sim \mathcal N(0, \Id)$
      \STATE {\bfseries if} $\sigma_i > \sigma^\star$ {\bfseries then} rotate the rig (\cref{sec:cameras})
    \ENDFOR
    \STATE decode every view $S_v X$ and blend them (\cref{app:implementation})
  \end{algorithmic}
\end{algorithm}

\paragraph{One step.}
At step $i$, every view $v$ of the rig goes through the four operations of \cref{fig:overview}; \cref{alg:method} gives the whole loop.

\emph{(1) Resample.}
Three linear operators carry the state into the view: the learned resampler $S_v$ resamples the signal (\cref{sec:learned}), and two fixed operators average the memory, $A_v$, and integrate the noise, $K_v$, over the footprint of each latent pixel (\cref{sec:intnoise}).
The view receives a signal $s_v$ and a noisy latent $x_v$ that has exactly the form of \cref{eq:forward}:
\begin{equation}
  s_v = S_v X + A_v C, \qquad
  x_v = (1-\sigma_i)\,s_v + \sigma_i\,K_v E.
  \label{eq:resample}
\end{equation}

\emph{(2) Denoise.}
The model gives its clean estimate under the condition $y_v$ of the view, a prompt that may depend on where the view looks (\cref{app:implementation}):
\begin{equation}
  \hat x_{0,v} = \xh(x_v, \sigma_i, y_v).
  \label{eq:denoise}
\end{equation}

\emph{(3) Fuse.}
As in LF-MD \citep{hayakawa2026linear}, the new signal is the one whose resampling best matches the clean estimates, by weighted least squares.
The weights $W_v$ give each pixel its area on the sphere, so that the fit is an integral over the sphere, times its \emph{share} $\pi_v$, which divides each direction between the views that see it and favours the most central one, as in SphereDiff \citep{park2026spherediff} (\cref{app:implementation}).
A small weight $\lambda$ on the differences $D X$ along the edges of the lattice settles the points that no pixel constrains:
\begin{equation}
  X \leftarrow \argmin_X \textstyle\sum_v \lVert W_v^{1/2}(S_v X - \hat x_{0,v})\rVert^2
  + \lambda \lVert D X \rVert^2.
  \label{eq:fuse}
\end{equation}
An iterative solver, LSMR \citep{fong2011lsmr}, finds it by applying $S_v$ and its exact transpose $S_v^\top$.

\emph{(4) Update.}
Let $r_i = \sigma_i/(1-\sigma_i)$ be the ratio of noise to signal at step $i$, and $q_i = r_{i+1}/r_i < 1$ its decay over the step, with $q_1 = 0$, since $r_1$ is infinite at $\sigma_1 = 1$, and $q_n = 0$.
Each view proposes the memory $q_i^2\,d_v$, where $d_v = s_v - \hat x_{0,v}$ is its \emph{gap}.
A fine cell $k$ lies in one pixel $p_v(k)$ of each view $v$ that covers it, where the view has the share $\pi_v(k)$ and the gap $d_v(k)$, and it takes the mean of the proposals, weighted by the shares; with $Z$ a fresh white noise, a part of the noise is renewed:
\begin{equation}
  C_k \leftarrow \frac{\sum_{v \ni k} \pi_v(k)\,q_i^2\,d_v(k)}{\sum_{v \ni k} \pi_v(k)}, \quad
  E \leftarrow q_i E + \textstyle\sqrt{1-q_i^2}\,Z.
  \label{eq:update}
\end{equation}
After the last step, each view $S_v X$ is decoded on its own, and the decoded views are blended with the weighting of SphereDiff.

\paragraph{The memory.}
\label{sec:update}
The model reads a noisy view as a clean estimate plus a noise $\eh$ (\cref{eq:x0hat}), and counts in $\eh$, besides the white noise of the state, the gap between the signal that the view received and its new estimate.
A sampler step keeps a share of $\eh$, and with it a part of the gap, which the shared noise cannot hold: it is not white, and it belongs to one view.
The memory carries it in the signal instead.

Take one view, with signal $s_i$ and noise $\varepsilon_i = K_v E$ at step $i$.
The state writes its latent as $x_i = (1-\sigma_i)\,s_i + \sigma_i\,\varepsilon_i$, while the model splits the same latent as $(1-\sigma_i)\,\hat x_{0,i} + \sigma_i\,\eh_i$ (\cref{eq:x0hat}).
The two splits differ by the gap $d_i = s_i - \hat x_{0,i}$, which the model counts as noise:
\begin{equation}
  \eh_i = \varepsilon_i + d_i / r_i .
  \label{eq:implied}
\end{equation}
A step of the sampler (\cref{eq:sampler}) keeps the share $\kappa$ of this noise.
Its white part $\kappa\,\varepsilon_i$ stays in the noise, and its other part $\kappa\,d_i/r_i$ goes to the signal.
With $\sigma_{i+1}/r_i = (1-\sigma_{i+1})\,q_i$, the step becomes
\begin{equation}
  s_{i+1} = \hat x_{0,i} + \kappa\,q_i\,d_i, \qquad \varepsilon_{i+1} = \kappa\,\varepsilon_i + \textstyle\sqrt{1-\kappa^2}\,Z .
  \label{eq:family}
\end{equation}
\textbf{The term $\kappa\,q_i\,d_i$ is the memory}: the part of what DDIM \citep{song2021denoising} calls the direction pointing to $x_t$ that a white noise cannot carry.
Without it, the new signal would be the clean estimate alone, which is not a step of the sampler; with it, the update of one view is exactly the sampler step, for every $\kappa$, and nothing is left after the last step, where $q_n = 0$.
We use the ancestral step of DDPM \citep{ho2020denoising}, $\kappa = q_i$, which renews a part of the noise so that later steps can correct earlier ones \citep{karras2022elucidating}.

\paragraph{From one view to the rig.}
On the sphere, the noise part of \cref{eq:family} holds exactly for every view at a still pose: $K_v E$ is white with unit variance for any white $E$ (\cref{sec:intnoise}), and \cref{eq:update} renews $E$ as the sampler does.
The signal part is shared: a view takes the fused signal $S_v X$ in place of its own estimate $\hat x_{0,v}$, and the memory averaged over the views that see its cells in place of its own $q_i^2\,d_v$.
Where the views agree, these coincide, and every view takes its sampler step; where they disagree, every view follows what they share, as in SyncTweedies \citep{kim2024synctweedies}.
Folded into $X$, the memory would measure the gap of a view against the fused signal instead of its own estimate, and drop what this estimate holds beyond the fusion.

\subsection{Integral Noise}
\label{sec:intnoise}

The noise must be white with unit variance in every view, as \cref{eq:forward} demands, and overlapping views must see the same noise where they cover the same area of the sphere, so that they denoise the same noisy scene.
A noise interpolated from the lattice fails the first requirement (\cref{sec:problem}), and a noise drawn for each view fails the second.
Integral noise \citep{chang2024warped} meets both: the noise of a pixel is the integral of one white noise over the footprint of the pixel, here on the sphere and discretised on the fine cells.
With $\mathcal C_v(p)$ the set of the $n_p$ fine cells whose centres fall in pixel $p$ of view $v$, the pixel receives
\begin{equation}
  (K_v E)_p = \frac{1}{\sqrt{n_p}} \sum_{k \in \mathcal C_v(p)} e_k, \quad
  (A_v C)_p = \frac{1}{n_p} \sum_{k \in \mathcal C_v(p)} C_k .
  \label{eq:intnoise}
\end{equation}
The noise of every pixel has unit variance, and the pixels of a view, whose cells are disjoint, are independent \citep{chang2024warped}.
Across views, two pixels share the noise of their common cells, whatever the poses: their correlation is the number of these cells divided by $\sqrt{n_p n_{p'}}$.
Two pixels of four cells that share two have the correlation $2/\sqrt{4 \cdot 4} = 0.5$; pixels with the same cells have the same noise.
The memory, a signal, is averaged over the same footprints: divided by $n_p$, which keeps its mean, where the noise is divided by $\sqrt{n_p}$, which keeps its variance.

\begin{figure}[t]
\colorlet{rayred}{red!85!black}
  \colorlet{footblue}{blue!70!black}
  \colorlet{offgreen}{green!45!black}
  \colorlet{ringorange}{orange!85!black}
  \raggedright
  {\footnotesize\textbf{(a)} The twelve taps of pixel $p$ of view $v$ on the lattice\par}
  \vspace{2pt}
  \centering
  \begin{tikzpicture}[x=1cm, y=1cm, font=\scriptsize, >={Stealth[length=1.5mm]},
      lab/.style={inner sep=1pt, align=left},
      pt/.style={circle, fill=black!28, inner sep=0.7pt},
      ring/.style={circle, fill=ringorange, inner sep=1.25pt},
      tri/.style={circle, fill=black!85, inner sep=1.25pt},
      ray/.style={circle, fill=rayred, draw=white, line width=0.3pt, inner sep=1.15pt},
      edge/.style={draw=black!22, line width=0.3pt},
      footprint fill/.style={fill=footblue!10},
      footprint line/.style={draw=footblue, line width=0.5pt},
      triangle/.style={fill=black!14},
      offset/.style={->, draw=offgreen, line width=0.7pt, shorten >=1.8pt, shorten <=1.6pt}]
    \fill[footprint fill] (0.240,-0.310) -- (0.756,0.428) -- (0.189,0.825) -- (-0.328,0.088) -- cycle;
\fill[triangle] (0.003,-0.002) -- (0.597,-0.002) -- (0.300,0.520) -- cycle;
\draw[edge] (-1.132,-1.089) -- (-0.559,-1.057);
\draw[edge] (-1.132,-1.089) -- (-0.867,-0.551);
\draw[edge] (-0.559,-1.057) -- (0.014,-1.041);
\draw[edge] (-0.559,-1.057) -- (-0.867,-0.551);
\draw[edge] (-0.559,-1.057) -- (-0.284,-0.528);
\draw[edge] (0.014,-1.041) -- (0.586,-1.041);
\draw[edge] (0.014,-1.041) -- (-0.284,-0.528);
\draw[edge] (0.014,-1.041) -- (0.300,-0.520);
\draw[edge] (0.586,-1.041) -- (1.159,-1.057);
\draw[edge] (0.586,-1.041) -- (0.300,-0.520);
\draw[edge] (0.586,-1.041) -- (0.884,-0.528);
\draw[edge] (1.159,-1.057) -- (1.732,-1.089);
\draw[edge] (1.159,-1.057) -- (0.884,-0.528);
\draw[edge] (1.159,-1.057) -- (1.467,-0.551);
\draw[edge] (1.732,-1.089) -- (1.467,-0.551);
\draw[edge] (-0.867,-0.551) -- (-0.284,-0.528);
\draw[edge] (-0.867,-0.551) -- (-1.186,-0.050);
\draw[edge] (-0.867,-0.551) -- (-0.592,-0.018);
\draw[edge] (-0.284,-0.528) -- (0.300,-0.520);
\draw[edge] (-0.284,-0.528) -- (-0.592,-0.018);
\draw[edge] (-0.284,-0.528) -- (0.003,-0.002);
\draw[edge] (0.300,-0.520) -- (0.884,-0.528);
\draw[edge] (0.300,-0.520) -- (0.003,-0.002);
\draw[edge] (0.300,-0.520) -- (0.597,-0.002);
\draw[edge] (0.884,-0.528) -- (1.467,-0.551);
\draw[edge] (0.884,-0.528) -- (0.597,-0.002);
\draw[edge] (0.884,-0.528) -- (1.192,-0.018);
\draw[edge] (1.467,-0.551) -- (1.192,-0.018);
\draw[edge] (1.467,-0.551) -- (1.786,-0.049);
\draw[edge] (-1.186,-0.050) -- (-0.592,-0.018);
\draw[edge] (-1.186,-0.050) -- (-0.911,0.488);
\draw[edge] (-0.592,-0.018) -- (0.003,-0.002);
\draw[edge] (-0.592,-0.018) -- (-0.911,0.488);
\draw[edge] (-0.592,-0.018) -- (-0.305,0.512);
\draw[edge] (0.003,-0.002) -- (0.597,-0.002);
\draw[edge] (0.003,-0.002) -- (-0.305,0.512);
\draw[edge] (0.003,-0.002) -- (0.300,0.520);
\draw[edge] (0.597,-0.002) -- (1.192,-0.018);
\draw[edge] (0.597,-0.002) -- (0.300,0.520);
\draw[edge] (0.597,-0.002) -- (0.905,0.512);
\draw[edge] (1.192,-0.018) -- (1.786,-0.049);
\draw[edge] (1.192,-0.018) -- (0.905,0.512);
\draw[edge] (1.192,-0.018) -- (1.511,0.488);
\draw[edge] (1.786,-0.049) -- (1.511,0.488);
\draw[edge] (-0.911,0.488) -- (-0.305,0.512);
\draw[edge] (-0.911,0.488) -- (-1.241,0.990);
\draw[edge] (-0.911,0.488) -- (-0.625,1.021);
\draw[edge] (-0.305,0.512) -- (0.300,0.520);
\draw[edge] (-0.305,0.512) -- (-0.625,1.021);
\draw[edge] (-0.305,0.512) -- (-0.008,1.037);
\draw[edge] (0.300,0.520) -- (0.905,0.512);
\draw[edge] (0.300,0.520) -- (-0.008,1.037);
\draw[edge] (0.300,0.520) -- (0.608,1.037);
\draw[edge] (0.905,0.512) -- (1.511,0.488);
\draw[edge] (0.905,0.512) -- (0.608,1.037);
\draw[edge] (0.905,0.512) -- (1.225,1.021);
\draw[edge] (1.511,0.488) -- (1.225,1.021);
\draw[edge] (1.511,0.488) -- (1.841,0.990);
\draw[edge] (-1.241,0.990) -- (-0.625,1.021);
\draw[edge] (-1.241,0.990) -- (-0.955,1.527);
\draw[edge] (-0.625,1.021) -- (-0.008,1.037);
\draw[edge] (-0.625,1.021) -- (-0.955,1.527);
\draw[edge] (-0.625,1.021) -- (-0.327,1.551);
\draw[edge] (-0.008,1.037) -- (0.608,1.037);
\draw[edge] (-0.008,1.037) -- (-0.327,1.551);
\draw[edge] (-0.008,1.037) -- (0.300,1.559);
\draw[edge] (0.608,1.037) -- (1.225,1.021);
\draw[edge] (0.608,1.037) -- (0.300,1.559);
\draw[edge] (0.608,1.037) -- (0.927,1.551);
\draw[edge] (1.225,1.021) -- (1.841,0.990);
\draw[edge] (1.225,1.021) -- (0.927,1.551);
\draw[edge] (1.225,1.021) -- (1.555,1.527);
\draw[edge] (1.841,0.990) -- (1.555,1.527);
\draw[edge] (-0.955,1.527) -- (-0.327,1.551);
\draw[edge] (-0.327,1.551) -- (0.300,1.559);
\draw[edge] (0.300,1.559) -- (0.927,1.551);
\draw[edge] (0.927,1.551) -- (1.555,1.527);
\draw[footprint line] (0.240,-0.310) -- (0.756,0.428) -- (0.189,0.825) -- (-0.328,0.088) -- cycle;
\node[pt] at (-1.132,-1.089) {};
\node[pt] at (-0.559,-1.057) {};
\node[pt] at (0.014,-1.041) {};
\node[pt] at (0.586,-1.041) {};
\node[pt] at (1.159,-1.057) {};
\node[pt] at (1.732,-1.089) {};
\node[pt] at (-0.867,-0.551) {};
\node[ring] at (-0.284,-0.528) {};
\node[ring] at (0.300,-0.520) {};
\node[ring] at (0.884,-0.528) {};
\node[pt] at (1.467,-0.551) {};
\node[pt] at (-1.186,-0.050) {};
\node[ring] at (-0.592,-0.018) {};
\node[tri] at (0.003,-0.002) {};
\node[tri] at (0.597,-0.002) {};
\node[ring] at (1.192,-0.018) {};
\node[pt] at (1.786,-0.049) {};
\node[pt] at (-0.911,0.488) {};
\node[ring] at (-0.305,0.512) {};
\node[tri] at (0.300,0.520) {};
\node[ring] at (0.905,0.512) {};
\node[pt] at (1.511,0.488) {};
\node[pt] at (-1.241,0.990) {};
\node[pt] at (-0.625,1.021) {};
\node[ring] at (-0.008,1.037) {};
\node[ring] at (0.608,1.037) {};
\node[pt] at (1.225,1.021) {};
\node[pt] at (1.841,0.990) {};
\node[pt] at (-0.955,1.527) {};
\node[pt] at (-0.327,1.551) {};
\node[pt] at (0.300,1.559) {};
\node[pt] at (0.927,1.551) {};
\node[pt] at (1.555,1.527) {};
\draw[offset] (0.214,0.258) -- (0.905,0.512);
\node[ray] at (0.214,0.258) {};
\coordinate (lattice sw) at (-1.241,-1.089);
\coordinate (lattice ne) at (1.841,1.559);
 \path let \p1 = (lattice sw), \p2 = (lattice ne) in
      coordinate (mid west) at (\x1, {(\y1 + \y2) / 2})
      coordinate (mid east) at (\x2, {(\y1 + \y2) / 2});
\begin{scope}[shift={($(mid west) + (-1.68, -0.54)$)}]
      \fill[footprint fill] (0.36, 0.36) rectangle (0.72, 0.72);
      \foreach \k in {0, 1, 2, 3} {
        \draw[black!35, line width=0.3pt] (0.36 * \k, 0) -- (0.36 * \k, 1.08);
        \draw[black!35, line width=0.3pt] (0, 0.36 * \k) -- (1.08, 0.36 * \k);
      }
      \draw[footprint line] (0.36, 0.36) rectangle (0.72, 0.72);
      \node[ray] at (0.54, 0.54) {};
      \node[lab, anchor=north] at (0.54, -0.05) {view $v$};
      \draw[->, black!75] (1.2, 0.54) -- (1.56, 0.54);
    \end{scope}
\begin{scope}[shift={($(mid east) + (0.36, 0)$)}]
      \node[ray] at (0, 0.68) {};
      \fill[footprint fill] (-0.09, 0.27) rectangle (0.09, 0.41);
      \draw[footprint line] (-0.09, 0.27) rectangle (0.09, 0.41);
      \node[tri] at (0, 0) {};
      \node[ring] at (0, -0.34) {};
      \draw[offset, shorten >=0pt, shorten <=0pt] (-0.14, -0.68) -- (0.14, -0.68);
      \node[lab, anchor=west] at (0.22, 0.68) {ray of pixel $p$};
      \node[lab, anchor=west] at (0.22, 0.34) {footprint of $p$: geometry $g_p$};
      \node[lab, anchor=west] at (0.22, 0) {three taps: the triangle};
      \node[lab, anchor=west] at (0.22, -0.34) {nine taps around it};
      \node[lab, anchor=west] at (0.22, -0.68) {offset $d_{pj}$ of tap $j$};
    \end{scope}
\node[draw=black!70, fill=black!6, rounded corners=2pt, inner xsep=4pt, inner ysep=3pt] (net)
      at ($(lattice sw) + (1.2, -0.56)$) {network};
    \node[lab, anchor=base east] (in) at ($(net.base west) + (-0.5, 0)$)
      {$\textcolor{offgreen}{d_{pj}}$,\; $\textcolor{footblue}{g_p}$};
    \node[lab, anchor=base west] (ker) at ($(net.base east) + (0.95, 0)$)
      {$\underbrace{w_{pj}\,\Id}_{\mathclap{\mbox{\scriptsize barycentric}}} + \underbrace{\textstyle\sum_b \alpha_b\,M_b}_{\mathclap{\mbox{\scriptsize learned}}}$};
    \draw[->] (in.east |- net.west) -- (net.west);
    \draw[->, shorten >=1.5pt] (net.east) -- node[lab, above] {$\alpha_b$} (ker.west |- net.east);
  \end{tikzpicture}

  \vspace{4pt}
  \raggedright
  {\footnotesize\textbf{(b)} A training step: a relay between two poses of the rig\par}
  \vspace{2pt}
  \centering
  \begin{tikzpicture}[x=1cm, y=1cm, font=\footnotesize, >={Stealth[length=1.5mm]},
      img/.style={inner sep=0pt, outer sep=0pt},
      thumb/.style={img, draw=white, line width=0.6pt},
      lab/.style={inner sep=1pt, align=center},
      flow/.style={->, draw=black!75, shorten >=2pt, shorten <=2pt}]
      \node[img] (P-first) at (0.95, 0) {\includegraphics[width=1.9cm]{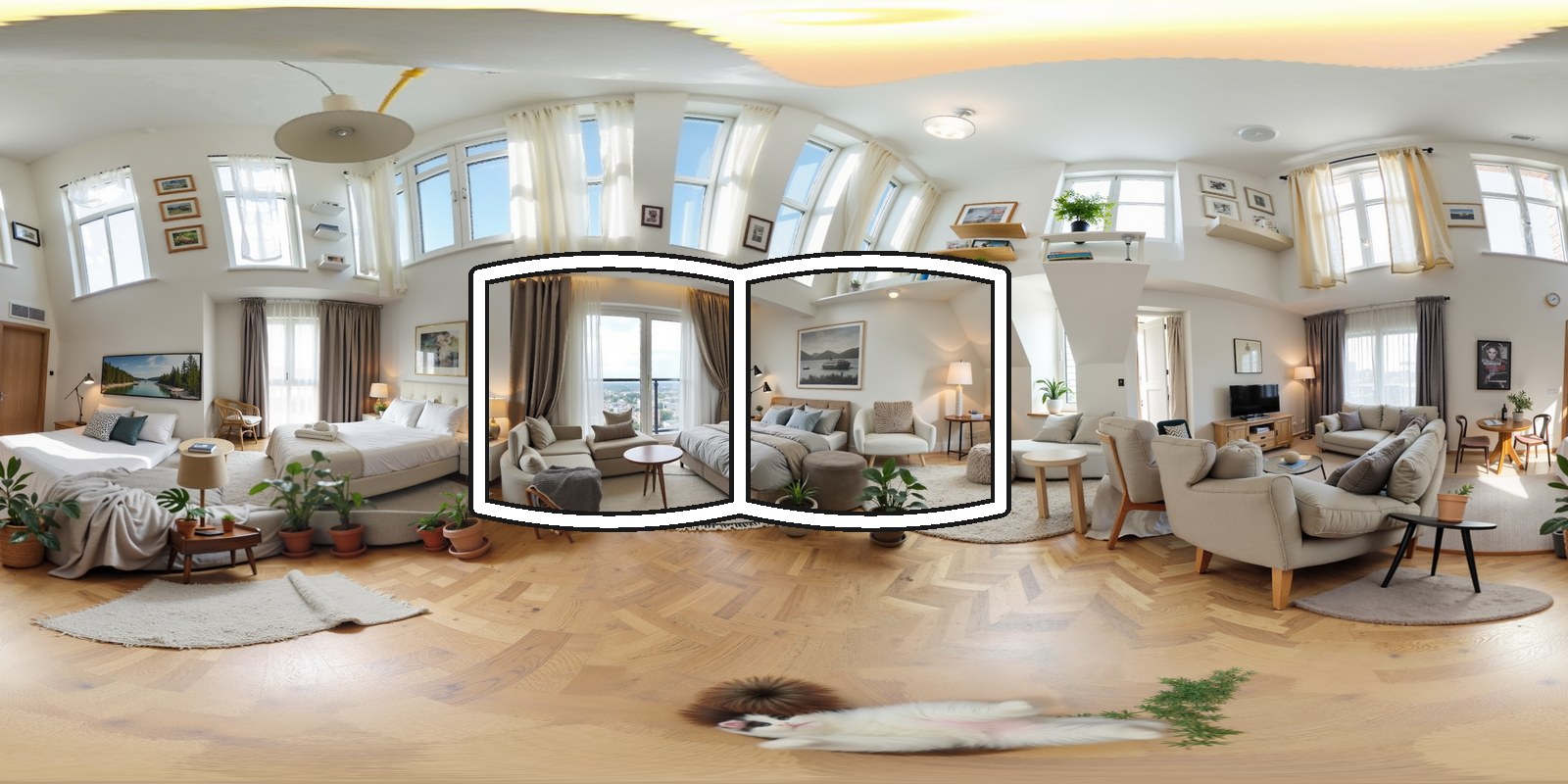}};
      \node[lab, anchor=south west, inner xsep=0pt] at (P-first.north west) {first pose};
      \node[thumb] (V-first-1) at (4.2, 0 + 0.065) {\includegraphics[width=0.8cm]{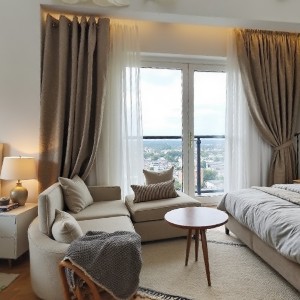}};
      \node[thumb] (V-first-2) at (4.33, 0 - 0.065) {\includegraphics[width=0.8cm]{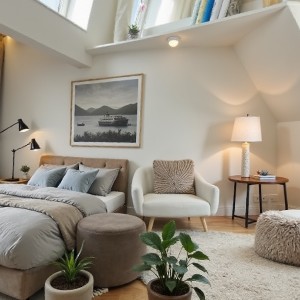}};
      \draw[flow] (P-first.east) -- node[lab, above] {render, encode} (V-first-1.west |- P-first.east);
    
      \node[img] (P-moved) at (0.95, -1.55) {\includegraphics[width=1.9cm]{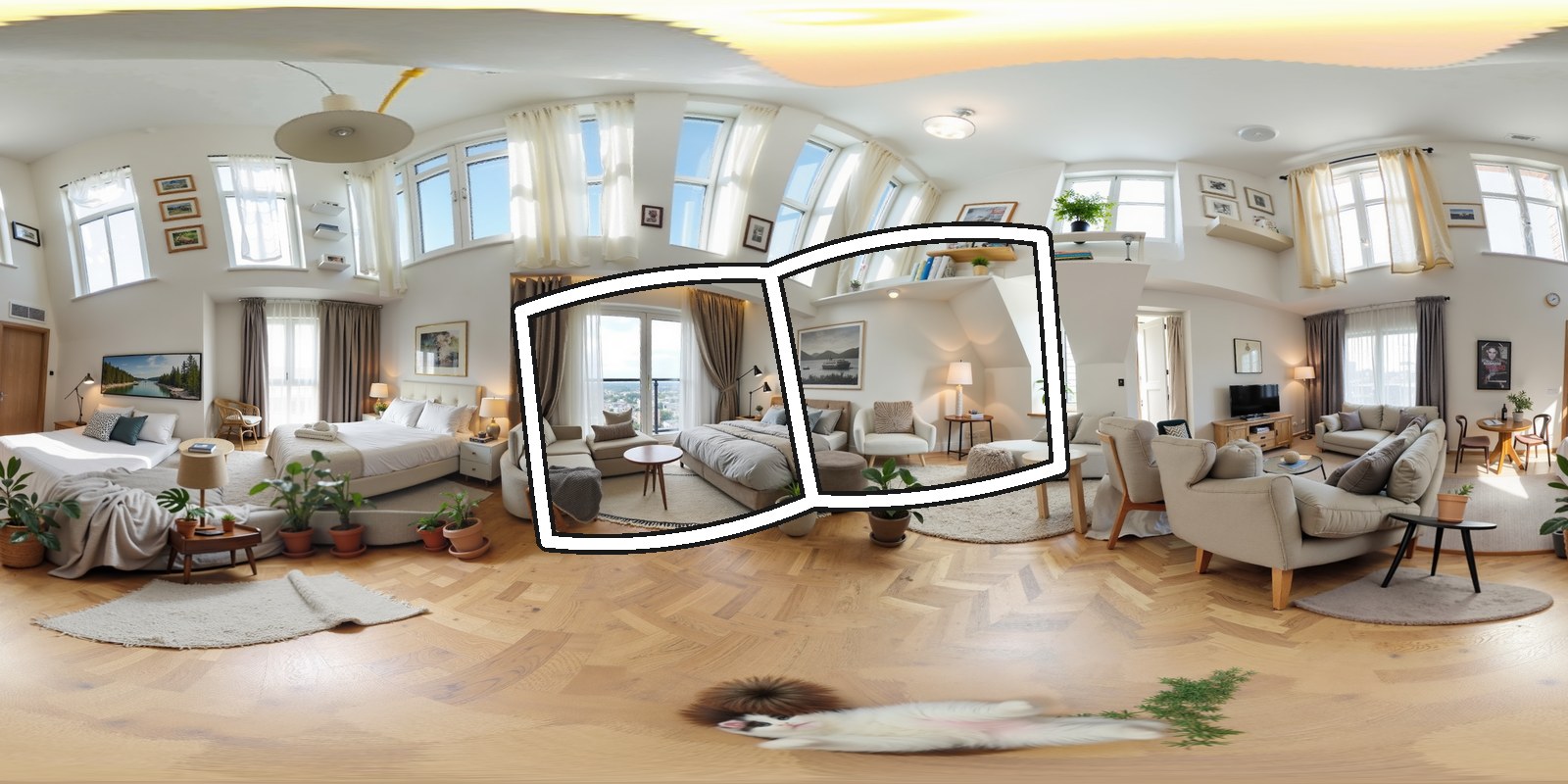}};
      \node[lab, anchor=south west, inner xsep=0pt] at (P-moved.north west) {new pose};
      \node[thumb] (V-moved-1) at (4.2, -1.55 + 0.065) {\includegraphics[width=0.8cm]{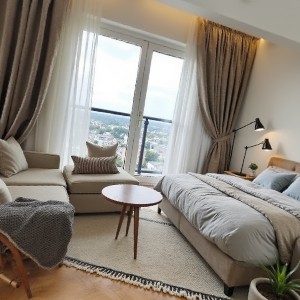}};
      \node[thumb] (V-moved-2) at (4.33, -1.55 - 0.065) {\includegraphics[width=0.8cm]{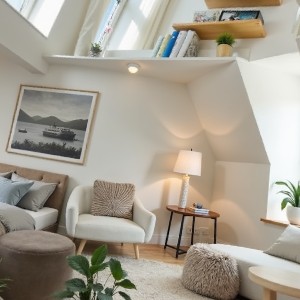}};
      \draw[flow] (P-moved.east) -- node[lab, above] {render, encode} (V-moved-1.west |- P-moved.east);
    
\node[img] (X) at (6.7, 0) {\includegraphics[width=0.95cm]{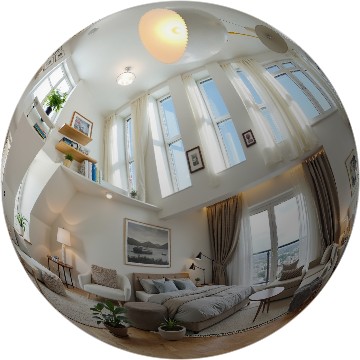}};
    \node[thumb] (Z1) at (6.635, -1.485) {\includegraphics[width=0.8cm]{figures/resampling/moved_1.jpg}};
    \node[thumb] (Z2) at (6.765, -1.615) {\includegraphics[width=0.8cm]{figures/resampling/moved_2.jpg}};
    \draw[flow] (V-first-2.east |- X.west) -- node[lab, above] {fuse} (X.west);
    \draw[flow] (X.south) -- node[lab, right=2pt] {resample} (X.south |- Z1.north);
    \draw[flow, <->] (V-moved-2.east |- P-moved.east) -- node[lab, above] {loss $\ell$} (Z1.west |- P-moved.east);
    \node[lab, anchor=west] at (X.east) {$X$};
    \node[lab, anchor=north] at ($(V-moved-1.south)!0.5!(V-moved-2.south) + (0, -0.1)$) {$z^\star$};
    \node[lab, anchor=north] at ($(Z1.south)!0.5!(Z2.south) + (0, -0.1)$) {$z$};
  \end{tikzpicture}
  \caption{Learned resampling.
    (a) A small network maps the offset $d_{pj}$ of tap $j$ from the ray and the local geometry $g_p$ of the view, the shape of the footprint of the pixel, to the coefficients $\alpha_b$ of learned matrices $M_b$ that mix the channels: a correction added to the barycentric weight $w_{pj}$ of the tap times the identity $\Id$ (\cref{eq:kernel}).
    (b) The views of the first pose are fused into the signal $X$; the loss $\ell$ of \cref{eq:loss} compares its views $z$, resampled at the new pose, with the encodings $z^\star$ of the views rendered there.
    The images illustrate latents in pixel space.}
  \label{fig:resampling}
\end{figure}
 
\subsection{Moving, then Stopping the Cameras}
\label{sec:cameras}

\newcommand{\rowlabel}[2]{\rotatebox{90}{\makebox[#1\textwidth]{\footnotesize #2}}}
\newcommand{\prompthead}{& \small Desert at night & \small Lavender field & \small Apartment, band by band}
\newcommand{\polehead}{& \multicolumn{2}{c}{\small Desert at night} & \multicolumn{2}{c}{\small Lavender field}
  & \multicolumn{2}{c}{\small Apartment, band by band} \\
  & \footnotesize zenith & \footnotesize nadir & \footnotesize zenith & \footnotesize nadir
  & \footnotesize zenith & \footnotesize nadir}

\begin{figure*}[t]
  \centering
  \setlength{\tabcolsep}{1pt}
\begin{tabular}{@{}cc@{\hspace{6pt}}cc@{\hspace{6pt}}cc@{}}
    & \footnotesize SphereDiff's rig: 89 views of $80^\circ$ & & \footnotesize LF-MD's rig: 14 views of $90^\circ$
    & & \footnotesize Own rigs; \method{}: 22 views of $60^\circ$ \\
    \rowlabel{0.15}{SphereDiff} & \includegraphics[width=0.30\textwidth]{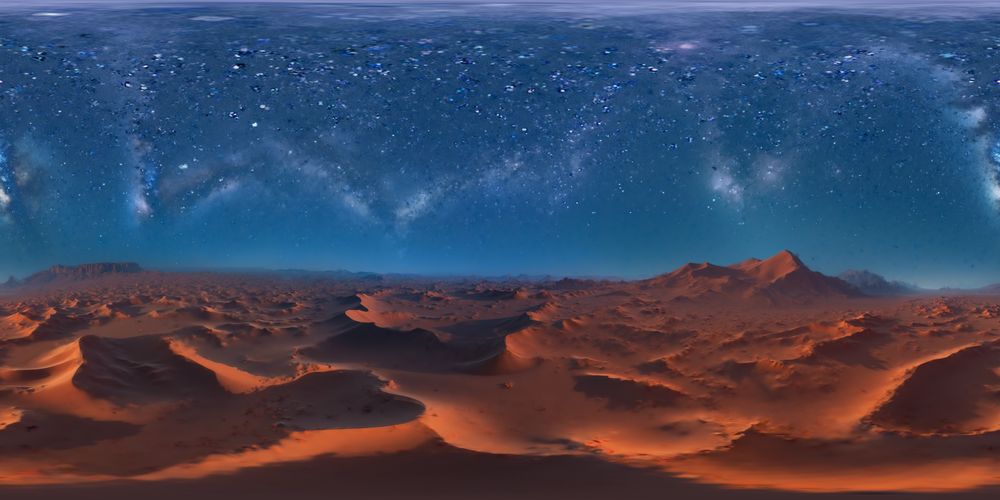} & \rowlabel{0.15}{LF-MD} & \includegraphics[width=0.30\textwidth]{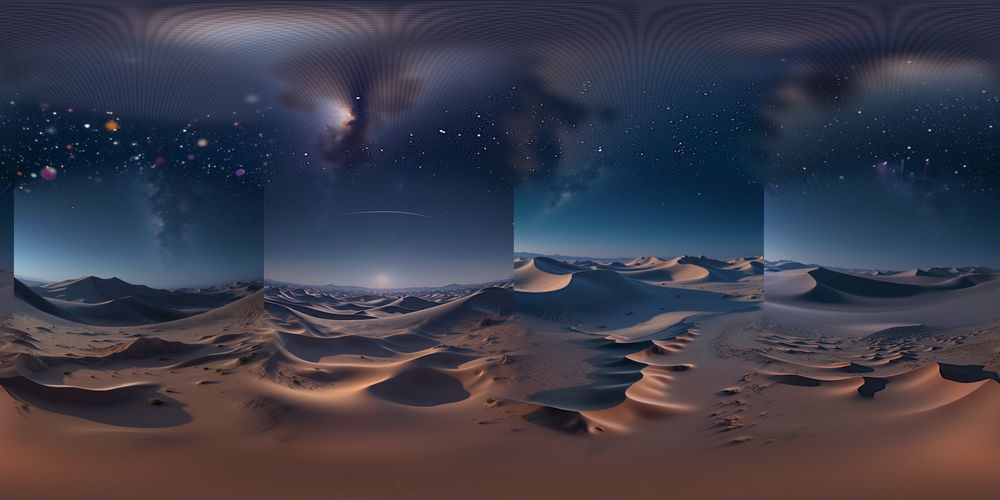}
    & \rowlabel{0.15}{DynamicScaler} & \includegraphics[width=0.30\textwidth]{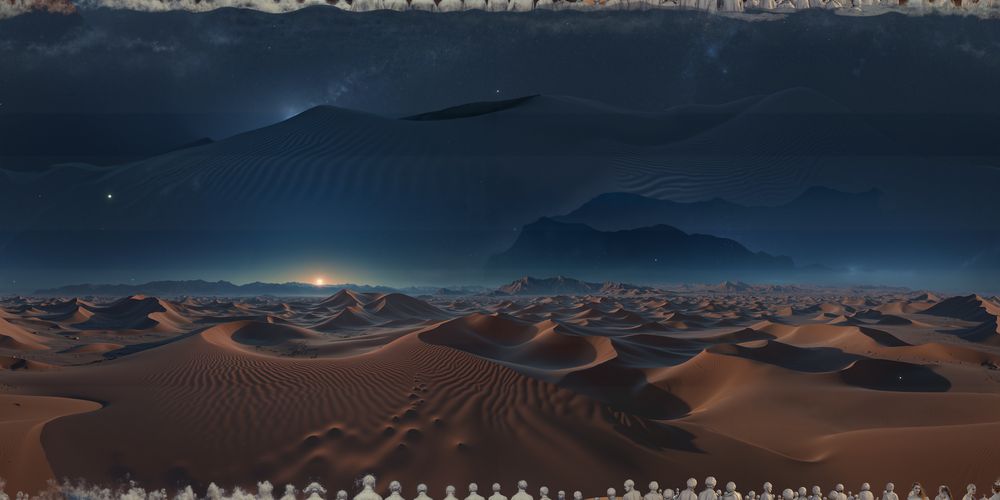} \\
  \rowlabel{0.15}{\textbf{\method{}}} & \includegraphics[width=0.30\textwidth]{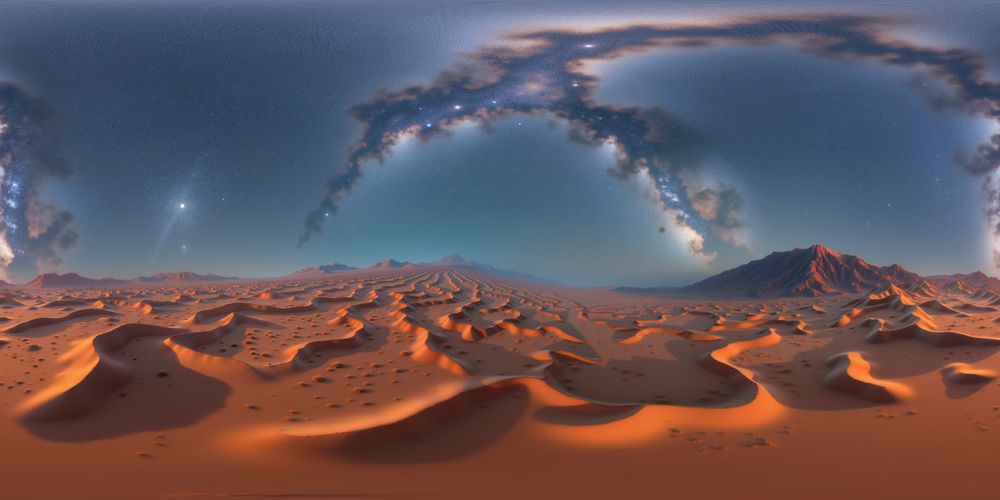} & \rowlabel{0.15}{\textbf{\method{}}}
    & \includegraphics[width=0.30\textwidth]{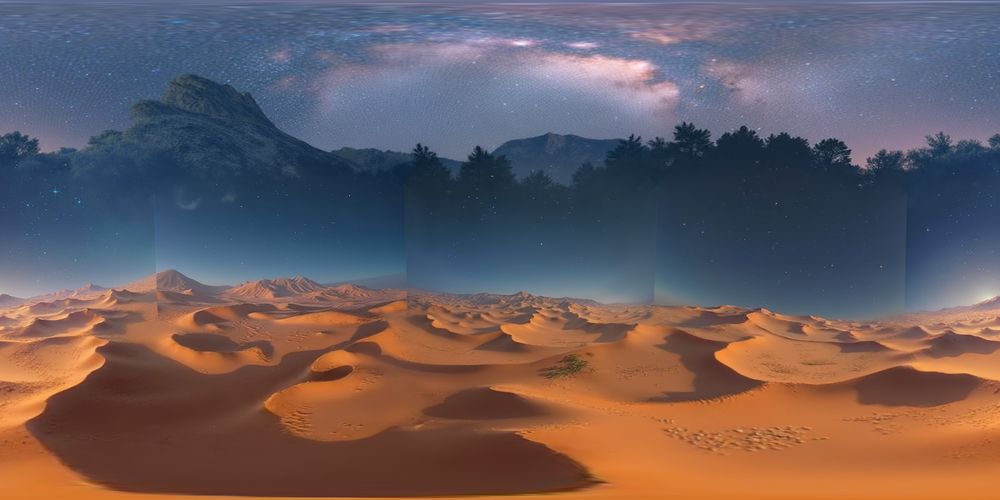} & \rowlabel{0.15}{\textbf{\method{}}} & \includegraphics[width=0.30\textwidth]{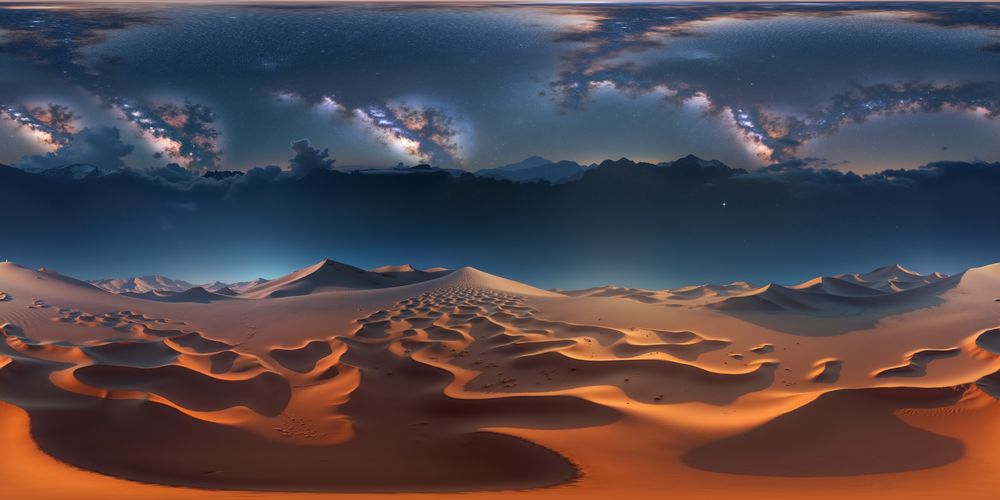} \\ \addlinespace[8pt]
    \rowlabel{0.15}{SphereDiff} & \includegraphics[width=0.30\textwidth]{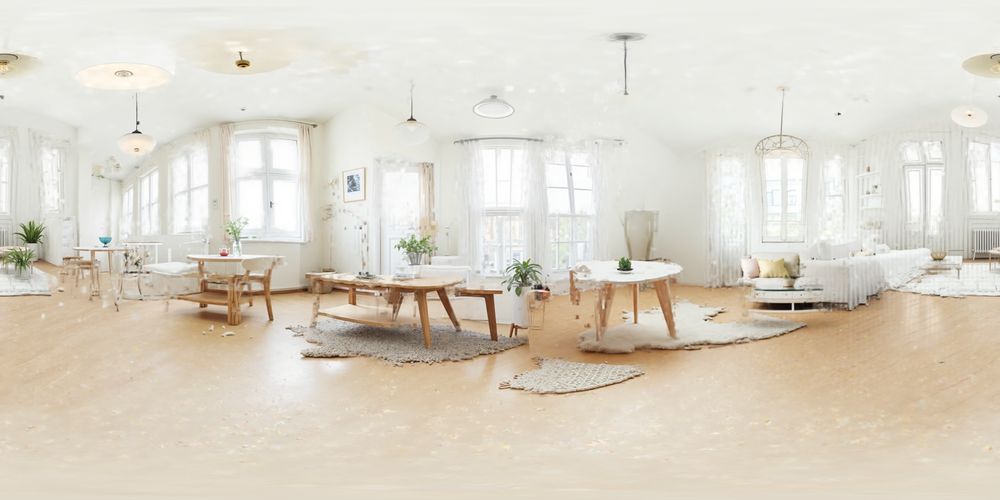} & \rowlabel{0.15}{LF-MD} & \includegraphics[width=0.30\textwidth]{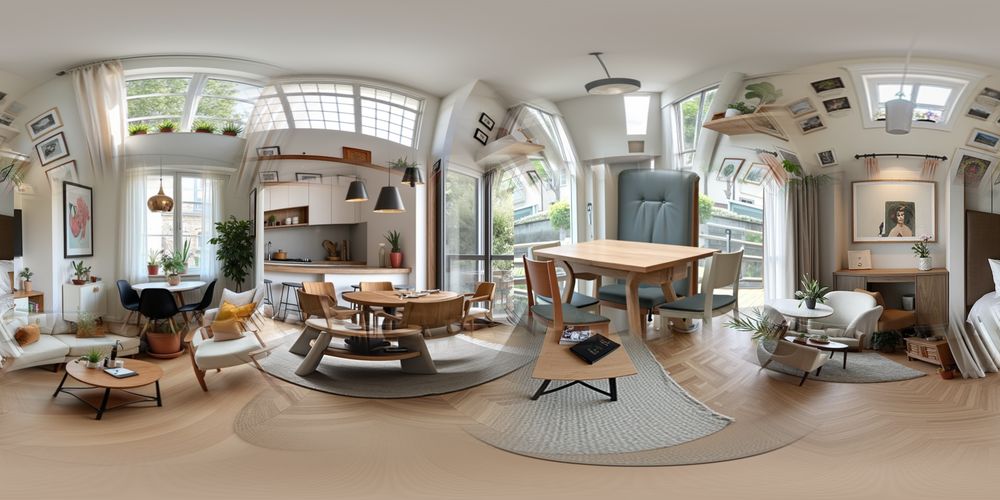}
    & \rowlabel{0.15}{DynamicScaler} & \includegraphics[width=0.30\textwidth]{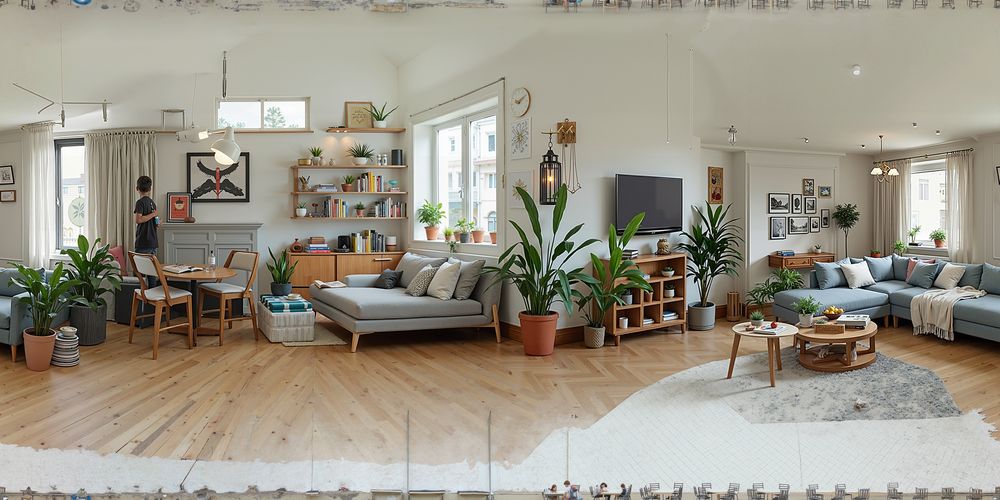} \\
  \rowlabel{0.15}{\textbf{\method{}}} & \includegraphics[width=0.30\textwidth]{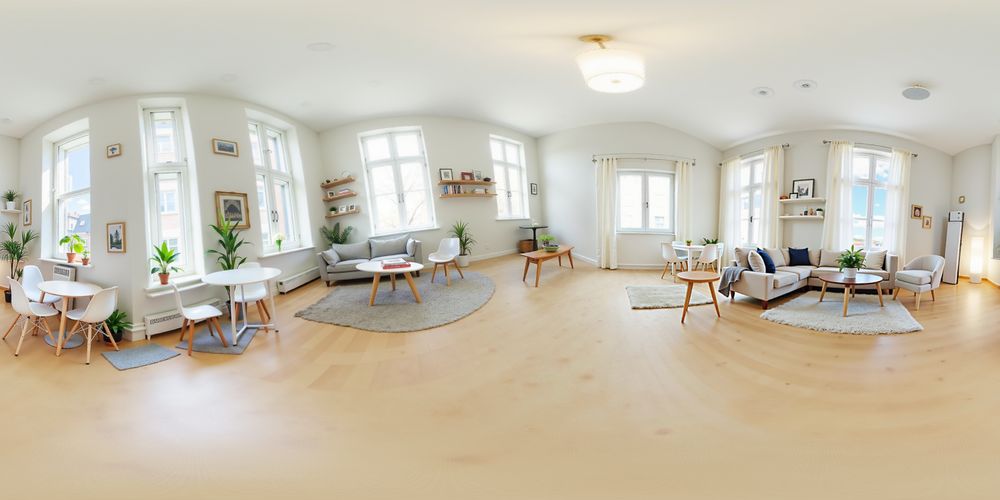} & \rowlabel{0.15}{\textbf{\method{}}}
    & \includegraphics[width=0.30\textwidth]{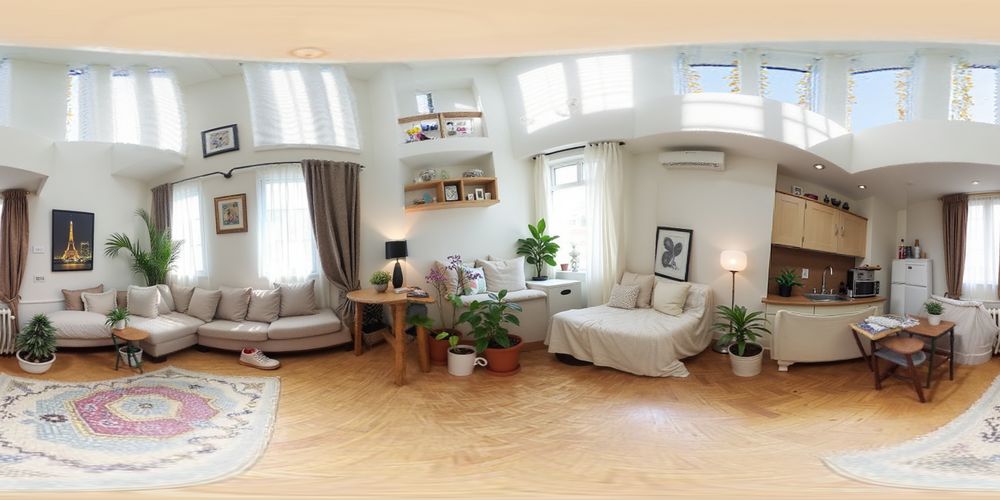} & \rowlabel{0.15}{\textbf{\method{}}} & \includegraphics[width=0.30\textwidth]{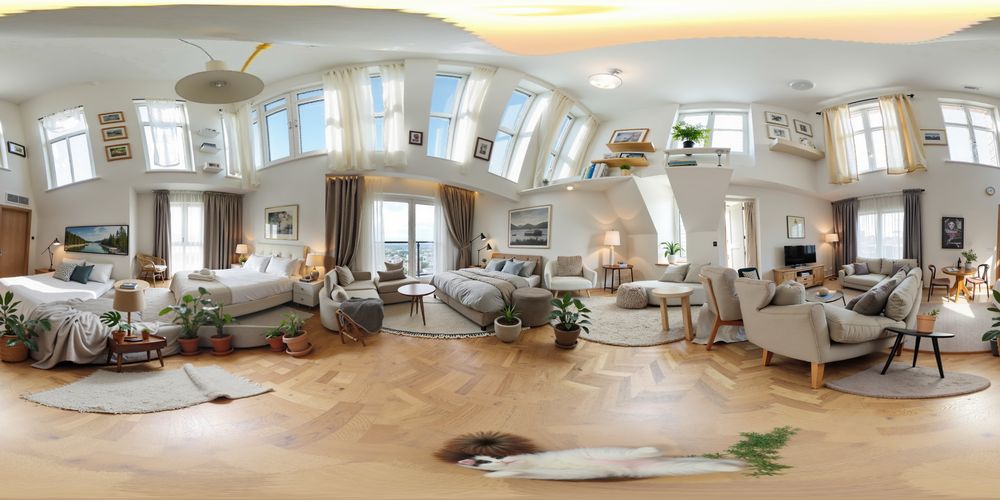}
  \end{tabular}
  \caption{Comparison with training-free methods on FLUX.1, with the same prompts and seed for every method: the desert at night (top two rows) and the apartment (bottom two rows).
    In each block, a baseline and \method{} generate with the same fields of view and number of views: SphereDiff \citep{park2026spherediff} and LF-MD \citep{hayakawa2026linear} with their rigs; DynamicScaler \citep{liu2025dynamicscaler}, whose later windows are planar, with \method{} in its own rig.
    \Cref{app:results} shows the three prompts on FLUX.1 and FLUX.2, StochSync, and the poles.}
  \label{fig:comparison}
\end{figure*}

After every step whose noise level $\sigma_i$ is above a \emph{freeze level} $\sigma^\star$, the whole rig rotates as one, by a yaw of about $10^\circ$ and a small random tilt, so that no border between views stays in place.
A video clip keeps the pose of the step in all its frames: the cameras never move along video time.
Each move has a cost: the pixels of a moved view fall between the positions that the fusion has fitted, so resampling them acts as a low-pass filter and removes fine detail.
Early in the generation, this loss is repaid: a diffusion model decides coarse scales before fine ones \citep{rissanen2023generative,dieleman2024spectral}, so the detail is not decided yet, and the next steps generate it again.
Later, the model keeps the detail that it is given, and what a move removes is missing from the final image.
The rig therefore stops at the freeze level, set once per model (\cref{app:implementation}): from the first step at or below it, the camera poses stay fixed, and every step still fuses the views.

\subsection{Learned Resampling}
\label{sec:learned}

The resampler $S_v$ computes every view from $X$ at every step, and the fusion applies it and its transpose (\cref{eq:resample,eq:fuse}).
What it loses is lost again at every move of the rig (\cref{sec:cameras}).
Triangle resampling, the barycentric interpolation of the three lattice points around the ray of a pixel, blurs the signal and treats a latent as an image, which it is not \citep{kouzelis2025eqvae}.
A network that upsamples latents \citep{razin2026lua} is nonlinear, so the fusion would not be a least-squares problem.
We keep the linear form of triangle resampling and learn a correction over twelve taps (\cref{fig:resampling}): for pixel $p$ of view $v$, the set $\mathcal T_v(p)$ holds the three points of the triangle that its ray crosses and the nine lattice points around them.
Each tap $j$ has its barycentric weight $w_{pj}$, zero outside the triangle, and its offset $d_{pj}$ from the ray.
At $p$, the view has a local geometry $g_p$: the scale, stretch and direction of the footprint of the pixel on the lattice, from the Jacobian $J_p$ that maps a step of one pixel to a displacement on the lattice.
A small network maps them to the coefficients $\alpha_b$ of learned matrices $M_b$ that mix the channels:
\begin{equation}
  (S_v X)_p = \sum_{j \in \mathcal T_v(p)} \Bigl( w_{pj}\,\Id + \sum_{b} \alpha_b(d_{pj}, g_p)\,M_b \Bigr) X_j .
  \label{eq:kernel}
\end{equation}
The network sees only the geometry, never the content, so the weights of the resampler do not depend on $X$ and it stays linear in $X$; its coefficients sum to zero over the taps, so that a constant signal is resampled exactly; and its correction starts at zero, so that training starts from triangle resampling (\cref{app:resampling}).
Since it depends on a view only through $d_{pj}$ and $J_p$, one network serves every pixel, pose and rig.

\subsection{Training the Resampler}
\label{sec:training}

The resampler is the only trained part of \method{}: it is trained once per autoencoder, with the autoencoder frozen and without the diffusion model, on panoramas from Poly Haven \citep{polyhaven}.
Each training step, a \emph{relay}, reproduces what the resampler does between two denoising steps of a generation (\cref{fig:resampling}): the views of a rig are rendered from a panorama and encoded, the resampler fuses them into a signal $X$ by \cref{eq:fuse}, the rig moves, and the resampler computes the views $z = S_v X$ at the new pose.
Each view is compared with the encoding $z^\star = \Enc(I^\star)$ of the image $I^\star$ rendered there, with $\Enc$ and $\Dec$ the encoder and the decoder of the autoencoder.
With the weights $\mu$, $\gamma$ and $\lambda_{\mathrm p}$, a term $\ell_{\mathrm{dist}}$ that matches the mean and the log variance of each channel over the pixels of the view (\cref{app:resampling}), and the perceptual distance LPIPS of \citet{zhang2018unreasonable}, the loss is
\begin{equation}
  \begin{aligned}
    \ell = {} & \underbrace{\mu\lVert z - z^\star \rVert^2}_{\text{latent fidelity}}
                + \underbrace{\gamma\,\ell_{\mathrm{dist}}}_{\text{channel statistics}} \\
              & + \underbrace{\lVert \Dec(z) - I^\star \rVert_1
                + \lambda_{\mathrm p} \LPIPS\bigl(\Dec(z), I^\star\bigr)}_{\text{decoded view}} .
  \end{aligned}
  \label{eq:loss}
\end{equation}
A first phase trains the resampling alone, with a fusion that takes no gradient; a second unrolls the fusion and lets the gradient flow through it, so that the resampler learns what the fusion should store as well as how to resample it.
Each training step draws a rig from several fields of view and view sizes, so that one resampler serves every rig (\cref{app:resampling}).
For a video autoencoder, the views are clips, and the resampler acts on each latent frame.
 \section{Results}
\label{sec:experiments}

We run \method{} from text with the image models FLUX.1 and FLUX.2 \citep{blackforestlabs2024flux,blackforestlabs2025flux2} and with the video model Wan 2.2, in its A14B variant \citep{wan2025wan}; \cref{fig:teaser} shows panoramas and frames of panoramic videos.

\begin{table*}[t]
  \caption{Every method on the 20 prompt sets of SphereDiff, one run each with seed $0$, without selection, in its own rig, scored in views of $90^\circ$: the $14$ of LF-MD's evaluation and $32$ in random directions.
    CLIP: agreement of a view with the prompt of its band; Aesth.\ and MUSIQ: image quality; Dist.\ and Cont.: distortion and continuity, from $1$ to $5$, judged by Qwen2.5-VL-7B (LF-MD uses Qwen2.5-VL without stating its size); every score is better when higher.
    Mean over the panoramas $\pm$ its standard error; in bold, a best mean that a paired $t$-test over the prompt sets puts above every other method ($p < 0.05$).
    LF-MD$^*$: our reimplementation.
    Time: median seconds of generation on one H100.
    StochSync, which fills only the band around the horizon, is left out.}
  \label{tab:metrics}
  \centering
  \footnotesize
  \setlength{\tabcolsep}{2.5pt}
\renewcommand{\arraystretch}{1.3}
  \begin{tabular}{@{}lccccccccccr@{}}
\toprule
& \multicolumn{5}{c}{14 views of LF-MD} & \multicolumn{5}{c}{32 random views} & \\
\cmidrule(lr){2-6}\cmidrule(lr){7-11}
& CLIP & Aesth. & MUSIQ & Dist. & Cont. & CLIP & Aesth. & MUSIQ & Dist. & Cont. & Time (s) \\
\midrule
\multicolumn{12}{@{}l}{\textit{FLUX.1}} \\
SphereDiff & 23.50{\scriptsize$\pm$0.60} & 5.25{\scriptsize$\pm$0.09} & 50.3{\scriptsize$\pm$1.8} & 4.22{\scriptsize$\pm$0.11} & 4.68{\scriptsize$\pm$0.06} & 23.69{\scriptsize$\pm$0.70} & 5.52{\scriptsize$\pm$0.09} & 53.1{\scriptsize$\pm$1.8} & 4.16{\scriptsize$\pm$0.12} & 4.72{\scriptsize$\pm$0.07} & 394 \\
LF-MD$^*$ & 23.77{\scriptsize$\pm$0.53} & 5.60{\scriptsize$\pm$0.05} & 63.6{\scriptsize$\pm$1.3} & 3.73{\scriptsize$\pm$0.13} & 3.99{\scriptsize$\pm$0.14} & 23.61{\scriptsize$\pm$0.65} & 5.76{\scriptsize$\pm$0.06} & 65.4{\scriptsize$\pm$1.2} & 3.74{\scriptsize$\pm$0.11} & 3.88{\scriptsize$\pm$0.12} & 23 \\
DynamicScaler & 23.63{\scriptsize$\pm$0.59} & 5.93{\scriptsize$\pm$0.06} & \textbf{68.0}{\scriptsize$\pm$0.9} & 4.14{\scriptsize$\pm$0.12} & 4.74{\scriptsize$\pm$0.07} & 24.28{\scriptsize$\pm$0.70} & 6.10{\scriptsize$\pm$0.06} & \textbf{68.3}{\scriptsize$\pm$0.9} & 4.40{\scriptsize$\pm$0.14} & 4.84{\scriptsize$\pm$0.05} & 161 \\
\textbf{\method{}} & \textbf{25.02}{\scriptsize$\pm$0.44} & \textbf{6.03}{\scriptsize$\pm$0.06} & 63.8{\scriptsize$\pm$1.6} & \textbf{4.61}{\scriptsize$\pm$0.10} & \textbf{4.90}{\scriptsize$\pm$0.05} & \textbf{25.05}{\scriptsize$\pm$0.59} & \textbf{6.20}{\scriptsize$\pm$0.05} & 66.3{\scriptsize$\pm$1.4} & \textbf{4.68}{\scriptsize$\pm$0.08} & \textbf{4.96}{\scriptsize$\pm$0.02} & 224 \\
\midrule
\multicolumn{12}{@{}l}{\textit{FLUX.2}} \\
SphereDiff & 24.64{\scriptsize$\pm$0.58} & 5.47{\scriptsize$\pm$0.07} & 50.6{\scriptsize$\pm$1.8} & \textbf{4.55}{\scriptsize$\pm$0.10} & \textbf{4.88}{\scriptsize$\pm$0.04} & 25.05{\scriptsize$\pm$0.67} & 5.74{\scriptsize$\pm$0.06} & 54.8{\scriptsize$\pm$1.6} & 4.36{\scriptsize$\pm$0.11} & 4.82{\scriptsize$\pm$0.06} & 1242 \\
LF-MD$^*$ & 23.84{\scriptsize$\pm$0.67} & 5.34{\scriptsize$\pm$0.07} & 52.1{\scriptsize$\pm$1.7} & 3.67{\scriptsize$\pm$0.11} & 3.82{\scriptsize$\pm$0.13} & 23.69{\scriptsize$\pm$0.71} & 5.48{\scriptsize$\pm$0.06} & 55.6{\scriptsize$\pm$1.6} & 3.32{\scriptsize$\pm$0.12} & 3.34{\scriptsize$\pm$0.17} & 71 \\
DynamicScaler & 23.91{\scriptsize$\pm$0.53} & 5.63{\scriptsize$\pm$0.06} & 58.0{\scriptsize$\pm$1.7} & 4.02{\scriptsize$\pm$0.09} & 4.66{\scriptsize$\pm$0.08} & 24.64{\scriptsize$\pm$0.59} & 5.79{\scriptsize$\pm$0.06} & 57.6{\scriptsize$\pm$1.9} & 4.04{\scriptsize$\pm$0.13} & 4.61{\scriptsize$\pm$0.08} & 488 \\
\textbf{\method{}} & \textbf{25.48}{\scriptsize$\pm$0.46} & 5.59{\scriptsize$\pm$0.06} & 57.0{\scriptsize$\pm$1.5} & 4.28{\scriptsize$\pm$0.13} & 4.70{\scriptsize$\pm$0.08} & \textbf{25.77}{\scriptsize$\pm$0.60} & 5.84{\scriptsize$\pm$0.05} & \textbf{60.1}{\scriptsize$\pm$1.5} & 4.26{\scriptsize$\pm$0.12} & 4.78{\scriptsize$\pm$0.06} & 462 \\
\bottomrule
\end{tabular}
 \end{table*}

\begin{figure}[t]
  \centering
  \setlength{\tabcolsep}{1pt}
\begin{tabular}{@{}cc@{}}
    \multicolumn{2}{c}{\begin{tabular}[t]{@{}c@{}}\includegraphics[width=0.478\textwidth]{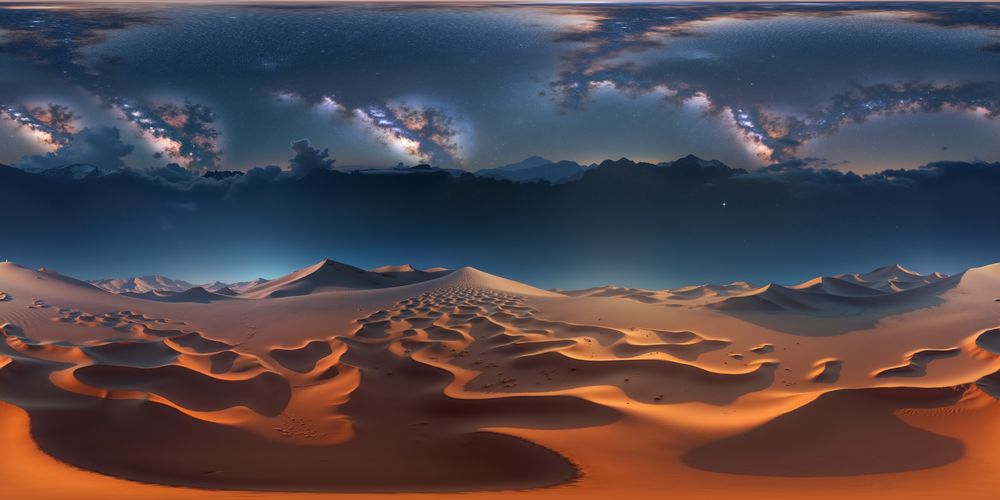}\\[-1pt]{\footnotesize\textbf{\method{}}}\end{tabular}} \\ \addlinespace[6pt]
    \begin{tabular}[t]{@{}c@{}}\includegraphics[width=0.238\textwidth]{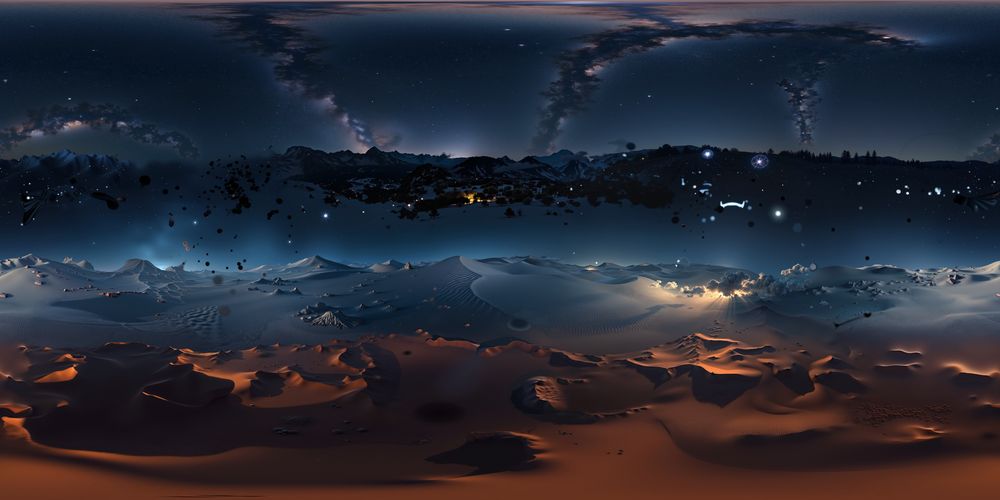}\\[-1pt]{\scriptsize Triangle resampling}\end{tabular} & \begin{tabular}[t]{@{}c@{}}\includegraphics[width=0.238\textwidth]{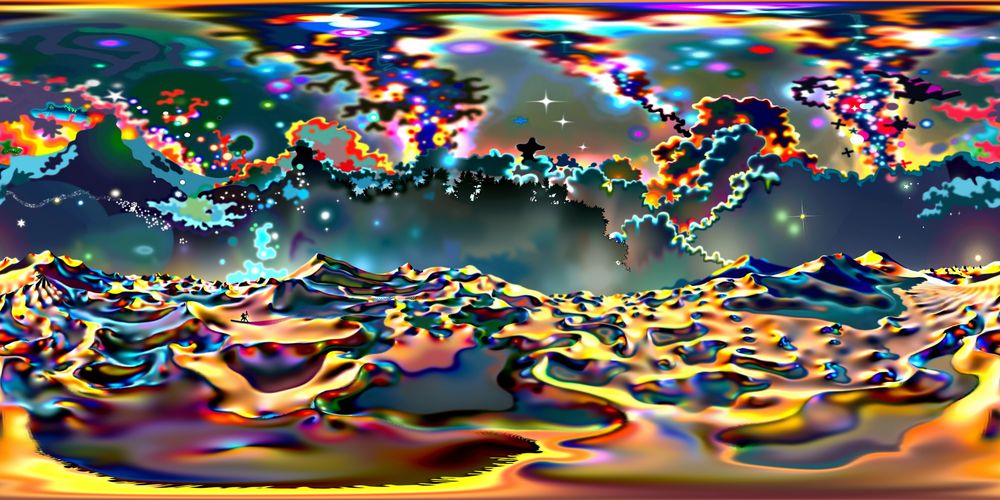}\\[-1pt]{\scriptsize No memory}\end{tabular} \\ \addlinespace[5pt]
    \begin{tabular}[t]{@{}c@{}}\includegraphics[width=0.238\textwidth]{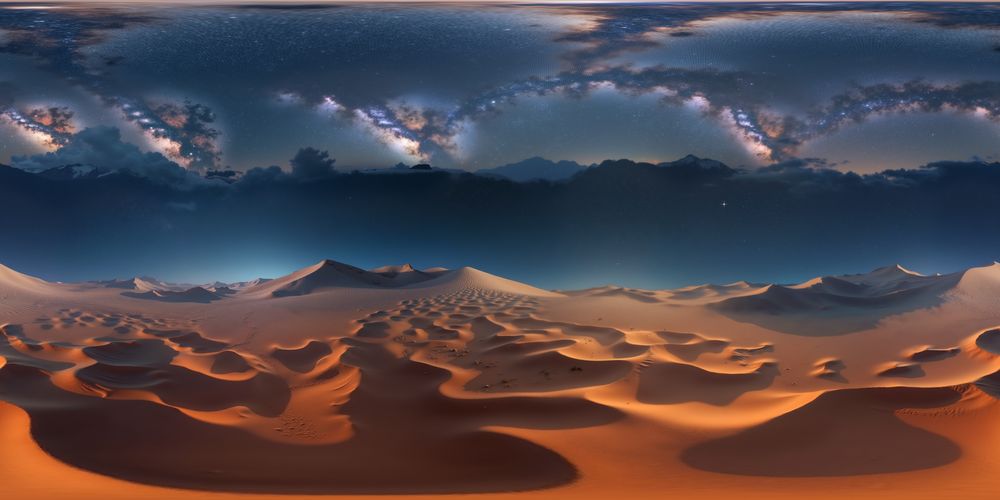}\\[-1pt]{\scriptsize Memory folded into the signal}\end{tabular} & \begin{tabular}[t]{@{}c@{}}\includegraphics[width=0.238\textwidth]{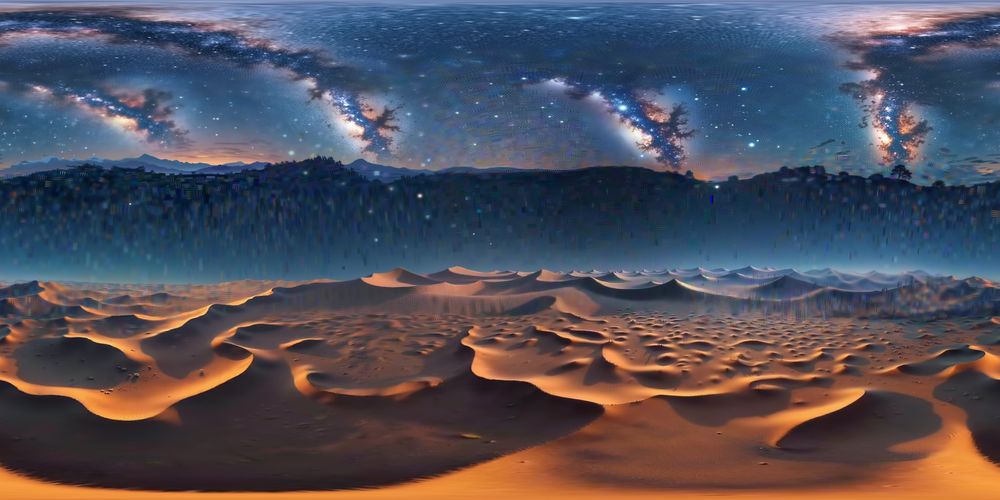}\\[-1pt]{\scriptsize Noise interpolated from the lattice}\end{tabular} \\ \addlinespace[5pt]
    \begin{tabular}[t]{@{}c@{}}\includegraphics[width=0.238\textwidth]{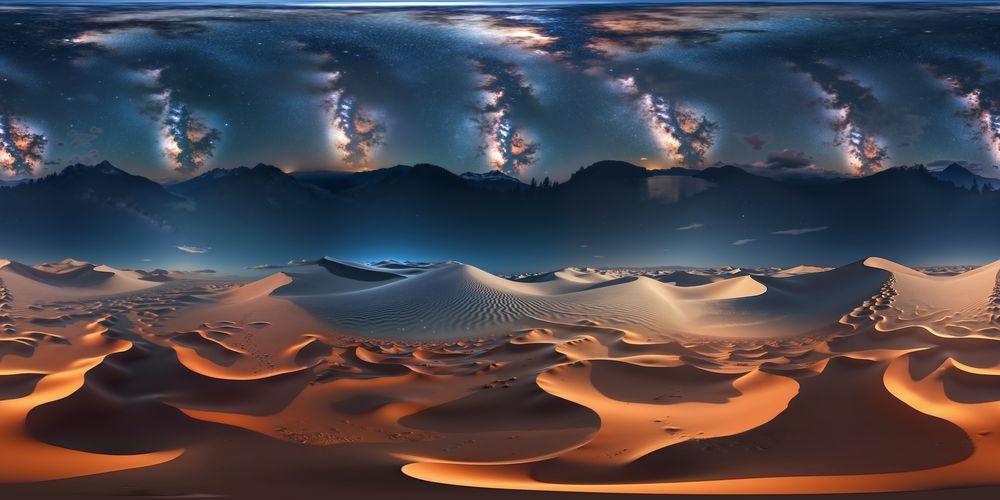}\\[-1pt]{\scriptsize Still cameras}\end{tabular} & \begin{tabular}[t]{@{}c@{}}\includegraphics[width=0.238\textwidth]{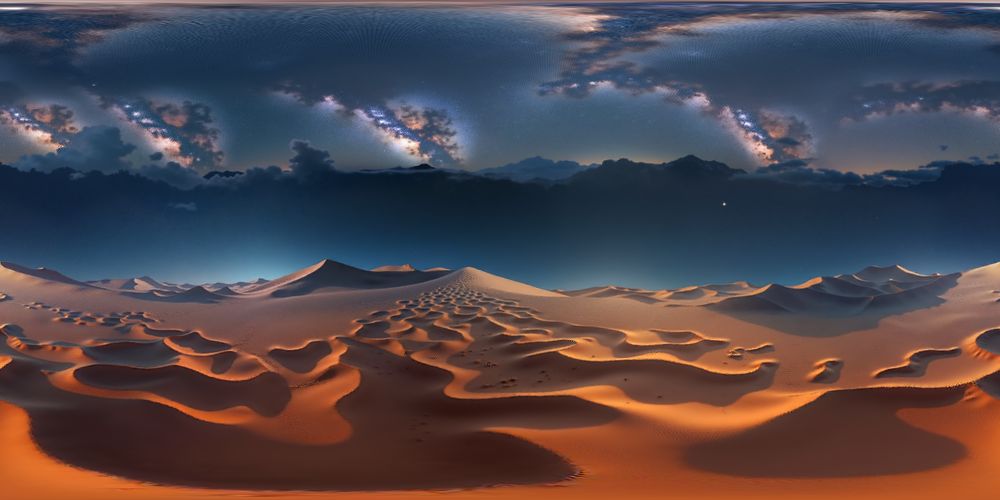}\\[-1pt]{\scriptsize Cameras never stopped}\end{tabular}
  \end{tabular}
  \caption{One component of \method{} changed at a time, on FLUX.1, with the desert prompt and the seed of \cref{fig:comparison}.
    The interpolated noise comes with the memory folded, since the fine cells need the integral noise.}
  \label{fig:components}
\end{figure}

\paragraph{Setup.}
We compare \method{} with four training-free methods, SphereDiff \citep{park2026spherediff}, LF-MD \citep{hayakawa2026linear}, StochSync \citep{yeo2025stochsync} and DynamicScaler \citep{liu2025dynamicscaler}, run in our ports of their code (\cref{app:implementation}).
To compare at the same fields of view and number of views, \method{} also runs in the rigs of the two baselines whose views it can take: the 89 views of $80^\circ$ of SphereDiff and the 14 views of $90^\circ$ of LF-MD.
DynamicScaler, whose later windows are planar, is shown next to \method{} in its own rig of 22 views of $60^\circ$, and StochSync, which covers only the band around the horizon, in \cref{app:results}.
We do not compare with SpheRoPE \citep{hirschorn2026spherope}, which generates the whole panorama in one pass instead of tiling the sphere into views.
Two of the three prompts come from the evaluation of SphereDiff, whose prompts describe the sphere band by band, and the third is ours; we chose them by looking at the panoramas of \method{}, and every method ran once on each, with the same seed.
\Cref{fig:bands} shows \method{} on all 20 prompt sets of SphereDiff, and \cref{tab:metrics} measures every method on them, both without selection.

\paragraph{Comparison.}
In SphereDiff's rig, \method{} draws the Milky Way as one arch over the desert, where SphereDiff fills the sky with a dense field of stars, and it keeps the contrast of the apartment, which SphereDiff washes out (\cref{fig:comparison}).
In LF-MD's rig, it keeps the walls of the apartment straight where LF-MD bends them along the borders of its views; in the sky of the desert, both leave outlines of views, LF-MD across the whole sky and \method{} in a band above the horizon.
DynamicScaler gives sharp horizons, but its desert sky has no Milky Way, and its poles show streaks that converge to the pole, where \method{} keeps a sky or a ceiling and a ground or a floor (\cref{fig:poles_flux1}).
In its own rig, \method{} is less coherent in the sky of the desert, where the Milky Way comes in several pieces.
On the lavender field, whose prompt for the band below the horizon repeats that of the horizon, it draws a second horizon in the rigs whose views of that band do not reach the horizon, ours and LF-MD's, and none in SphereDiff's (\cref{fig:comparison_flux1}).

\paragraph{Measures.}
\Cref{tab:metrics} follows the evaluation of LF-MD: every view is scored for its agreement with the prompt of its band (CLIP), for its image quality (LAION aesthetic predictor, MUSIQ), and for its distortion and continuity, judged by a vision-language model.
LF-MD's $14$ views are also its generation views, so the borders of its views, where the outlines of \cref{fig:comparison} lie, never reach the centre of a scored view; we also score $32$ views in random directions, which cross the borders of every rig.
On both backbones and both sets of views, \method{} has the highest CLIP score, above every other method in a paired $t$-test over the prompt sets.
On FLUX.1, it also has the best aesthetic, distortion and continuity scores on both sets of views, and DynamicScaler the best MUSIQ score.
On FLUX.2, SphereDiff leads distortion and continuity on the $14$ views, and \method{} MUSIQ on the random views; its other leads are not significant.
On FLUX.2, the continuity score of LF-MD falls from $3.82$ on its own views to $3.34$ on the random ones, while those of the other methods change by less than $0.1$.
\method{} is $9.7$ and $6.5$ times slower than LF-MD, which fuses only its first five steps, and $1.8$ and $2.7$ times faster than SphereDiff.

\paragraph{Components.}
\Cref{fig:components} changes one component of \method{} at a time, on the desert.
Without the memory, the colours saturate and the scene breaks into flat patches.
With the noise interpolated from the lattice, blocky patterns cover the sky.
With triangle resampling, the scene darkens and dark specks appear above the horizon.
With still cameras, each of the six views of the upper ring draws its own piece of the Milky Way; with the moving rig, the pieces are fewer and no longer follow the views.
With the memory folded into the signal, or with cameras that never stop, the panorama stays close to that of \method{}: on one prompt and one seed, these two choices show no visible effect.
 \section{Conclusion and Limitations}
\label{sec:conclusion}

\method{} generates $360^\circ$ panoramas and panoramic videos with a frozen model by fusing the clean signal and never the noise.
Every view draws exact white noise from one shared field, only the clean estimates of the views are fused, and a memory keeps each update close to the model's sampler.
A linear resampler learned for latents, the only trained part, replaces plain interpolation.

\paragraph{Limitations.}
Every step denoises all the views of the rig, so a panorama costs many times as much as a single image.
Where overlapping views disagree, an update follows the sampler only approximately, since every view takes the fused signal in place of its own estimate.
The learned resampling must be trained once for each autoencoder, and the freeze level of the cameras must be set once for each model.
The measures use one seed per prompt set and automatic scores only, and the ablations are shown on one prompt.

\section*{Acknowledgements}

\begin{sloppypar}
  This work has been partially supported by the VISA DEEP chair (grant $\text{ANR-20-CHIA-0022}$), the PostGenAI@Paris cluster (grant $\text{ANR-23-IACL-0007}$; France 2030), and funded by the French National Research Agency (ANR) under the Renaissance project (grant $\text{ANR-23-CE23-0023}$; France 2030).
\end{sloppypar}

This project was provided with computing HPC \& AI and storage resources by GENCI at IDRIS thanks to the grants $\text{2025-AD011017131}$ and $\text{2025-AD011016538}$ on the supercomputer Jean Zay's H100 partition.

\section*{Impact Statement}

This work makes it easier to generate $360^\circ$ panoramas and panoramic videos with existing open-weight models, for uses such as virtual reality and environment maps.
Since it leaves the model unchanged, its outputs share the biases, the licence and the risks of misuse of the model's own images and videos, and the same practices, such as labelling generated content, apply to them.

\section*{AI Use Statement}

AI assistants were used to write and test code, to run and summarise experiments, to draft figures, and to draft and edit parts of the text.
The authors checked every result, derivation and statement of the paper and take full responsibility for its content.
 
\bibliography{main}

\begin{thebibliography}{39}
\providecommand{\natexlab}[1]{#1}
\providecommand{\url}[1]{\texttt{#1}}
\expandafter\ifx\csname urlstyle\endcsname\relax
  \providecommand{\doi}[1]{doi: #1}\else
  \providecommand{\doi}{doi: \begingroup \urlstyle{rm}\Url}\fi

\bibitem[Bar-Tal et~al.(2023)Bar-Tal, Yariv, Lipman, and
  Dekel]{bartal2023multidiffusion}
Bar-Tal, O., Yariv, L., Lipman, Y., and Dekel, T.
\newblock {MultiDiffusion}: Fusing diffusion paths for controlled image
  generation.
\newblock In \emph{Proceedings of the 40th International Conference on Machine
  Learning (ICML)}, pp.\  1737--1752, 2023.

\bibitem[{Black Forest Labs}(2024)]{blackforestlabs2024flux}
{Black Forest Labs}.
\newblock {FLUX}.
\newblock \url{https://github.com/black-forest-labs/flux}, 2024.

\bibitem[{Black Forest Labs}(2025)]{blackforestlabs2025flux2}
{Black Forest Labs}.
\newblock {FLUX.2}: Frontier visual intelligence.
\newblock \url{https://bfl.ai/blog/flux-2}, 2025.

\bibitem[Burgert et~al.(2025)Burgert, Xu, Xian, Pilarski, Clausen, He, Ma,
  Deng, Li, Mousavi, Ryoo, Debevec, and Yu]{burgert2025gowiththeflow}
Burgert, R., Xu, Y., Xian, W., Pilarski, O., Clausen, P., He, M., Ma, L., Deng,
  Y., Li, L., Mousavi, M., Ryoo, M., Debevec, P., and Yu, N.
\newblock Go-with-the-flow: Motion-controllable video diffusion models using
  real-time warped noise.
\newblock In \emph{Proceedings of the IEEE/CVF Conference on Computer Vision
  and Pattern Recognition (CVPR)}, pp.\  13--23, 2025.

\bibitem[{\c{C}}apuk et~al.(2025){\c{C}}apuk, Bond, K{\i}z{\i}l,
  G{\"o}{\c{c}}en, Erdem, and Erdem]{capuk2025tandit}
{\c{C}}apuk, H., Bond, A., K{\i}z{\i}l, M.~B., G{\"o}{\c{c}}en, E., Erdem, E.,
  and Erdem, A.
\newblock {TanDiT}: Tangent-plane diffusion transformer for high-quality
  360$^\circ$ panorama generation.
\newblock \emph{arXiv preprint arXiv:2506.21681}, 2025.

\bibitem[Chang et~al.(2024)Chang, Tang, Gross, and Azevedo]{chang2024warped}
Chang, P., Tang, J., Gross, M., and Azevedo, V.~C.
\newblock How {I} warped your noise: a temporally-correlated noise prior for
  diffusion models.
\newblock In \emph{International Conference on Learning Representations
  (ICLR)}, 2024.

\bibitem[Chen et~al.(2021)Chen, Liu, and Wang]{chen2021learning}
Chen, Y., Liu, S., and Wang, X.
\newblock Learning continuous image representation with local implicit image
  function.
\newblock In \emph{Proceedings of the IEEE/CVF Conference on Computer Vision
  and Pattern Recognition (CVPR)}, pp.\  8628--8638, 2021.

\bibitem[Dieleman(2024)]{dieleman2024spectral}
Dieleman, S.
\newblock Diffusion is spectral autoregression.
\newblock \url{https://sander.ai/2024/09/02/spectral-autoregression.html},
  2024.
\newblock Blog post.

\bibitem[Esser et~al.(2024)Esser, Kulal, Blattmann, Entezari, M{\"u}ller,
  Saini, Levi, Lorenz, Sauer, Boesel, Podell, Dockhorn, English, and
  Rombach]{esser2024scaling}
Esser, P., Kulal, S., Blattmann, A., Entezari, R., M{\"u}ller, J., Saini, H.,
  Levi, Y., Lorenz, D., Sauer, A., Boesel, F., Podell, D., Dockhorn, T.,
  English, Z., and Rombach, R.
\newblock Scaling rectified flow transformers for high-resolution image
  synthesis.
\newblock In \emph{Proceedings of the 41st International Conference on Machine
  Learning (ICML)}, pp.\  12606--12633, 2024.

\bibitem[Feng et~al.(2026)Feng, Zhang, Li, Du, and Qi]{feng2026dit360}
Feng, H., Zhang, D., Li, X., Du, B., and Qi, L.
\newblock {DiT360}: High-fidelity panoramic image generation via hybrid
  training.
\newblock In \emph{Proceedings of the IEEE/CVF Conference on Computer Vision
  and Pattern Recognition (CVPR)}, pp.\  23367--23377, 2026.

\bibitem[Fong \& Saunders(2011)Fong and Saunders]{fong2011lsmr}
Fong, D. C.-L. and Saunders, M.
\newblock {LSMR}: An iterative algorithm for sparse least-squares problems.
\newblock \emph{SIAM Journal on Scientific Computing}, 33\penalty0
  (5):\penalty0 2950--2971, 2011.

\bibitem[Frolov et~al.(2025)Frolov, Moser, and Dengel]{frolov2025spotdiffusion}
Frolov, S., Moser, B.~B., and Dengel, A.
\newblock {SpotDiffusion}: A fast approach for seamless panorama generation
  over time.
\newblock In \emph{Proceedings of the Winter Conference on Applications of
  Computer Vision (WACV)}, pp.\  2073--2081, 2025.

\bibitem[G{\'o}rski et~al.(2005)G{\'o}rski, Hivon, Banday, Wandelt, Hansen,
  Reinecke, and Bartelmann]{gorski2005healpix}
G{\'o}rski, K.~M., Hivon, E., Banday, A.~J., Wandelt, B.~D., Hansen, F.~K.,
  Reinecke, M., and Bartelmann, M.
\newblock {HEALPix}: A framework for high-resolution discretization and fast
  analysis of data distributed on the sphere.
\newblock \emph{The Astrophysical Journal}, 622\penalty0 (2):\penalty0
  759--771, 2005.

\bibitem[Hayakawa et~al.(2026)Hayakawa, Mukuta, and Harada]{hayakawa2026linear}
Hayakawa, A., Mukuta, Y., and Harada, T.
\newblock Linear fusion {MultiDiffusion} for fast training-free spherical
  panorama generation.
\newblock In \emph{Computer Vision -- ECCV 2026}, Lecture Notes in Computer
  Science, pp.\  439--455. Springer, 2026.

\bibitem[Hirschorn et~al.(2026)Hirschorn, Olender, Alshan, Ideses, Fritz, and
  Benaim]{hirschorn2026spherope}
Hirschorn, O., Olender, A., Alshan, E., Ideses, I., Fritz, L., and Benaim, S.
\newblock {SpheRoPE}: Zero-shot optimization-free 360 panorama generation with
  spherical {RoPE}.
\newblock \emph{arXiv preprint arXiv:2606.32033}, 2026.

\bibitem[Ho et~al.(2020)Ho, Jain, and Abbeel]{ho2020denoising}
Ho, J., Jain, A., and Abbeel, P.
\newblock Denoising diffusion probabilistic models.
\newblock In \emph{Advances in Neural Information Processing Systems},
  volume~33, pp.\  6840--6851, 2020.

\bibitem[Jaderberg et~al.(2015)Jaderberg, Simonyan, Zisserman, and
  Kavukcuoglu]{jaderberg2015spatial}
Jaderberg, M., Simonyan, K., Zisserman, A., and Kavukcuoglu, K.
\newblock Spatial transformer networks.
\newblock In \emph{Advances in Neural Information Processing Systems},
  volume~28, 2015.

\bibitem[Kalischek et~al.(2025)Kalischek, Oechsle, Manhardt, Henzler,
  Schindler, and Tombari]{kalischek2025cubediff}
Kalischek, N., Oechsle, M., Manhardt, F., Henzler, P., Schindler, K., and
  Tombari, F.
\newblock {CubeDiff}: Repurposing diffusion-based image models for panorama
  generation.
\newblock In \emph{International Conference on Learning Representations
  (ICLR)}, 2025.

\bibitem[Karras et~al.(2022)Karras, Aittala, Aila, and
  Laine]{karras2022elucidating}
Karras, T., Aittala, M., Aila, T., and Laine, S.
\newblock Elucidating the design space of diffusion-based generative models.
\newblock In \emph{Advances in Neural Information Processing Systems},
  volume~35, pp.\  26565--26577, 2022.

\bibitem[Kim et~al.(2024)Kim, Koo, Yeo, and Sung]{kim2024synctweedies}
Kim, J., Koo, J., Yeo, K., and Sung, M.
\newblock {SyncTweedies}: A general generative framework based on synchronized
  diffusions.
\newblock In \emph{Advances in Neural Information Processing Systems},
  volume~37, pp.\  95198--95237, 2024.

\bibitem[Kouzelis et~al.(2025)Kouzelis, Kakogeorgiou, Gidaris, and
  Komodakis]{kouzelis2025eqvae}
Kouzelis, T., Kakogeorgiou, I., Gidaris, S., and Komodakis, N.
\newblock {EQ-VAE}: Equivariance regularized latent space for improved
  generative image modeling.
\newblock In \emph{Proceedings of the 42nd International Conference on Machine
  Learning (ICML)}, pp.\  31648--31666, 2025.

\bibitem[Lee et~al.(2023)Lee, Kim, Kim, and Sung]{lee2023syncdiffusion}
Lee, Y., Kim, K., Kim, H., and Sung, M.
\newblock {SyncDiffusion}: Coherent montage via synchronized joint diffusions.
\newblock In \emph{Advances in Neural Information Processing Systems},
  volume~36, pp.\  50648--50660, 2023.

\bibitem[Lipman et~al.(2023)Lipman, Chen, Ben-Hamu, Nickel, and
  Le]{lipman2023flow}
Lipman, Y., Chen, R. T.~Q., Ben-Hamu, H., Nickel, M., and Le, M.
\newblock Flow matching for generative modeling.
\newblock In \emph{International Conference on Learning Representations
  (ICLR)}, 2023.

\bibitem[Liu et~al.(2025)Liu, Lin, Li, and Yang]{liu2025dynamicscaler}
Liu, J., Lin, S., Li, Y., and Yang, M.-H.
\newblock {DynamicScaler}: Seamless and scalable video generation for panoramic
  scenes.
\newblock In \emph{Proceedings of the IEEE/CVF Conference on Computer Vision
  and Pattern Recognition (CVPR)}, pp.\  6144--6153, 2025.

\bibitem[Park et~al.(2026)Park, Kang, Yun, Hwang, and Choo]{park2026spherediff}
Park, M., Kang, T., Yun, J., Hwang, S., and Choo, J.
\newblock {SphereDiff}: Tuning-free 360$^\circ$ static and dynamic panorama
  generation via spherical latent representation.
\newblock In \emph{Proceedings of the AAAI Conference on Artificial
  Intelligence}, volume~40, pp.\  8305--8313, 2026.

\bibitem[{Poly Haven}(2026)]{polyhaven}
{Poly Haven}.
\newblock {Poly Haven}: {HDRI} panoramas.
\newblock \url{https://polyhaven.com}, 2026.
\newblock Public domain (CC0) panoramas.

\bibitem[Razin et~al.(2026)Razin, Kazantsev, and Makarov]{razin2026lua}
Razin, A., Kazantsev, D., and Makarov, I.
\newblock {LUA}: Latent upscaling adapter for diffusion-based image synthesis.
\newblock In \emph{Computer Vision -- ECCV 2026}, volume 17008 of \emph{Lecture
  Notes in Computer Science}. Springer, 2026.

\bibitem[Rissanen et~al.(2023)Rissanen, Heinonen, and
  Solin]{rissanen2023generative}
Rissanen, S., Heinonen, M., and Solin, A.
\newblock Generative modelling with inverse heat dissipation.
\newblock In \emph{International Conference on Learning Representations
  (ICLR)}, 2023.

\bibitem[Rombach et~al.(2022)Rombach, Blattmann, Lorenz, Esser, and
  Ommer]{rombach2022latent}
Rombach, R., Blattmann, A., Lorenz, D., Esser, P., and Ommer, B.
\newblock High-resolution image synthesis with latent diffusion models.
\newblock In \emph{Proceedings of the IEEE/CVF Conference on Computer Vision
  and Pattern Recognition (CVPR)}, pp.\  10684--10695, 2022.

\bibitem[Song et~al.(2021)Song, Meng, and Ermon]{song2021denoising}
Song, J., Meng, C., and Ermon, S.
\newblock Denoising diffusion implicit models.
\newblock In \emph{International Conference on Learning Representations
  (ICLR)}, 2021.

\bibitem[Tan et~al.(2025)Tan, Yang, Wu, He, Guo, Liu, and
  Lin]{tan2025imagine360}
Tan, J., Yang, S., Wu, T., He, J., Guo, Y., Liu, Z., and Lin, D.
\newblock {Imagine360}: Immersive 360 video generation from perspective anchor.
\newblock In \emph{Advances in Neural Information Processing Systems},
  volume~38, pp.\  155116--155134, 2025.

\bibitem[Tang et~al.(2023)Tang, Zhang, Chen, Wang, and
  Furukawa]{tang2023mvdiffusion}
Tang, S., Zhang, F., Chen, J., Wang, P., and Furukawa, Y.
\newblock {MVDiffusion}: Enabling holistic multi-view image generation with
  correspondence-aware diffusion.
\newblock In \emph{Advances in Neural Information Processing Systems},
  volume~36, pp.\  51202--51233, 2023.

\bibitem[{Team Wan} et~al.(2025){Team Wan}, Wang, Ai, Wen, Mao, Xie, Chen, Yu,
  Zhao, Yang, Zeng, Wang, et~al.]{wan2025wan}
{Team Wan}, Wang, A., Ai, B., Wen, B., Mao, C., Xie, C.-W., Chen, D., Yu, F.,
  Zhao, H., Yang, J., Zeng, J., Wang, J., et~al.
\newblock {Wan}: Open and advanced large-scale video generative models.
\newblock \emph{arXiv preprint arXiv:2503.20314}, 2025.

\bibitem[Wang et~al.(2024)Wang, Li, Mou, Cheng, and Zhang]{wang2024360dvd}
Wang, Q., Li, W., Mou, C., Cheng, X., and Zhang, J.
\newblock {360DVD}: Controllable panorama video generation with 360-degree
  video diffusion model.
\newblock In \emph{Proceedings of the IEEE/CVF Conference on Computer Vision
  and Pattern Recognition (CVPR)}, pp.\  6913--6923, 2024.

\bibitem[Xia et~al.(2025)Xia, Weng, Yang, Liu, Zhu, Teng, Jia, Jiang, and
  Shi]{xia2025panowan}
Xia, Y., Weng, S., Yang, S., Liu, J., Zhu, C., Teng, M., Jia, Z., Jiang, H.,
  and Shi, B.
\newblock {PanoWan}: Lifting diffusion video generation models to 360$^\circ$
  with latitude/longitude-aware mechanisms.
\newblock In \emph{Advances in Neural Information Processing Systems},
  volume~38, pp.\  164289--164308, 2025.

\bibitem[Xie et~al.(2025)Xie, Sabour, Huang, Paschalidou, Klar, Iqbal, Fidler,
  and Zeng]{xie2025videopanda}
Xie, K., Sabour, A., Huang, J., Paschalidou, D., Klar, G., Iqbal, U., Fidler,
  S., and Zeng, X.
\newblock {VideoPanda}: Video panoramic diffusion with multi-view attention.
\newblock \emph{arXiv preprint arXiv:2504.11389}, 2025.

\bibitem[Yeo et~al.(2025)Yeo, Kim, and Sung]{yeo2025stochsync}
Yeo, K., Kim, J., and Sung, M.
\newblock {StochSync}: Stochastic diffusion synchronization for image
  generation in arbitrary spaces.
\newblock In \emph{International Conference on Learning Representations
  (ICLR)}, 2025.

\bibitem[Zhang et~al.(2024)Zhang, Wu, Cruz~Gambardella, Huang, Phung, Ouyang,
  and Cai]{zhang2024taming}
Zhang, C., Wu, Q., Cruz~Gambardella, C., Huang, X., Phung, D., Ouyang, W., and
  Cai, J.
\newblock Taming stable diffusion for text to 360$^\circ$ panorama image
  generation.
\newblock In \emph{Proceedings of the IEEE/CVF Conference on Computer Vision
  and Pattern Recognition (CVPR)}, pp.\  6347--6357, 2024.

\bibitem[Zhang et~al.(2018)Zhang, Isola, Efros, Shechtman, and
  Wang]{zhang2018unreasonable}
Zhang, R., Isola, P., Efros, A.~A., Shechtman, E., and Wang, O.
\newblock The unreasonable effectiveness of deep features as a perceptual
  metric.
\newblock In \emph{Proceedings of the IEEE Conference on Computer Vision and
  Pattern Recognition (CVPR)}, pp.\  586--595, 2018.

\end{thebibliography}
\bibliographystyle{icml2027}

\newpage
\appendix
\crefalias{section}{appendix}  \onecolumn

\section{Implementation Details}
\label{app:implementation}

\paragraph{Rigs and schedules.}
Images are generated in $50$ steps, on a rig of $22$ views of $60^\circ$ and $768$ pixels or of $14$ views of $90^\circ$ and $512$ pixels.
The $22$ views of $60^\circ$ lie $8$ on the horizon, $6$ at a pitch of $45^\circ$, $6$ at $-45^\circ$, turned by $30^\circ$, and $2$ at the poles.
A prompt set has one prompt for each of five bands, the zenith, the upper band, the horizon, the lower band and the nadir.
Each view carries the prompt of the band of its direction in the upright rig: the zenith or the nadir for the views at the poles, the upper band above a pitch of $20^\circ$, the lower band below $-20^\circ$, and the horizon between, whatever the part of a band that the view also covers; the rotations of the rig do not change it.
In the desert set of SphereDiff, for instance, the zenith and the upper band have the prompt ``a night sky with a lot of stars. milky way galaxy.'', the horizon ``A vast desert landscape stretches under a deep indigo night sky. [\dots]'', and the lower band and the nadir ``an aerial top-down view view of a vast desert landscape stretches at a night time. [\dots]''.
Videos are generated with Wan 2.2 (A14B) in $40$ steps, on the rig of $22$ views of $60^\circ$ at $480$ pixels, as clips of $81$ frames; its two experts, for high and low noise, are used as released.

\paragraph{Lattice.}
A HEALPix grid of resolution $\nside$ has $12\nside^2$ cells.
The lattice has $\rho = 2$ points per latent pixel of the views, which gives $\nside = 138$ for the rig of $22$ views, $64$ for the rig of $14$ views and $86$ for the video rig.
The fine cells have $\nside = 1024$, or $512$ for videos.
The freeze level $\sigma^\star$ is set for each model: $0.60$ for FLUX.1, $0.88$ for FLUX.2 and $0.80$ for Wan 2.2.
Panoramas are rendered at $4096 \times 2048$ pixels and clips at $2048 \times 1024$.

\paragraph{Fusion weights.}
Let $\theta$ be half the field of view of a view, $u_{v,p}$ the position of pixel $p$ in view $v$, measured from the centre of the view and divided by $\tan\theta$, so that $|u_{v,p}| = 1$ at the middle of an edge, $\omega_p$ the direction of the pixel, and $\Delta\Omega_p$ its area on the sphere, whose mean over the pixels of a view is $\overline{\Delta\Omega}$.
With a temperature $\tau$, and the views $v'$ that see $\omega_p$ at the positions $u_{v'}(\omega_p)$, pixel $p$ of view $v$ counts in \cref{eq:fuse} with the weight
\begin{equation}
  W_{v,p} = \frac{\Delta\Omega_p}{\overline{\Delta\Omega}}\,\pi_{v,p},
  \qquad
  \pi_{v,p} = \frac{e^{-|u_{v,p}|/\tau}}{\sum_{v'} e^{-|u_{v'}(\omega_p)|/\tau}} ,
  \label{eq:weights}
\end{equation}
The area turns the sum over pixels into an integral over the sphere: without it, the pixels near the borders of a view, small on the sphere but many, would dominate the fit.
The shares $\pi_{v,p}$ sum to one over the views, so a direction counts once however many views see it, and a view weighs most at its centre, as in the weighting of SphereDiff \citep{park2026spherediff}.

The temperature follows from the overlap of the rig.
Where a view ends, it still holds a share $\pi_b$, and the fused signal jumps there by $\pi_b$ times the disagreement between the views.
For two views whose axes are $\Delta$ apart, the border of one lies at the position $u_b = \tan(\Delta - \theta)/\tan\theta$ in the other, so that
\begin{equation}
  \tau = \frac{1 - u_b}{\ln\bigl((1-\pi_b)/\pi_b\bigr)} .
  \label{eq:tau}
\end{equation}
We take $\pi_b = 10\,\%$: the share of a view then falls from $90\,\%$ to $10\,\%$ across the overlap.
For two neighbouring views on the horizon of the rig of $22$ views, this gives $\tau \approx 0.25$, which we use for every rig.
The fusion uses $\lambda = 10^{-4}$ and $30$ iterations of LSMR \citep{fong2011lsmr}, started from the previous $X$.

\paragraph{Blending.}
After the last step, the decoded views are blended in pixel space with the weighting of SphereDiff \citep{park2026spherediff}: every direction takes the views that see it with the weights $e^{-|u|/0.1}$, normalised to sum to one, so that it comes mostly from the view that sees it most centrally.

\paragraph{Baselines.}
SphereDiff, StochSync and DynamicScaler are ported from their official code, DynamicScaler from video to images; LF-MD, whose code is not released, is our reimplementation.
LF-MD runs five fused steps, then independent ones, as the loop bounds of its Algorithm~1, with an initial noise scaled to unit variance in the views and a latitude weight that we add to its regulariser: with the fused steps stated in its text, our runs were grey.
DynamicScaler runs without the blend of each window with the earlier ones in its merge step on FLUX.1, where the blend gave washed-out panoramas, and in its official setting on FLUX.2.
StochSync covers the band around the horizon only, as in its official setting.

\paragraph{Video latents.}
At every lattice point and fine cell, a video stores the vectors of all its latent frames.
The cameras move between denoising steps and never along video time, so every operator acts alike on each latent frame: the integral noise is independent across frames, the fusion splits into one least-squares problem per frame with the same matrix, and the learned resampling, which acts on one latent frame, is applied frame by frame.

\section{Training the Learned Resampling}
\label{app:resampling}

\paragraph{Data.}
The panoramas are those of Poly Haven \citep{polyhaven}; a tenth of them is held out for validation.
Each training step turns its panorama by a random yaw and compares four views of the new pose.

\paragraph{Network.}
The network of \cref{eq:kernel} is a perceptron with three hidden layers of width $128$ ($96$ for FLUX.2), each followed by a SiLU, and a last linear layer, initialised at zero, that outputs the $B$ coefficients $\alpha_b$: $B = 128$ for FLUX.1 and Wan 2.2, and $64$ for FLUX.2.
Its input is the offset $d_{pj}$ of the tap from the ray, in pixels of the view, and the geometry $g_p = (\log s, \log \eta, \cos 2\phi, \sin 2\phi)$, where $s = \lvert\det J_p\rvert^{1/2}$ is the scale of the footprint in lattice spacings, $\eta$ the ratio of the singular values of $J_p$ and $\phi$ the direction of its major axis.
The coefficients are centred over the twelve taps of a pixel, $\alpha_b \leftarrow \alpha_b - \frac{1}{12}\sum_{j} \alpha_b(d_{pj}, g_p)$, so that they sum to zero.
The $M_b$ are full matrices over the channels, $16 \times 16$ for FLUX.1 and Wan 2.2 and $32 \times 32$ for FLUX.2; $M_1$ starts at the identity, and the others at small random values.
The resampler has $83{,}200$ parameters for FLUX.1 and Wan 2.2, and $91{,}040$ for FLUX.2.
The nine taps around the triangle are the lattice points joined by an edge to one of its vertices, nearest to the ray first; where a vertex has more or fewer than six neighbours, this ring is cut to its nine nearest points or completed with the nearest of the points joined to it.

\paragraph{Rigs and view sizes.}
A step draws a field of view among $40^\circ$, $50^\circ$, $60^\circ$, $70^\circ$, $80^\circ$, $90^\circ$ and $100^\circ$, the rigs of generation, $60^\circ$ and $90^\circ$, most often.
The $100^\circ$ rig takes the directions of the $90^\circ$ rig; the others follow the rule of the $60^\circ$ rig, with neighbouring views three quarters of a field of view apart, on rings of latitude and at the two poles.
The view size is drawn up to the largest that fits on one GPU for the field of view and the phase.
For the video autoencoder, the resampler is trained without the $40^\circ$ rig, on clips of a panorama that turns by half a degree per frame.

\paragraph{Schedule.}
The loss weights of \cref{eq:loss} are $\mu = 1$, $\gamma = 0.1$ and $\lambda_{\mathrm p} = 2$, and its norms are means over the elements; for a video, the L1 term covers all the frames of a clip and LPIPS four of them.
With $m_c$ and $v_c$ the mean and the variance of channel $c$ over the pixels of a view, $\ell_{\mathrm{dist}} = \Mean_c \bigl( (\log v_c(z) - \log v_c(z^\star))^2 + (m_c(z) - m_c(z^\star))^2 \bigr)$.
Both phases use AdamW with a weight decay of $10^{-4}$, gradients clipped at norm $1$, and one rig and one panorama per step, with a learning rate that decays to zero along a cosine, from $10^{-3}$ in the first phase and $5 \times 10^{-4}$ in the second.
The first phase runs $2{,}000$ steps, the second $12{,}000$ for the image autoencoders and $5{,}000$ for the video autoencoder.
The weights kept are an exponential moving average, with a decay of $0.995$.

\section{Additional Results}
\label{app:results}

\begin{figure}[t]
  \centering
  \setlength{\tabcolsep}{1pt}\begin{tabular}{@{}ccccccc@{}}
    \polehead \\
    \rowlabel{0.125}{SphereDiff} & \includegraphics[width=0.125\textwidth]{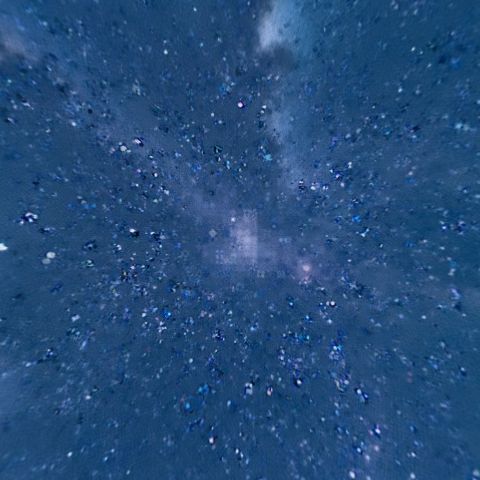} & \includegraphics[width=0.125\textwidth]{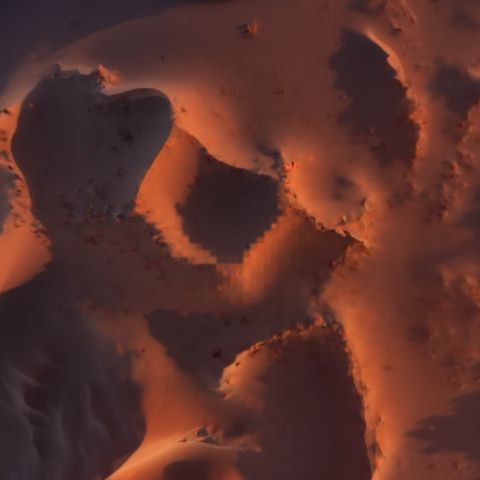} &
  \includegraphics[width=0.125\textwidth]{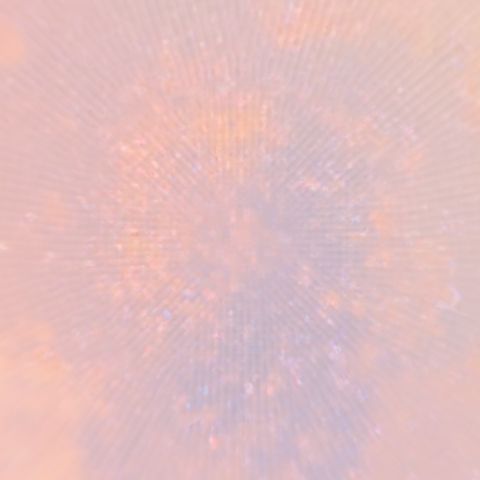} & \includegraphics[width=0.125\textwidth]{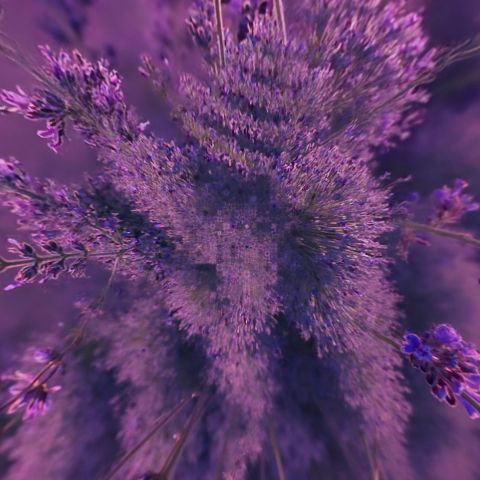} &
  \includegraphics[width=0.125\textwidth]{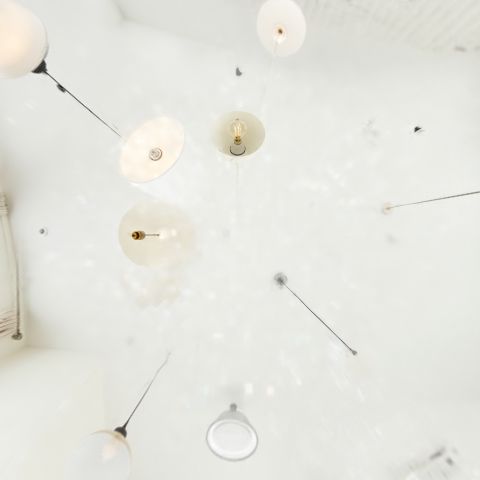} & \includegraphics[width=0.125\textwidth]{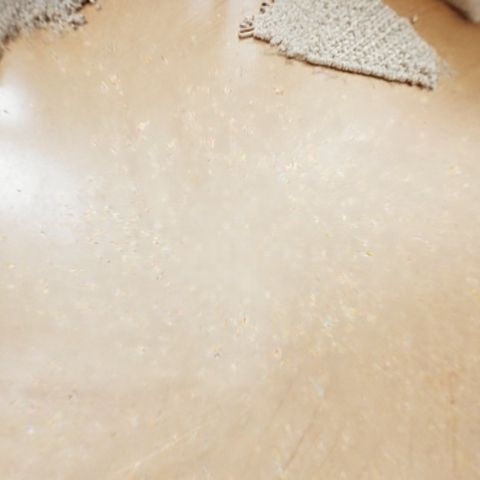} \\
    \rowlabel{0.125}{LF-MD} & \includegraphics[width=0.125\textwidth]{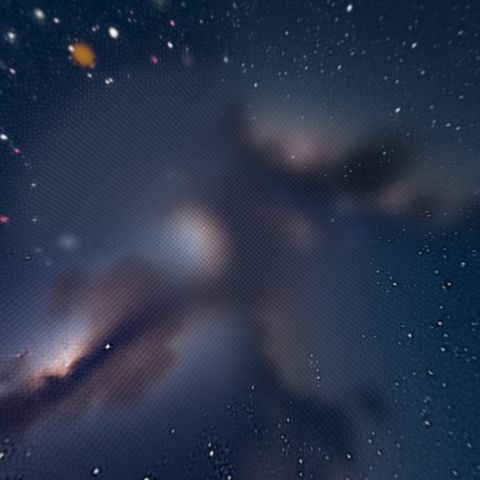} & \includegraphics[width=0.125\textwidth]{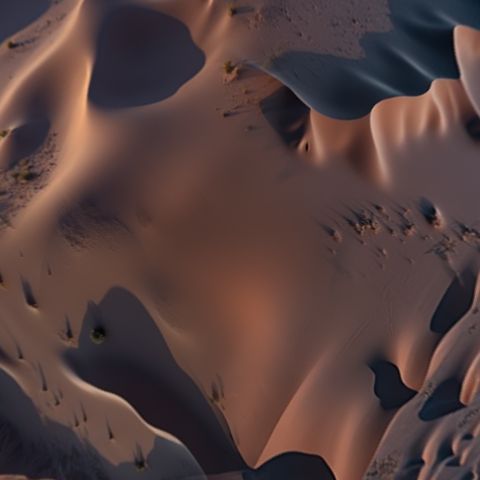} &
  \includegraphics[width=0.125\textwidth]{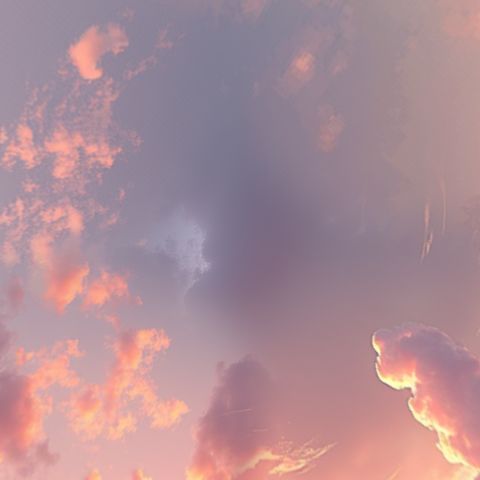} & \includegraphics[width=0.125\textwidth]{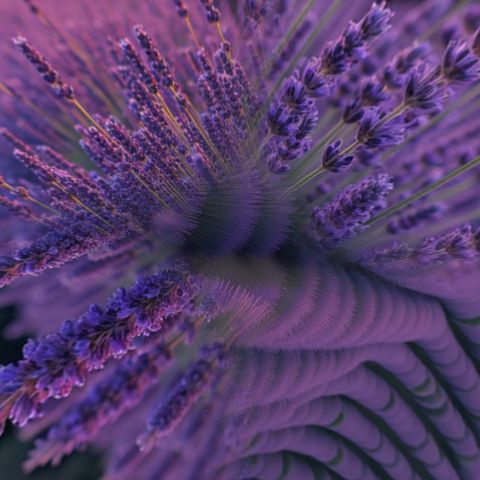} &
  \includegraphics[width=0.125\textwidth]{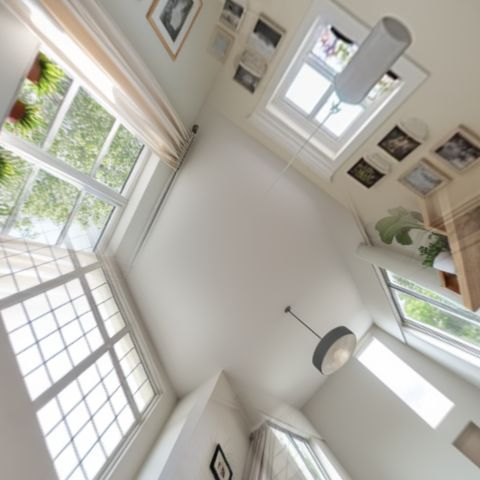} & \includegraphics[width=0.125\textwidth]{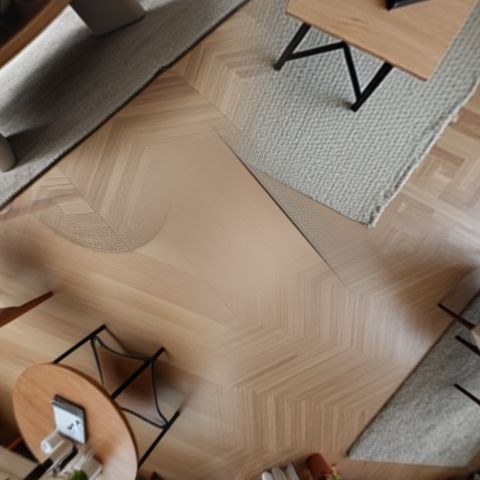} \\
    \rowlabel{0.125}{DynamicScaler} & \includegraphics[width=0.125\textwidth]{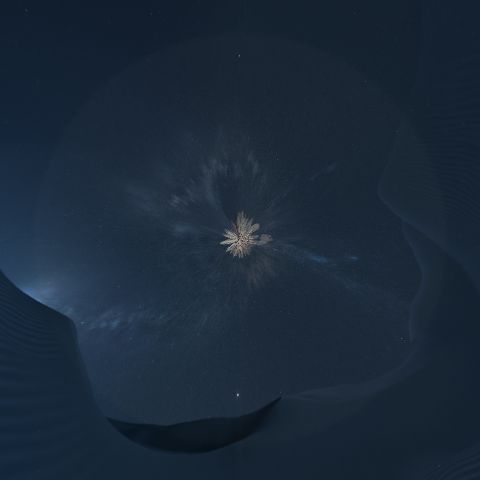} & \includegraphics[width=0.125\textwidth]{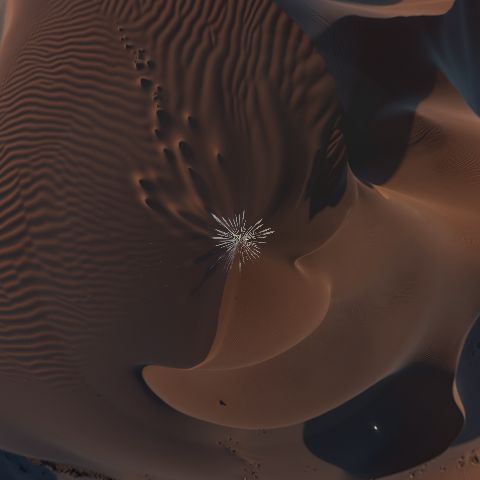} &
  \includegraphics[width=0.125\textwidth]{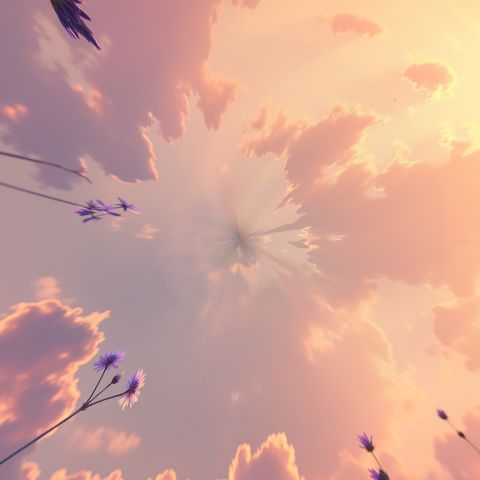} & \includegraphics[width=0.125\textwidth]{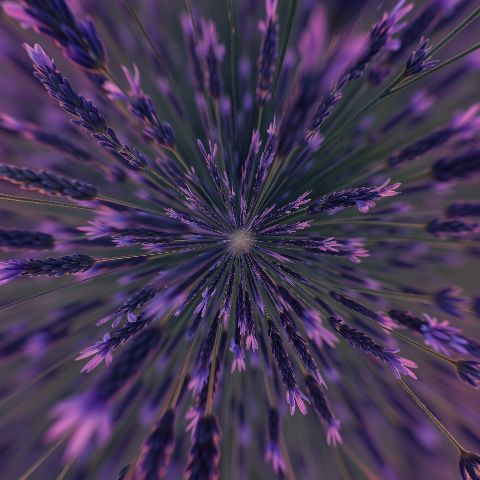} &
  \includegraphics[width=0.125\textwidth]{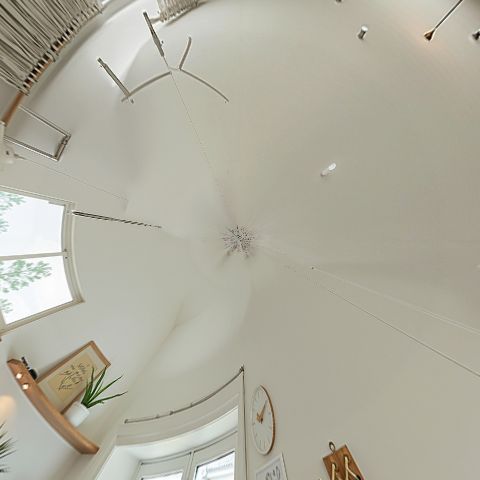} & \includegraphics[width=0.125\textwidth]{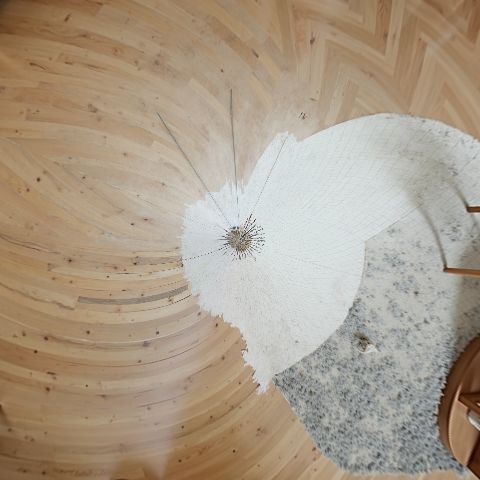} \\
    \rowlabel{0.125}{\textbf{\method{}}} & \includegraphics[width=0.125\textwidth]{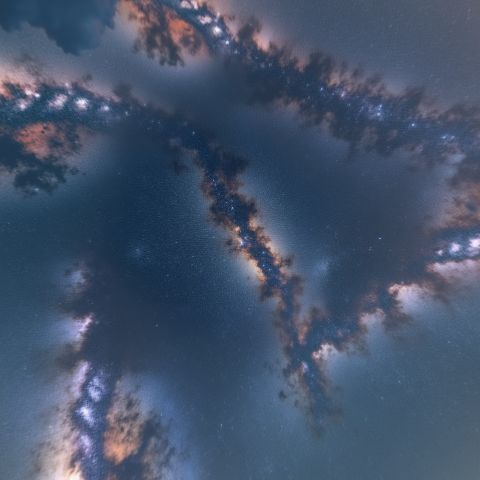} & \includegraphics[width=0.125\textwidth]{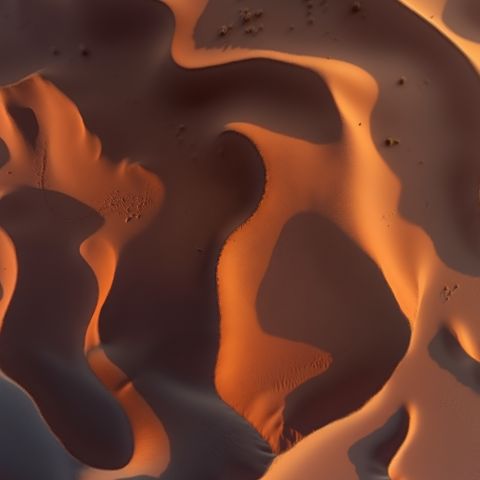} &
  \includegraphics[width=0.125\textwidth]{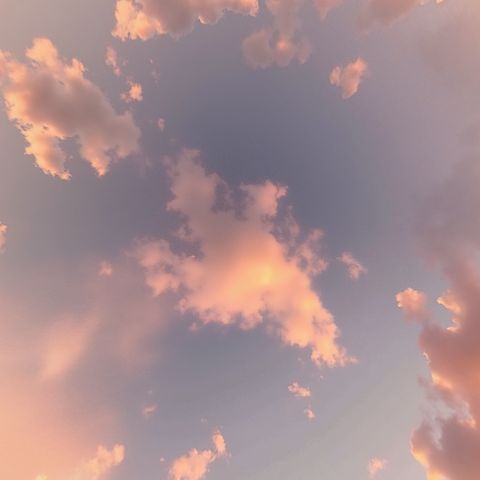} & \includegraphics[width=0.125\textwidth]{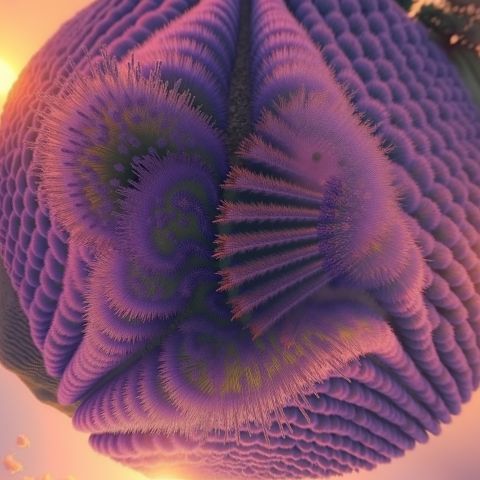} &
  \includegraphics[width=0.125\textwidth]{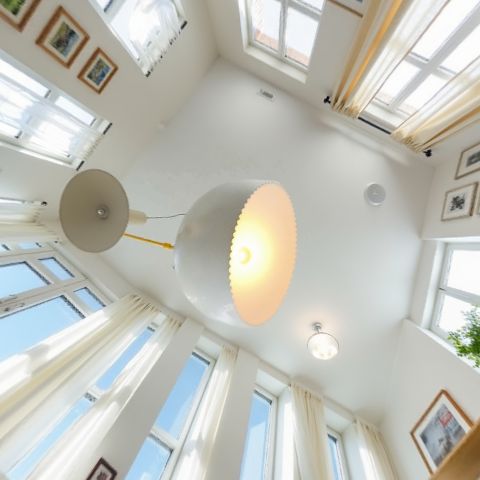} & \includegraphics[width=0.125\textwidth]{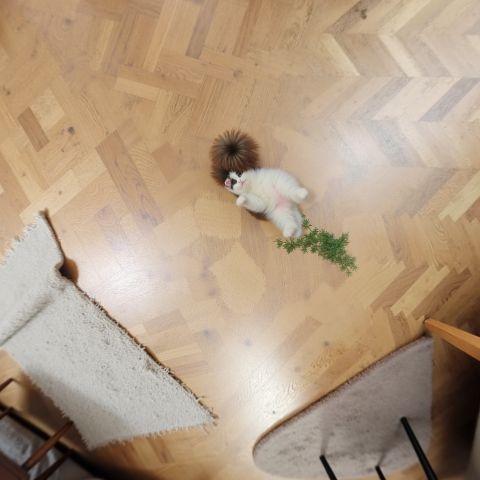}
  \end{tabular}
  \caption{The poles of the panoramas of \cref{fig:comparison_flux1} (FLUX.1), seen in perspective views of $90^\circ$, at the zenith and at the nadir.
    \method{} runs in its own rig; StochSync, whose poles stay empty, is left out.}
  \label{fig:poles_flux1}
\end{figure}

\begin{figure}[p]
  \centering
  \setlength{\tabcolsep}{1pt}\begin{tabular}{@{}cccc@{}}
    \prompthead \\
    \rowlabel{0.158}{SphereDiff} & \includegraphics[width=0.316\textwidth]{figures/cells/erp/flux1/spherediff_bands20__desert__spherediff.jpg} & \includegraphics[width=0.316\textwidth]{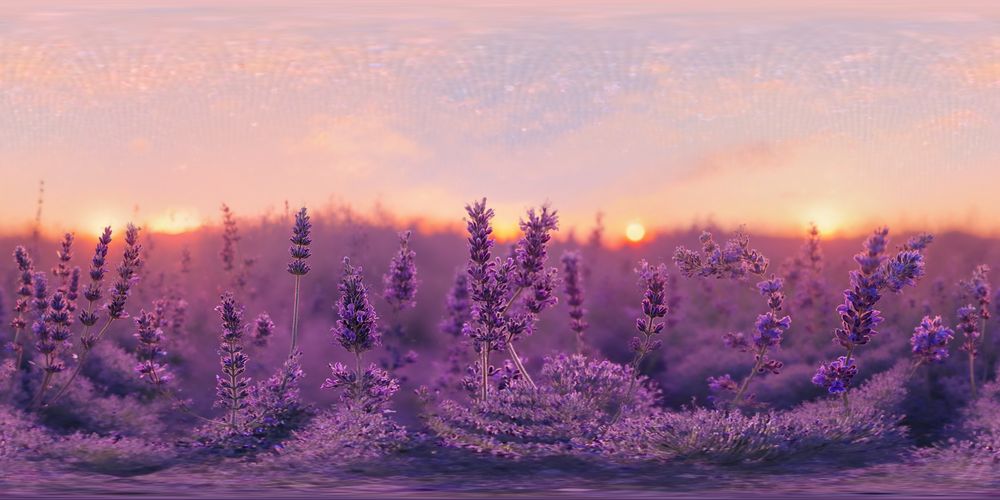} &
  \includegraphics[width=0.316\textwidth]{figures/cells/erp/flux1/ours_compare4__apartment_bands__spherediff.jpg} \\
    \rowlabel{0.158}{\shortstack{\textbf{\method{}}\\89 views}} & \includegraphics[width=0.316\textwidth]{figures/cells/erp/flux1/spherediff_bands20__desert__ours_sdiff.jpg} & \includegraphics[width=0.316\textwidth]{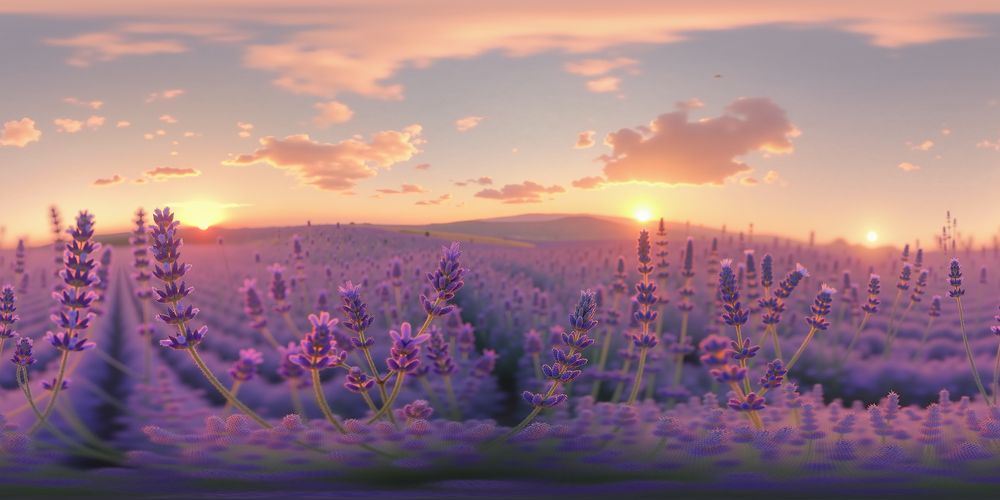} &
  \includegraphics[width=0.316\textwidth]{figures/cells/erp/flux1/ours_compare4__apartment_bands__ours_sdiff.jpg} \\
    \rowlabel{0.158}{LF-MD} & \includegraphics[width=0.316\textwidth]{figures/cells/erp/flux1/spherediff_bands20__desert__lfmd.jpg} & \includegraphics[width=0.316\textwidth]{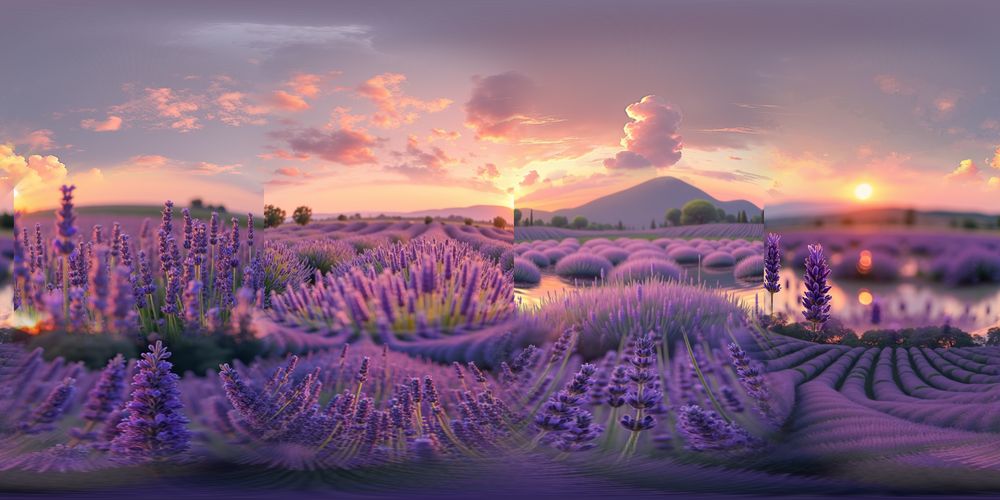} &
  \includegraphics[width=0.316\textwidth]{figures/cells/erp/flux1/ours_compare4__apartment_bands__lfmd.jpg} \\
    \rowlabel{0.158}{\shortstack{\textbf{\method{}}\\14 views}} & \includegraphics[width=0.316\textwidth]{figures/cells/erp/flux1/spherediff_bands20__desert__ours_lfmd.jpg} & \includegraphics[width=0.316\textwidth]{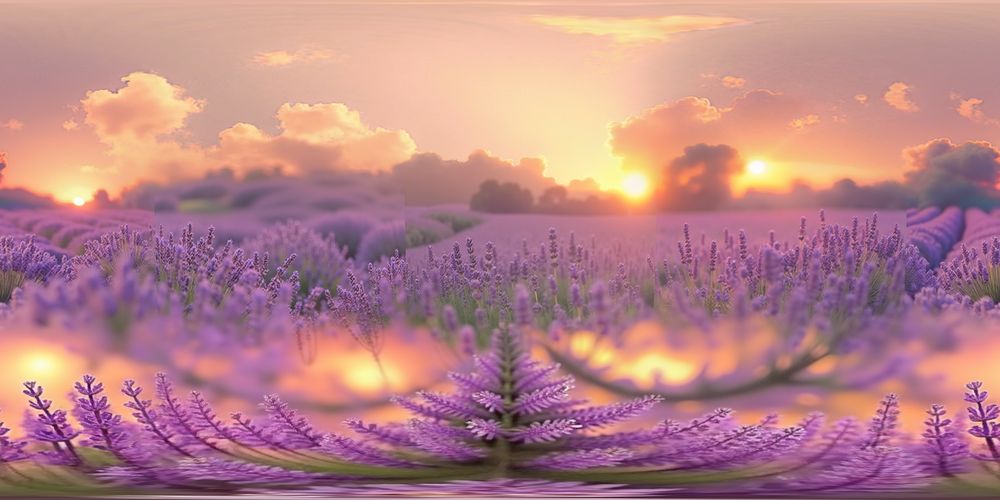} &
  \includegraphics[width=0.316\textwidth]{figures/cells/erp/flux1/ours_compare4__apartment_bands__ours_lfmd.jpg} \\
    \rowlabel{0.158}{StochSync} & \includegraphics[width=0.316\textwidth]{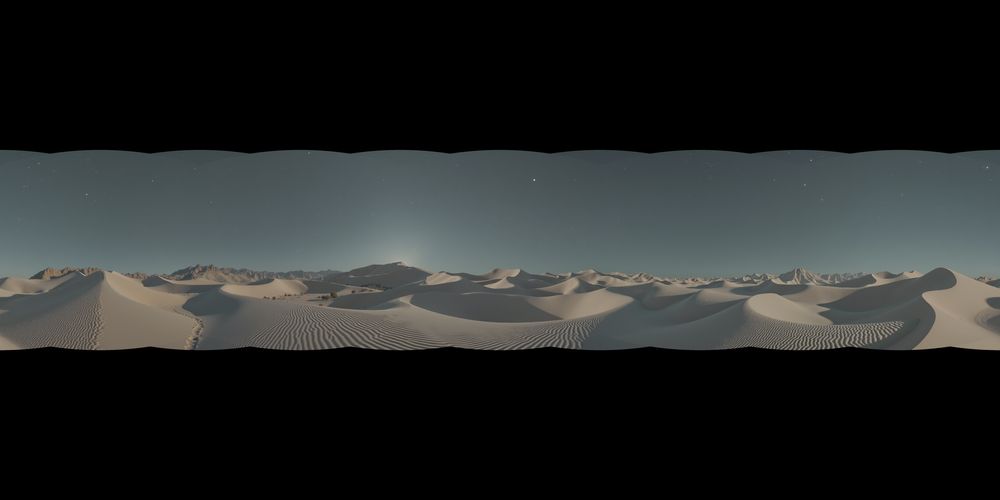} & \includegraphics[width=0.316\textwidth]{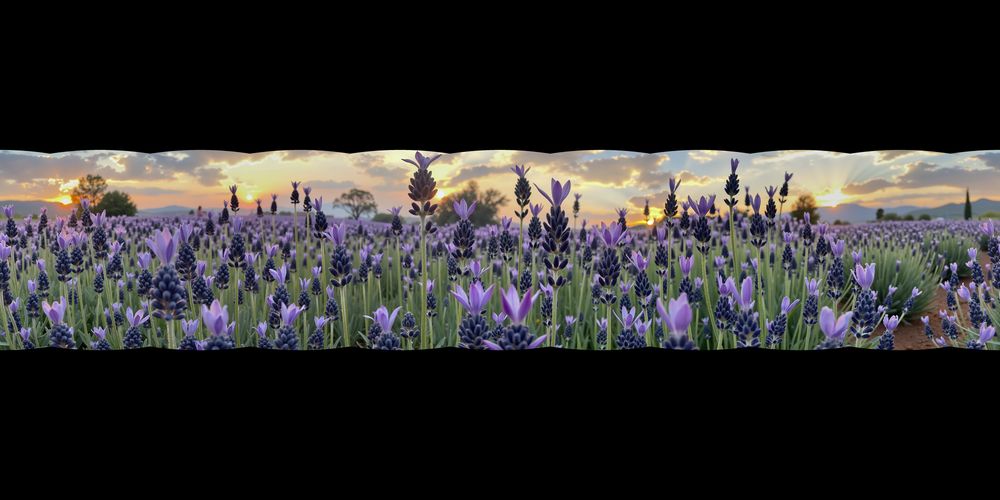} &
  \includegraphics[width=0.316\textwidth]{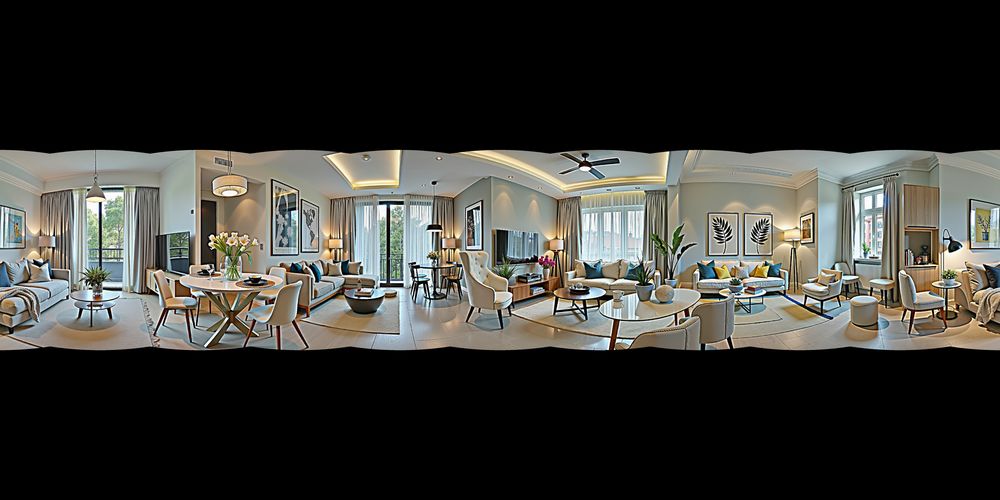} \\
    \rowlabel{0.158}{DynamicScaler} & \includegraphics[width=0.316\textwidth]{figures/cells/erp/flux1/spherediff_bands20__desert__dynamicscaler.jpg} & \includegraphics[width=0.316\textwidth]{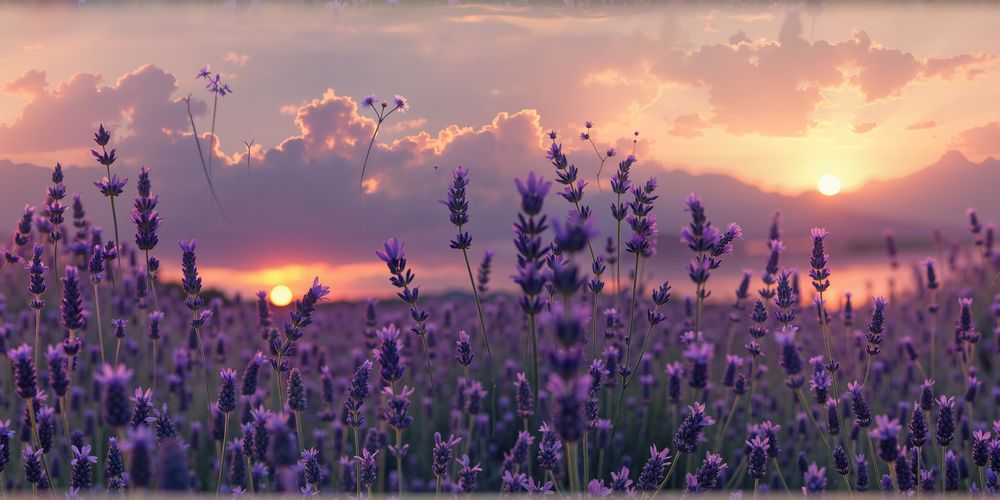} &
  \includegraphics[width=0.316\textwidth]{figures/cells/erp/flux1/ours_compare4__apartment_bands__dynamicscaler.jpg} \\
    \rowlabel{0.158}{\shortstack{\textbf{\method{}}\\22 views}} & \includegraphics[width=0.316\textwidth]{figures/cells/erp/flux1/spherediff_bands20__desert__ours.jpg} & \includegraphics[width=0.316\textwidth]{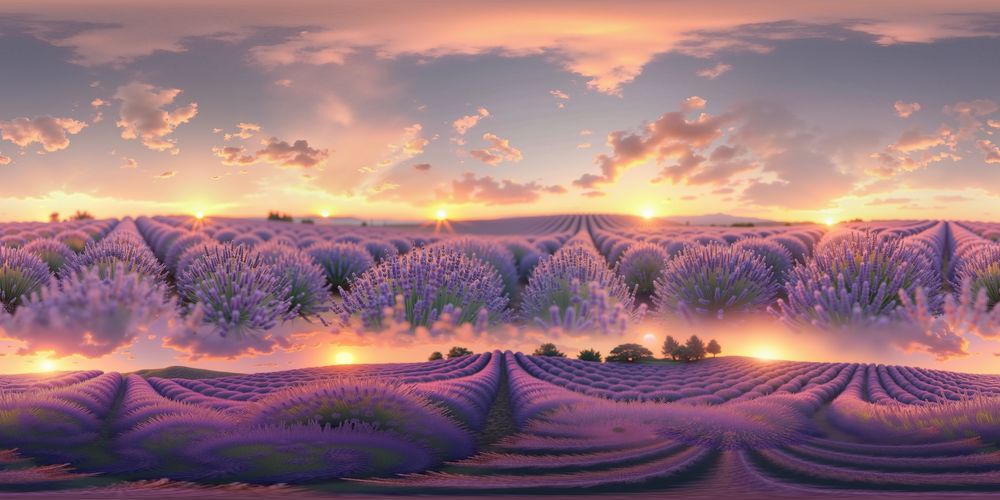} &
  \includegraphics[width=0.316\textwidth]{figures/cells/erp/flux1/ours_compare4__apartment_bands__ours.jpg}
  \end{tabular}
  \caption{Every method on FLUX.1, on the three prompts, with the same seed.
    \method{} runs in the rigs of SphereDiff \citep{park2026spherediff} (89 views of $80^\circ$) and LF-MD \citep{hayakawa2026linear} (14 views of $90^\circ$), each below the baseline, and in its own rig (22 views of $60^\circ$, last row).
    LF-MD and DynamicScaler \citep{liu2025dynamicscaler} run in the settings given in \cref{app:implementation}; StochSync \citep{yeo2025stochsync} generates the band of views around the horizon only, as in its official setting.}
  \label{fig:comparison_flux1}
\end{figure}

\begin{figure}[p]
  \centering
  \setlength{\tabcolsep}{1pt}\begin{tabular}{@{}cccc@{}}
    \prompthead \\
    \rowlabel{0.158}{SphereDiff} & \includegraphics[width=0.316\textwidth]{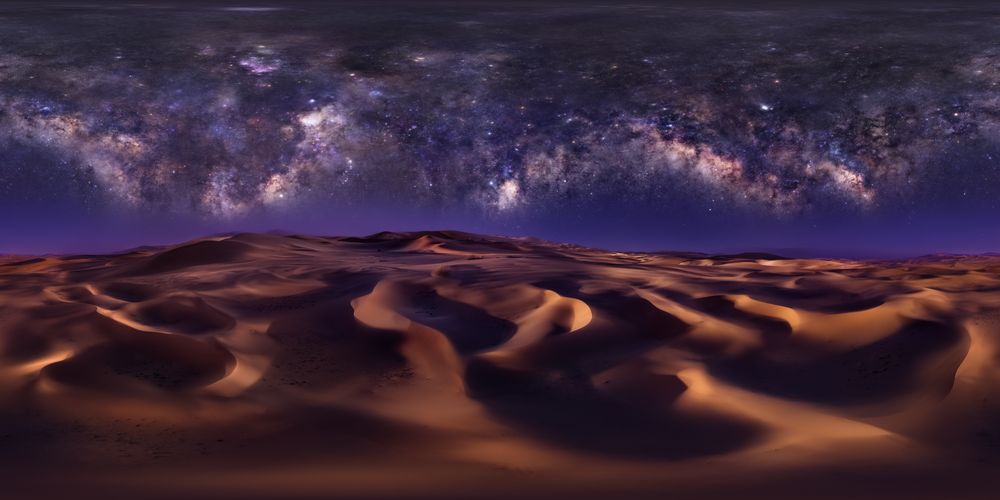} & \includegraphics[width=0.316\textwidth]{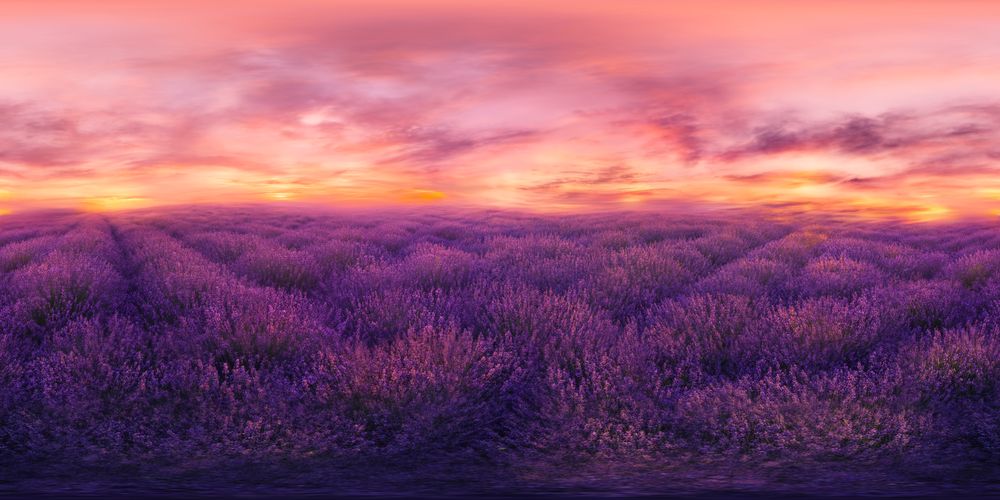} &
  \includegraphics[width=0.316\textwidth]{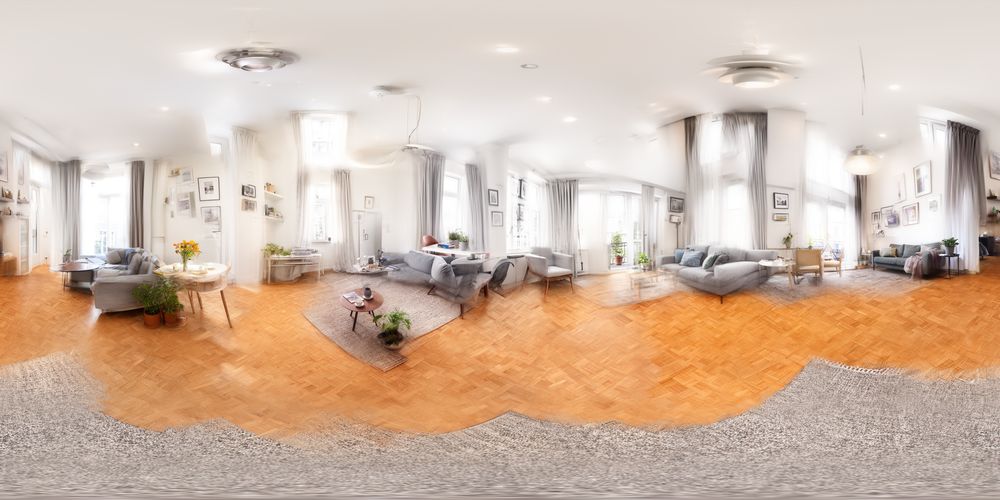} \\
    \rowlabel{0.158}{\shortstack{\textbf{\method{}}\\89 views}} & \includegraphics[width=0.316\textwidth]{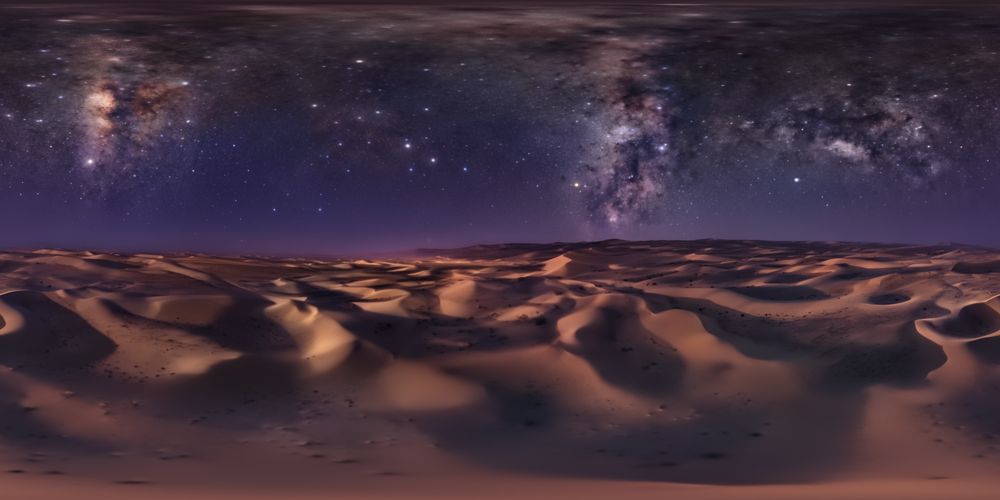} & \includegraphics[width=0.316\textwidth]{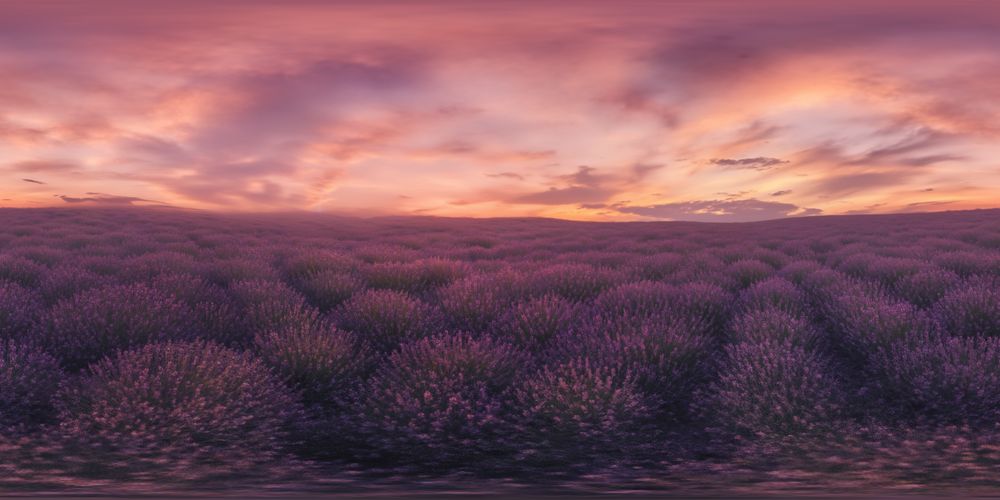} &
  \includegraphics[width=0.316\textwidth]{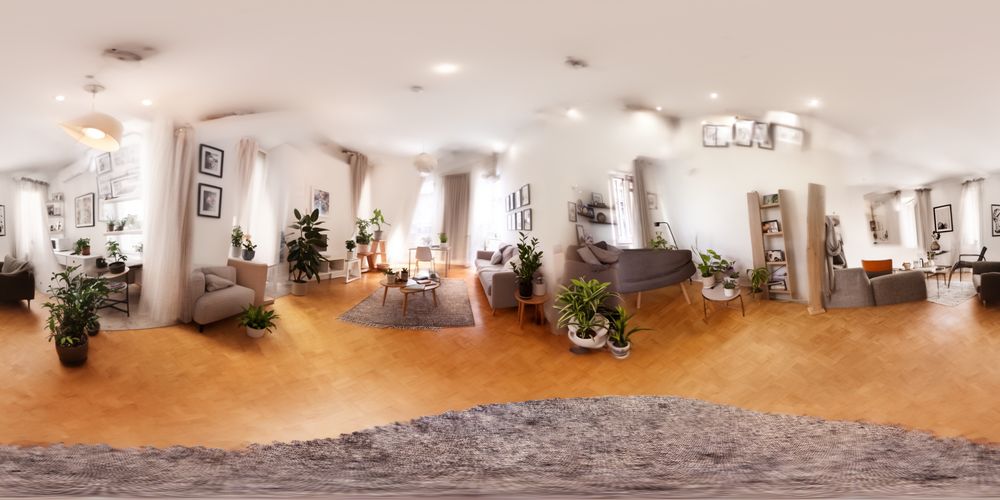} \\
    \rowlabel{0.158}{LF-MD} & \includegraphics[width=0.316\textwidth]{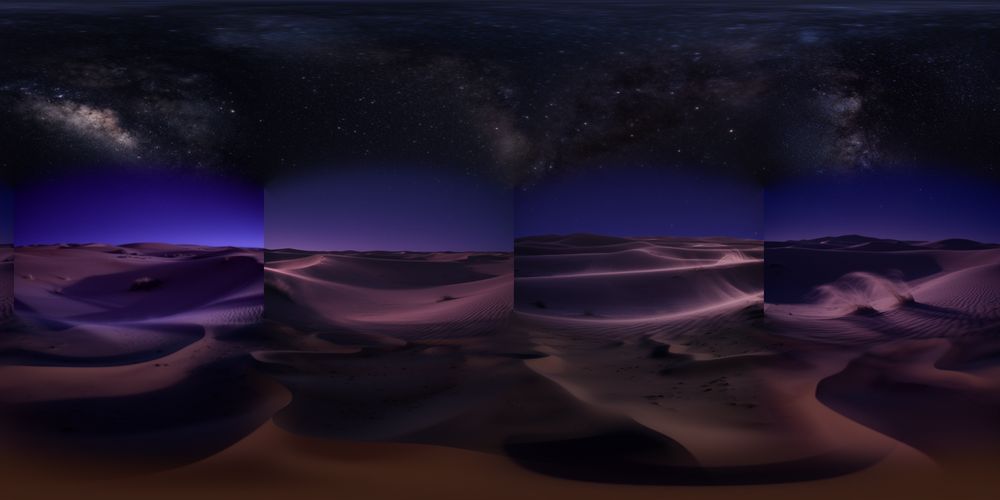} & \includegraphics[width=0.316\textwidth]{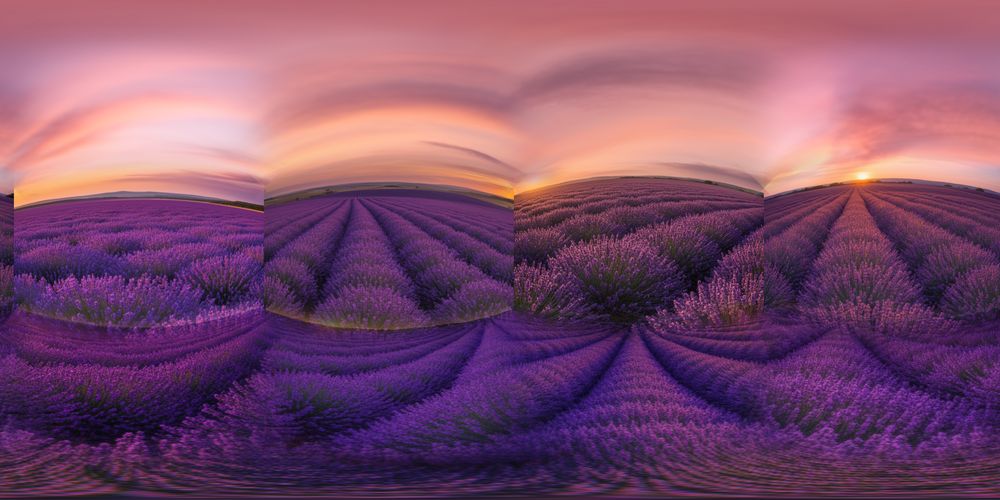} &
  \includegraphics[width=0.316\textwidth]{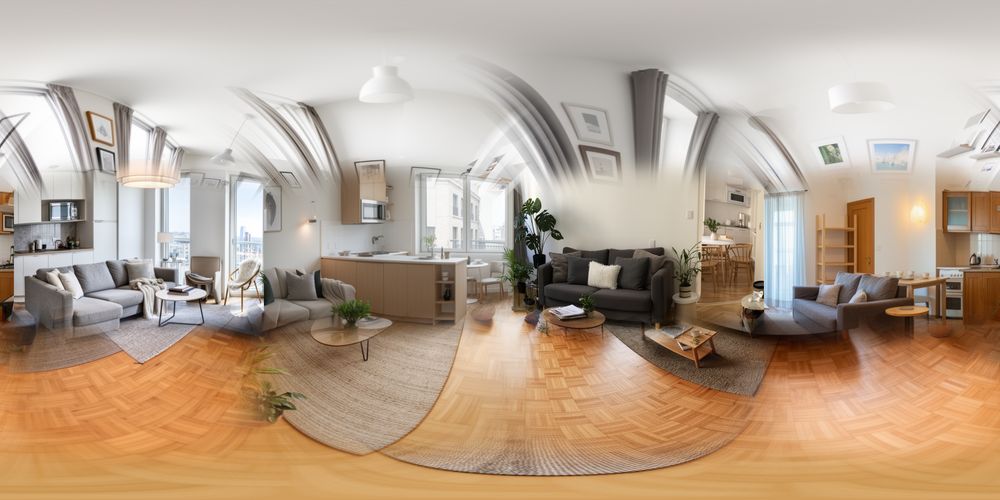} \\
    \rowlabel{0.158}{\shortstack{\textbf{\method{}}\\14 views}} & \includegraphics[width=0.316\textwidth]{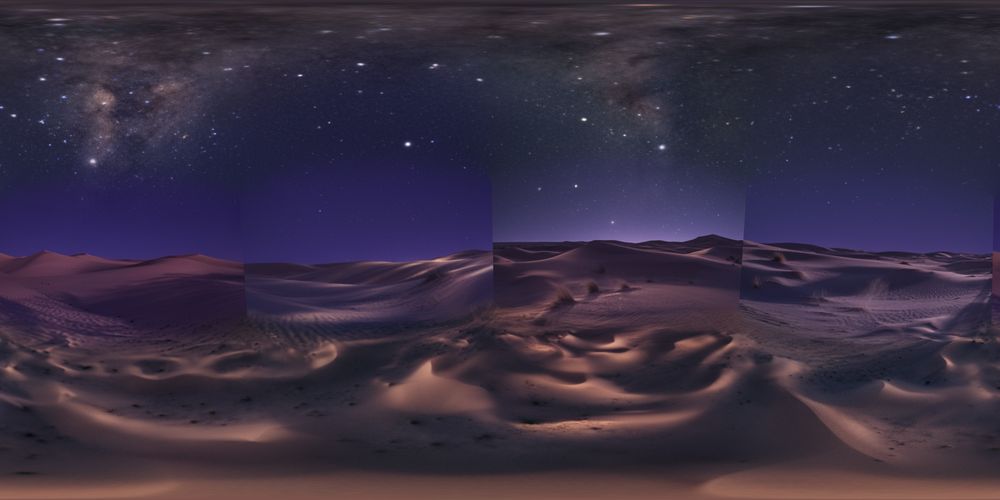} & \includegraphics[width=0.316\textwidth]{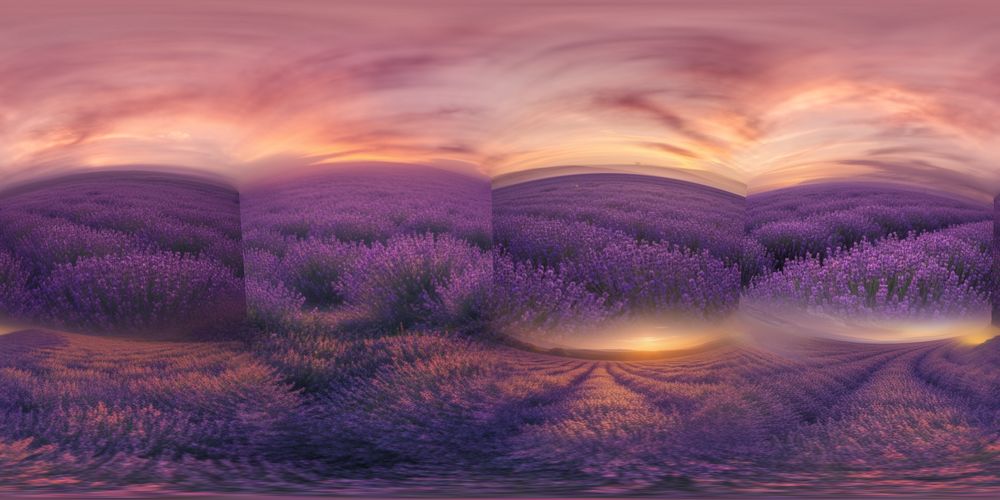} &
  \includegraphics[width=0.316\textwidth]{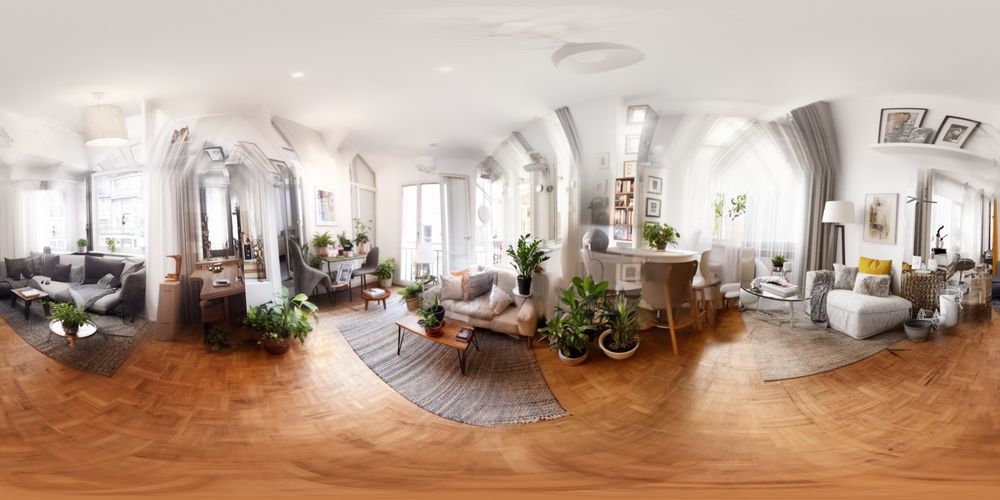} \\
    \rowlabel{0.158}{StochSync} & \includegraphics[width=0.316\textwidth]{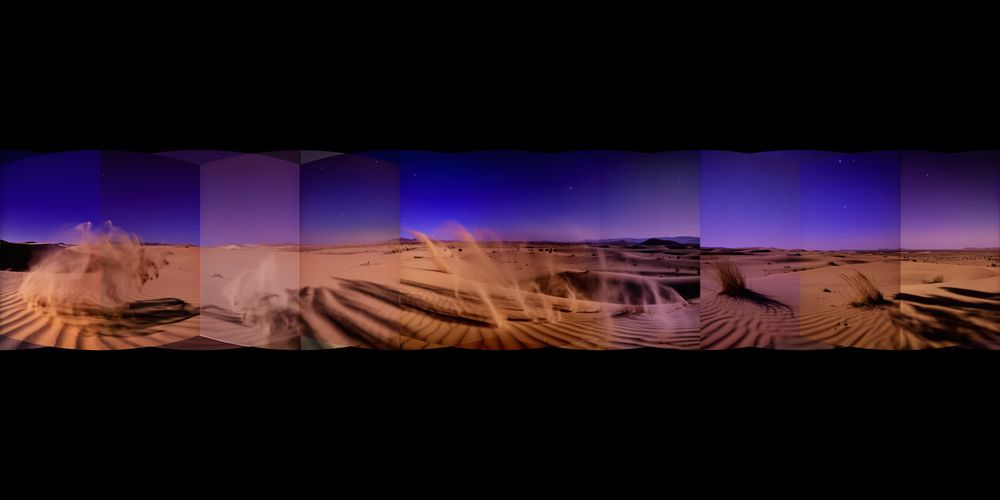} & \includegraphics[width=0.316\textwidth]{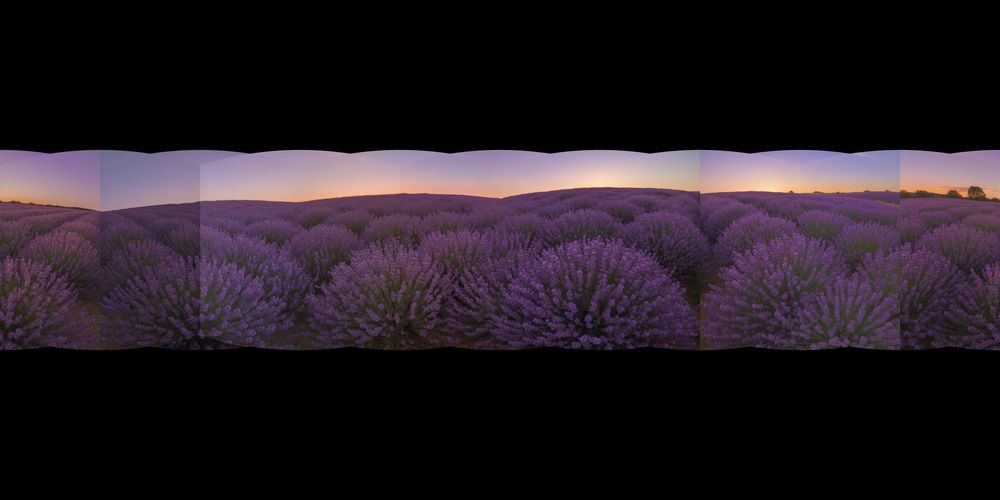} &
  \includegraphics[width=0.316\textwidth]{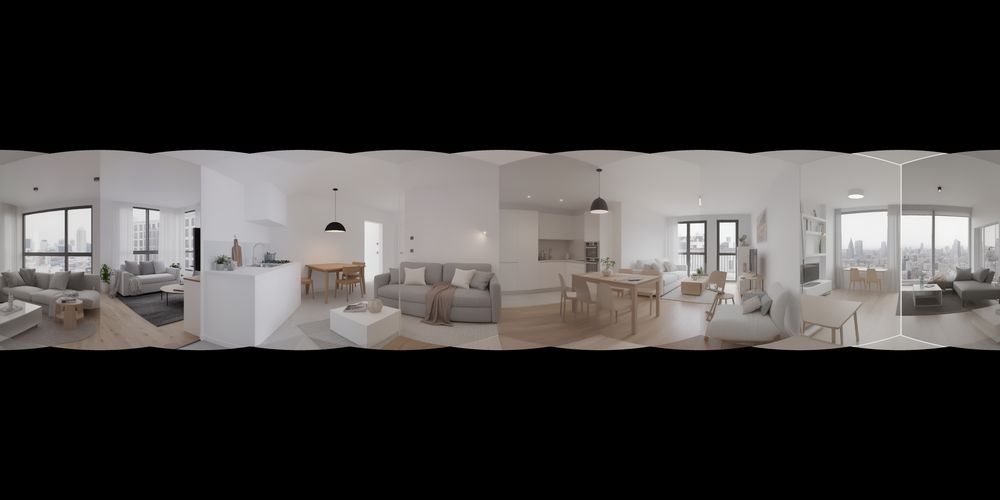} \\
    \rowlabel{0.158}{DynamicScaler} & \includegraphics[width=0.316\textwidth]{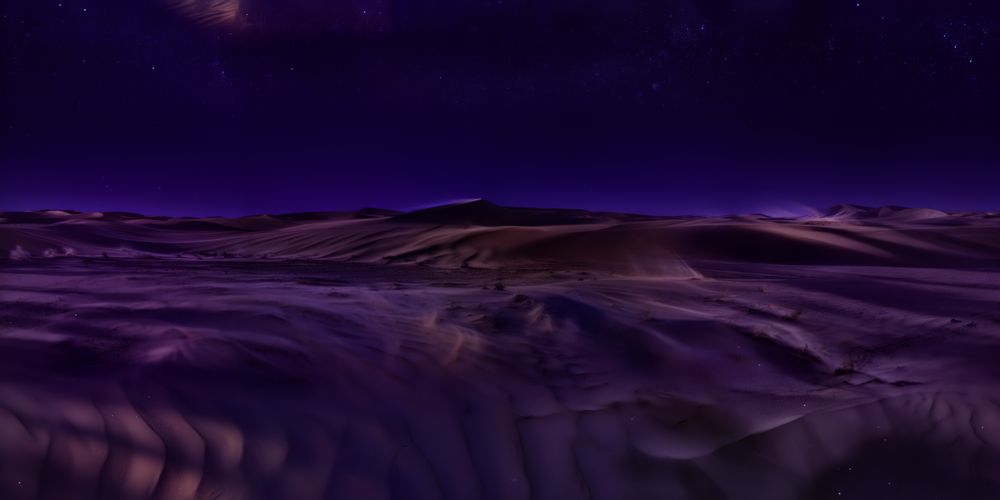} & \includegraphics[width=0.316\textwidth]{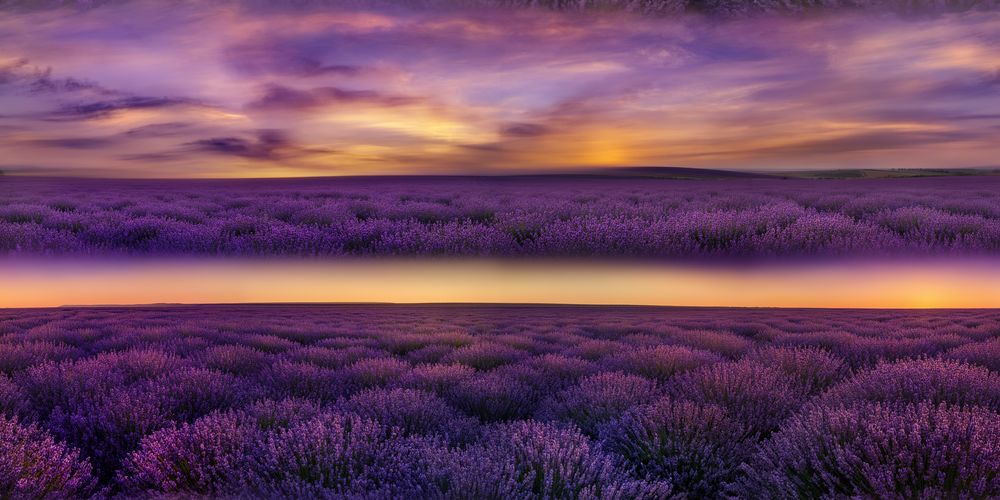} &
  \includegraphics[width=0.316\textwidth]{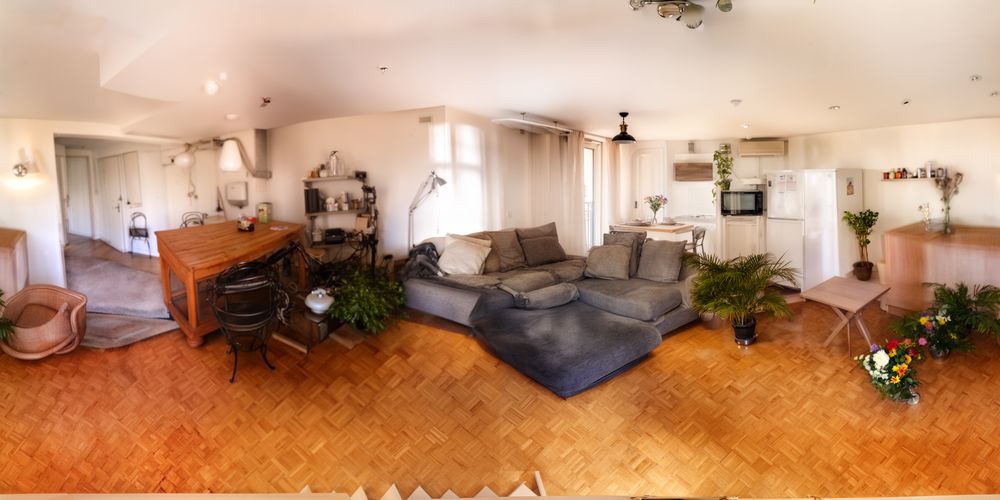} \\
    \rowlabel{0.158}{\shortstack{\textbf{\method{}}\\22 views}} & \includegraphics[width=0.316\textwidth]{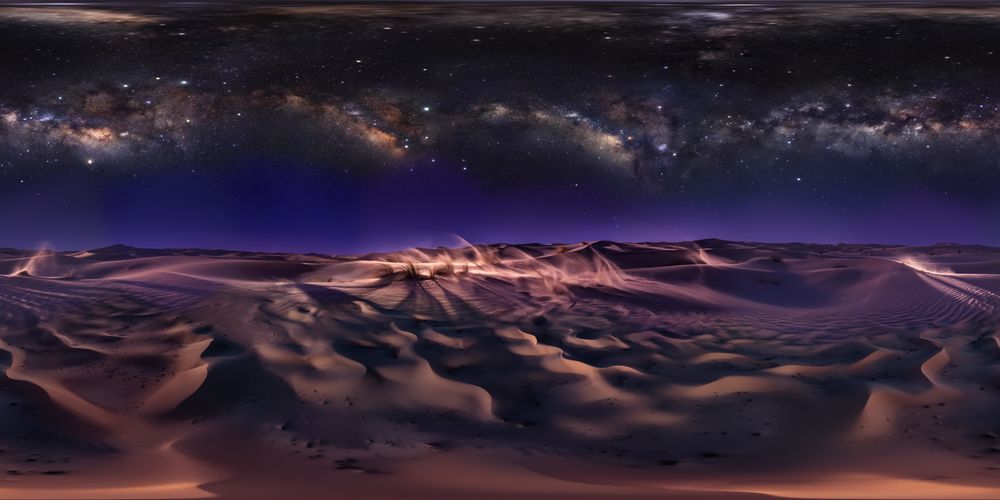} & \includegraphics[width=0.316\textwidth]{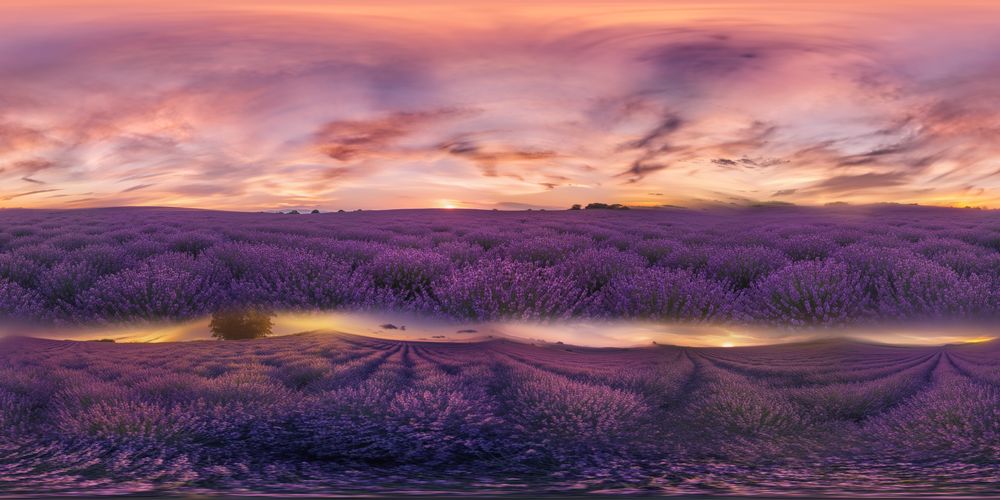} &
  \includegraphics[width=0.316\textwidth]{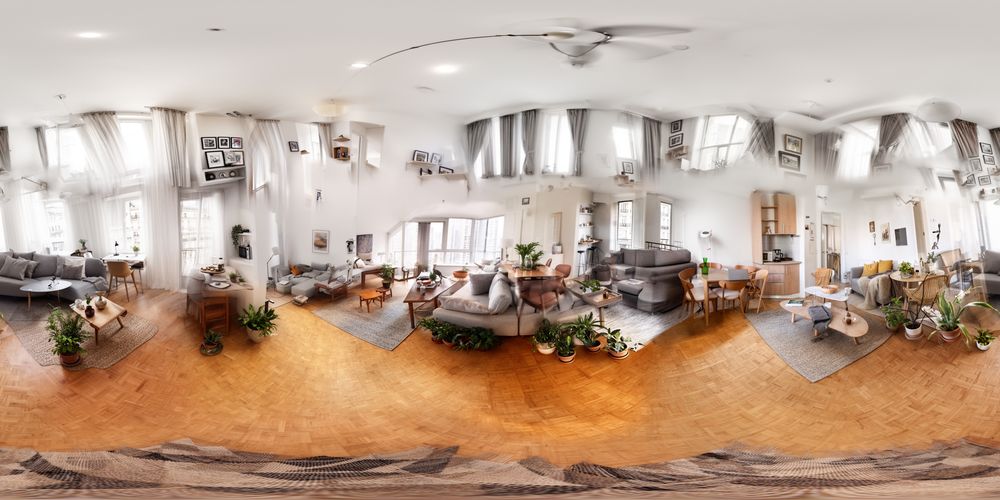}
  \end{tabular}
  \caption{The comparison of \cref{fig:comparison_flux1} on FLUX.2; DynamicScaler runs in its official setting here.}
  \label{fig:comparison_flux2}
\end{figure}

\begin{figure}[p]
  \centering
  \setlength{\tabcolsep}{1pt}
  \begin{tabular}{@{}ccccc@{}}
    \multicolumn{5}{c}{\small FLUX.1} \\
    \begin{tabular}[t]{@{}c@{}}\includegraphics[width=0.196\textwidth]{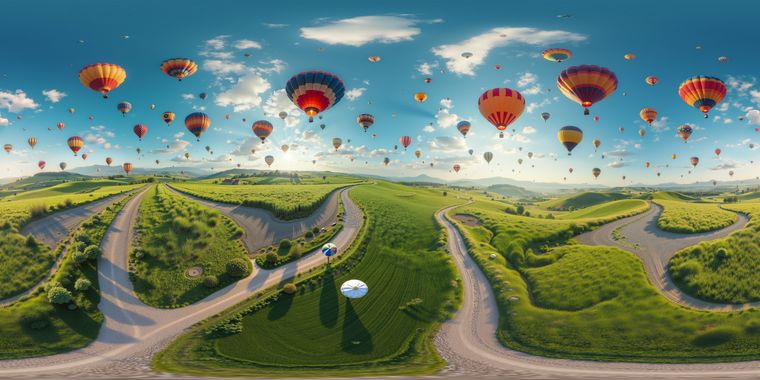}\\[-1pt]{\tiny Air balloons}\end{tabular} & \begin{tabular}[t]{@{}c@{}}\includegraphics[width=0.196\textwidth]{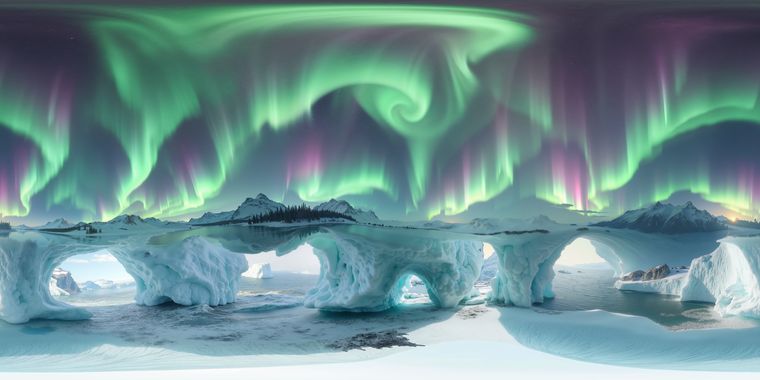}\\[-1pt]{\tiny Aurora}\end{tabular} & \begin{tabular}[t]{@{}c@{}}\includegraphics[width=0.196\textwidth]{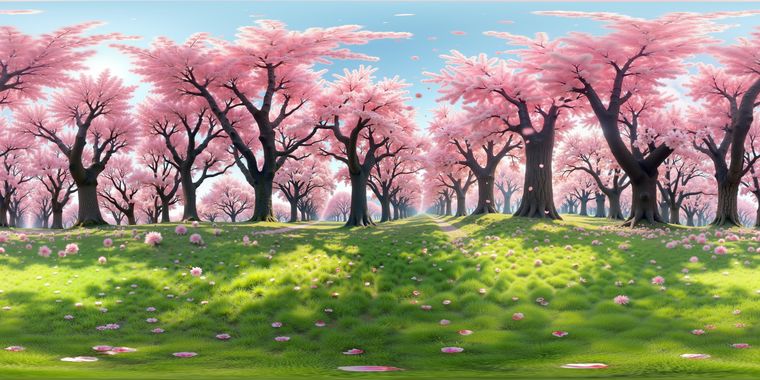}\\[-1pt]{\tiny Cherry blossoms}\end{tabular} & \begin{tabular}[t]{@{}c@{}}\includegraphics[width=0.196\textwidth]{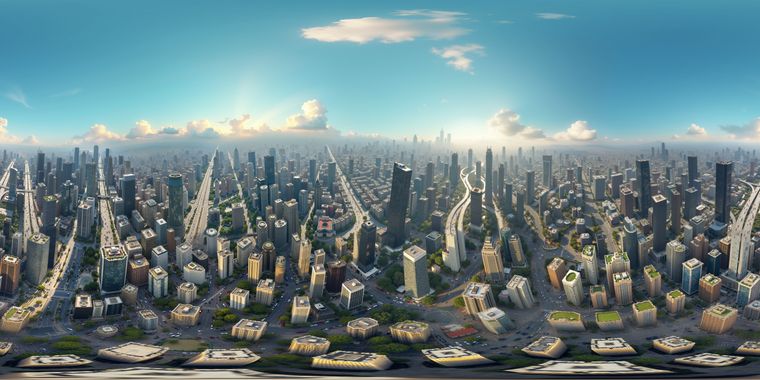}\\[-1pt]{\tiny City}\end{tabular} & \begin{tabular}[t]{@{}c@{}}\includegraphics[width=0.196\textwidth]{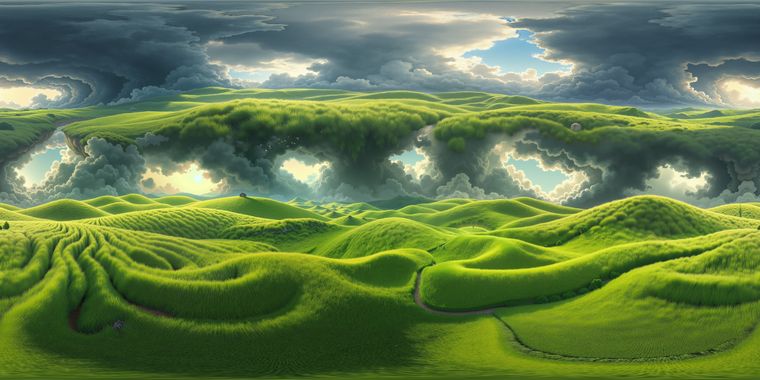}\\[-1pt]{\tiny Clouds over grass}\end{tabular} \\
  \begin{tabular}[t]{@{}c@{}}\includegraphics[width=0.196\textwidth]{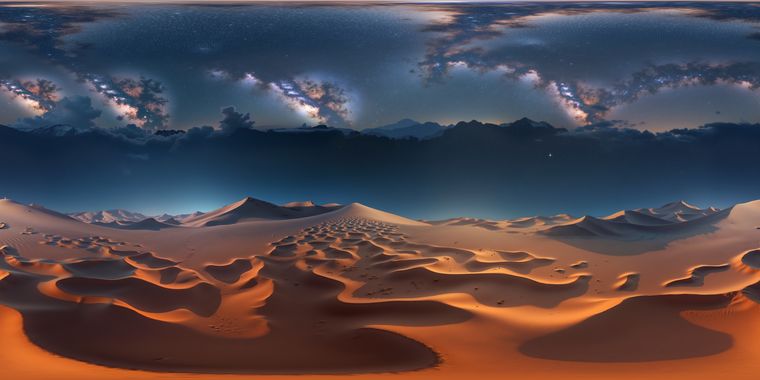}\\[-1pt]{\tiny Desert at night}\end{tabular} & \begin{tabular}[t]{@{}c@{}}\includegraphics[width=0.196\textwidth]{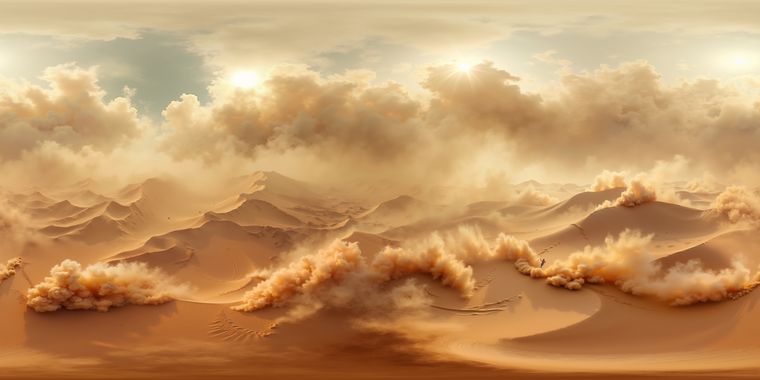}\\[-1pt]{\tiny Desert sandstorm}\end{tabular} & \begin{tabular}[t]{@{}c@{}}\includegraphics[width=0.196\textwidth]{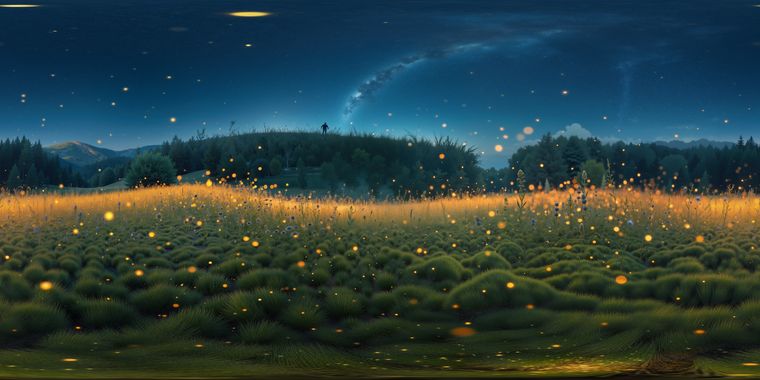}\\[-1pt]{\tiny Fireflies}\end{tabular} & \begin{tabular}[t]{@{}c@{}}\includegraphics[width=0.196\textwidth]{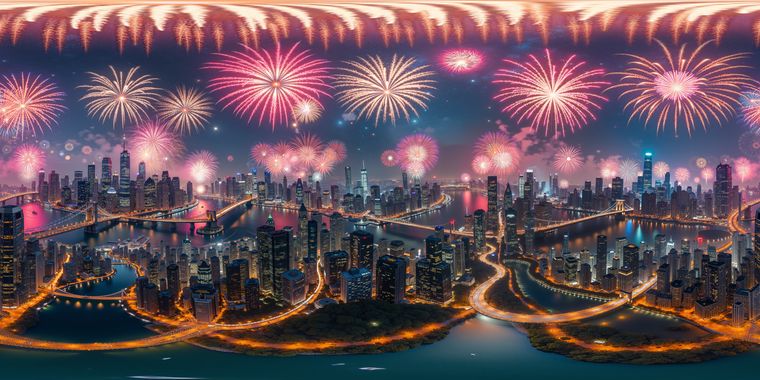}\\[-1pt]{\tiny Fireworks}\end{tabular} & \begin{tabular}[t]{@{}c@{}}\includegraphics[width=0.196\textwidth]{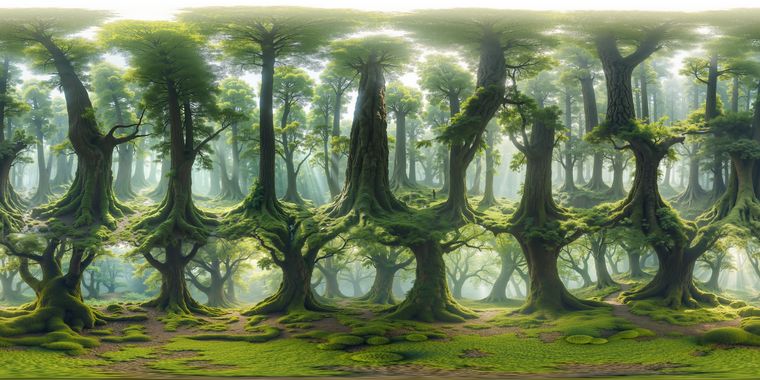}\\[-1pt]{\tiny Forest}\end{tabular} \\
  \begin{tabular}[t]{@{}c@{}}\includegraphics[width=0.196\textwidth]{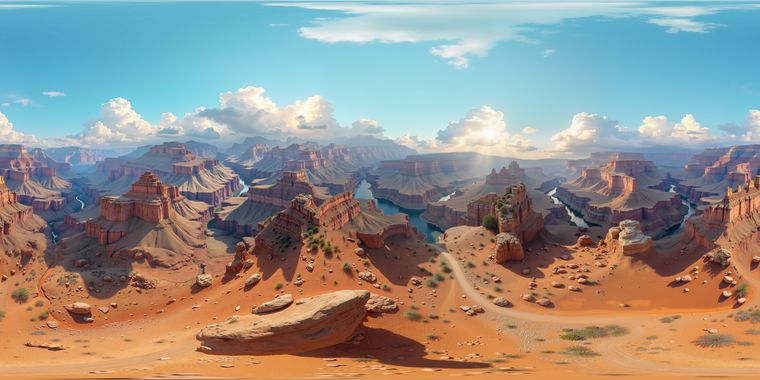}\\[-1pt]{\tiny Grand Canyon}\end{tabular} & \begin{tabular}[t]{@{}c@{}}\includegraphics[width=0.196\textwidth]{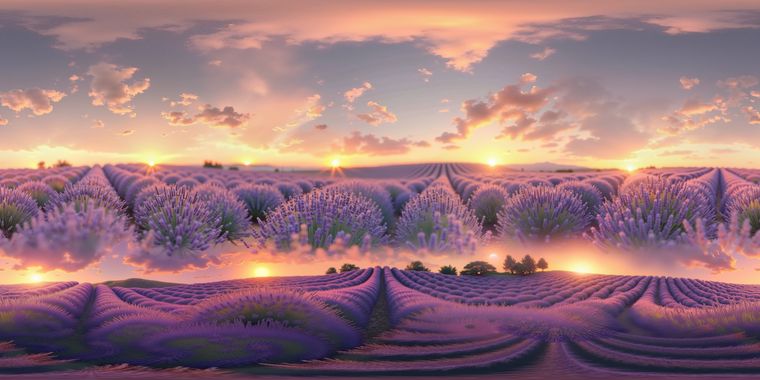}\\[-1pt]{\tiny Lavender field}\end{tabular} & \begin{tabular}[t]{@{}c@{}}\includegraphics[width=0.196\textwidth]{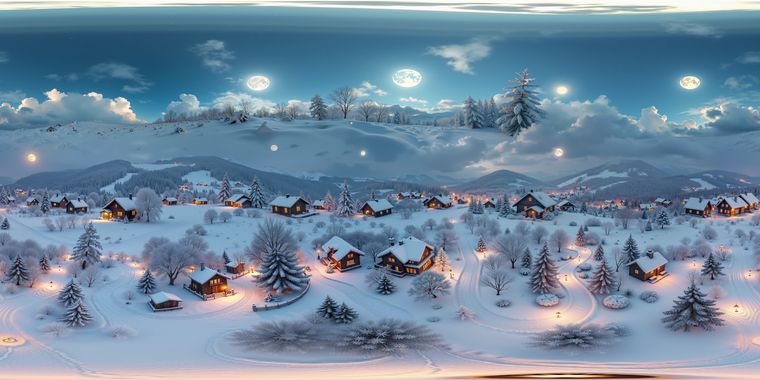}\\[-1pt]{\tiny Moonlit snowy village}\end{tabular} & \begin{tabular}[t]{@{}c@{}}\includegraphics[width=0.196\textwidth]{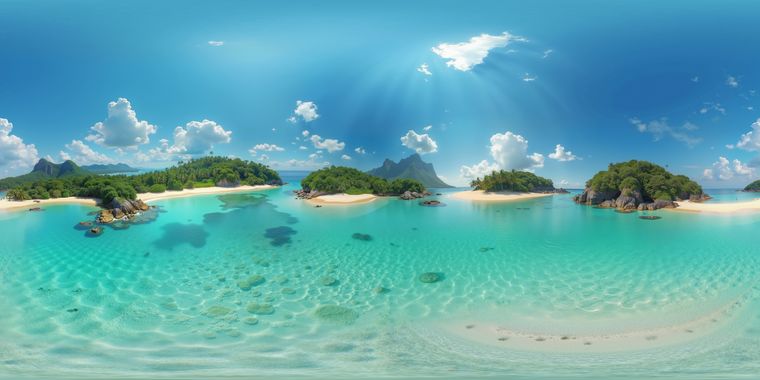}\\[-1pt]{\tiny Island in the sea}\end{tabular} & \begin{tabular}[t]{@{}c@{}}\includegraphics[width=0.196\textwidth]{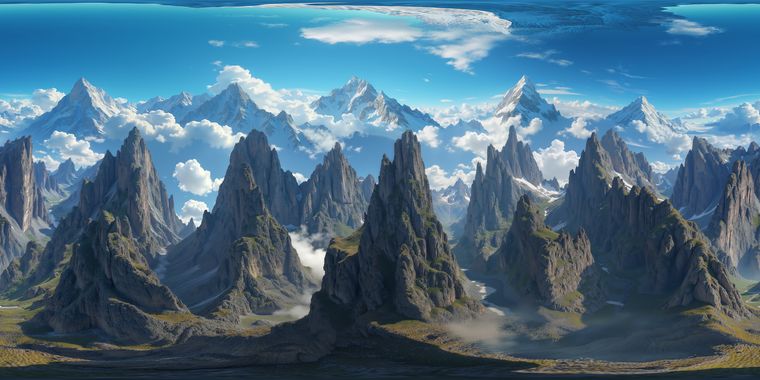}\\[-1pt]{\tiny Rocky mountains}\end{tabular} \\
  \begin{tabular}[t]{@{}c@{}}\includegraphics[width=0.196\textwidth]{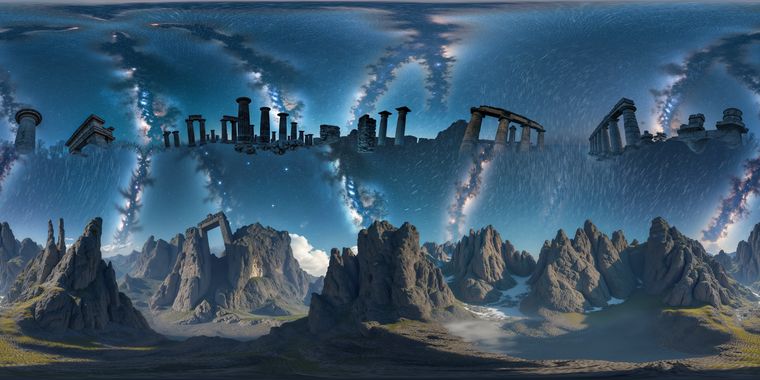}\\[-1pt]{\tiny Rocky mountains, stars}\end{tabular} & \begin{tabular}[t]{@{}c@{}}\includegraphics[width=0.196\textwidth]{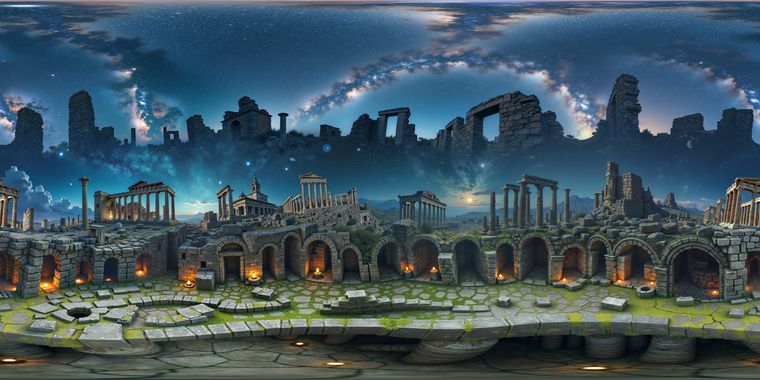}\\[-1pt]{\tiny Ruins at night}\end{tabular} & \begin{tabular}[t]{@{}c@{}}\includegraphics[width=0.196\textwidth]{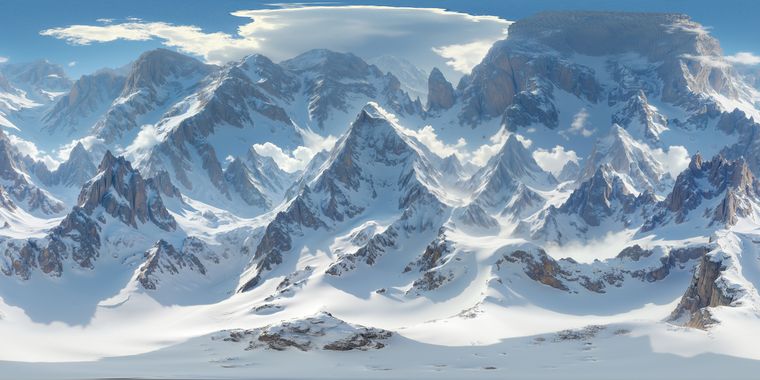}\\[-1pt]{\tiny Snowy mountains}\end{tabular} & \begin{tabular}[t]{@{}c@{}}\includegraphics[width=0.196\textwidth]{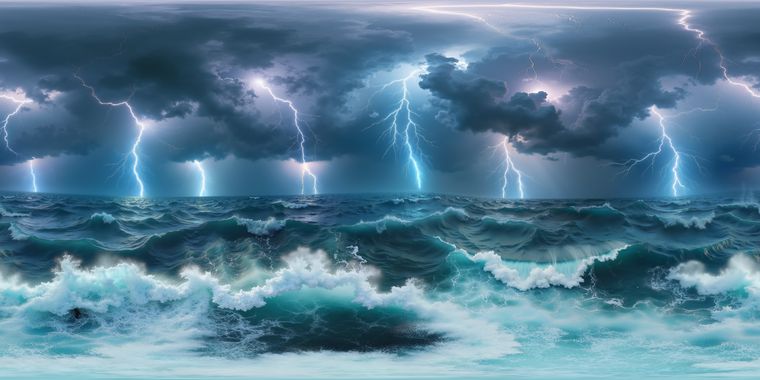}\\[-1pt]{\tiny Storm over the ocean}\end{tabular} & \begin{tabular}[t]{@{}c@{}}\includegraphics[width=0.196\textwidth]{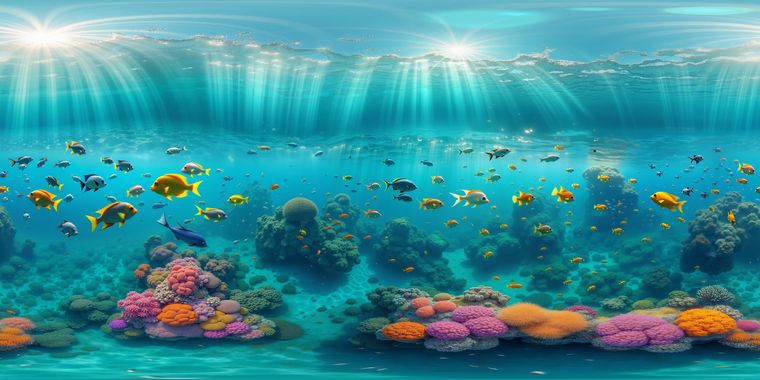}\\[-1pt]{\tiny Underwater}\end{tabular} \\[4pt]
    \multicolumn{5}{c}{\small FLUX.2} \\
    \begin{tabular}[t]{@{}c@{}}\includegraphics[width=0.196\textwidth]{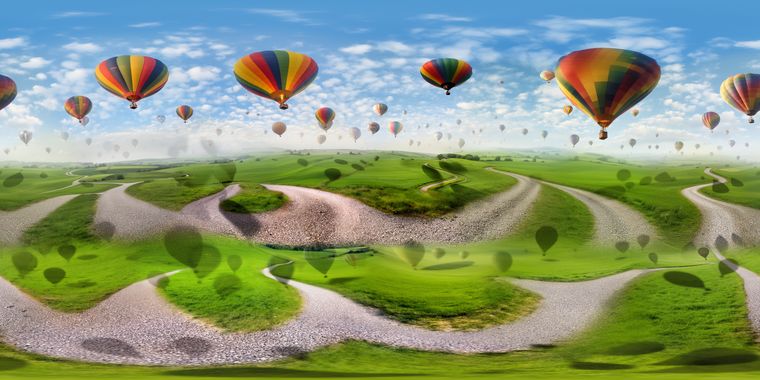}\\[-1pt]{\tiny Air balloons}\end{tabular} & \begin{tabular}[t]{@{}c@{}}\includegraphics[width=0.196\textwidth]{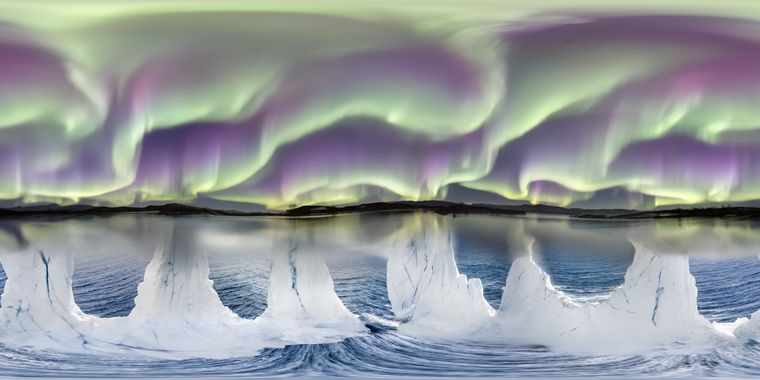}\\[-1pt]{\tiny Aurora}\end{tabular} & \begin{tabular}[t]{@{}c@{}}\includegraphics[width=0.196\textwidth]{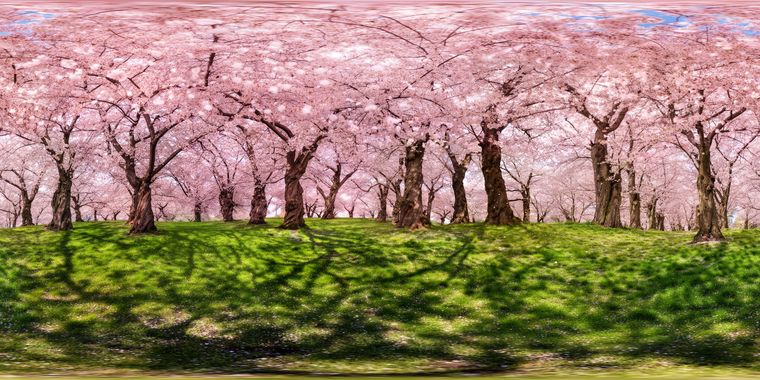}\\[-1pt]{\tiny Cherry blossoms}\end{tabular} & \begin{tabular}[t]{@{}c@{}}\includegraphics[width=0.196\textwidth]{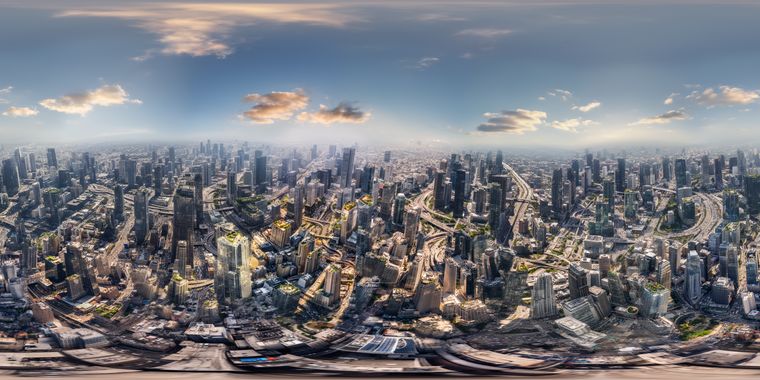}\\[-1pt]{\tiny City}\end{tabular} & \begin{tabular}[t]{@{}c@{}}\includegraphics[width=0.196\textwidth]{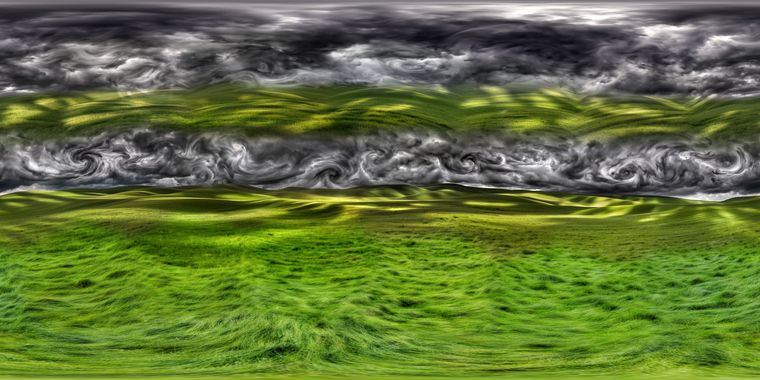}\\[-1pt]{\tiny Clouds over grass}\end{tabular} \\
  \begin{tabular}[t]{@{}c@{}}\includegraphics[width=0.196\textwidth]{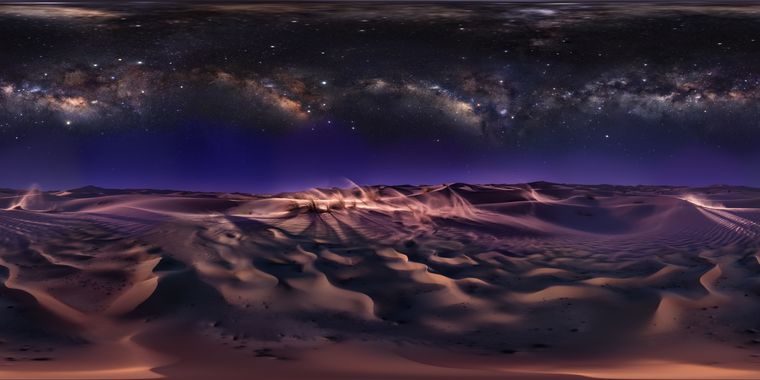}\\[-1pt]{\tiny Desert at night}\end{tabular} & \begin{tabular}[t]{@{}c@{}}\includegraphics[width=0.196\textwidth]{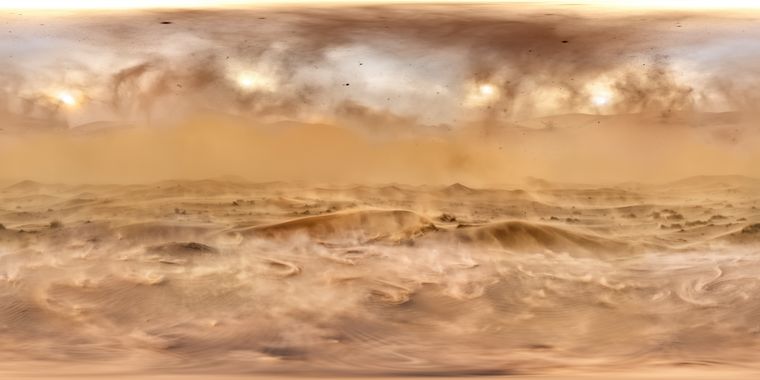}\\[-1pt]{\tiny Desert sandstorm}\end{tabular} & \begin{tabular}[t]{@{}c@{}}\includegraphics[width=0.196\textwidth]{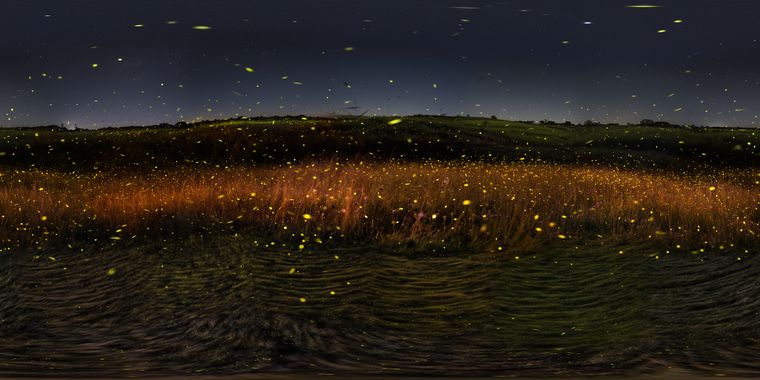}\\[-1pt]{\tiny Fireflies}\end{tabular} & \begin{tabular}[t]{@{}c@{}}\includegraphics[width=0.196\textwidth]{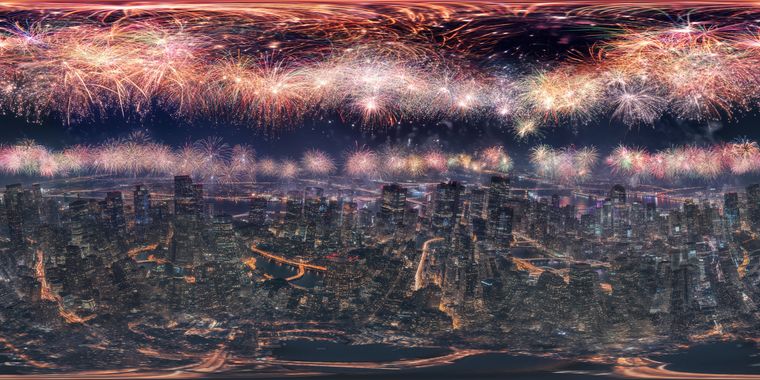}\\[-1pt]{\tiny Fireworks}\end{tabular} & \begin{tabular}[t]{@{}c@{}}\includegraphics[width=0.196\textwidth]{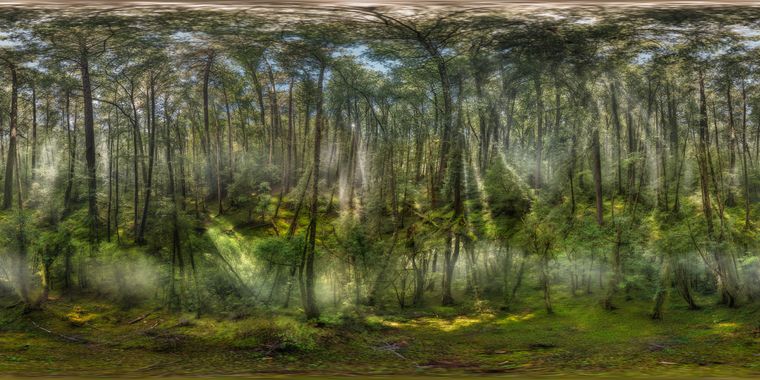}\\[-1pt]{\tiny Forest}\end{tabular} \\
  \begin{tabular}[t]{@{}c@{}}\includegraphics[width=0.196\textwidth]{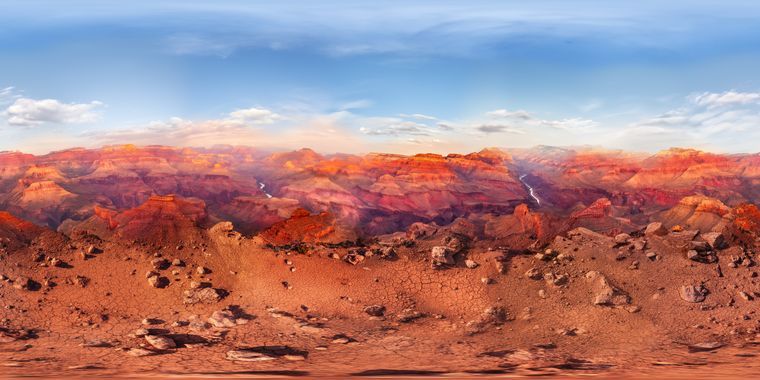}\\[-1pt]{\tiny Grand Canyon}\end{tabular} & \begin{tabular}[t]{@{}c@{}}\includegraphics[width=0.196\textwidth]{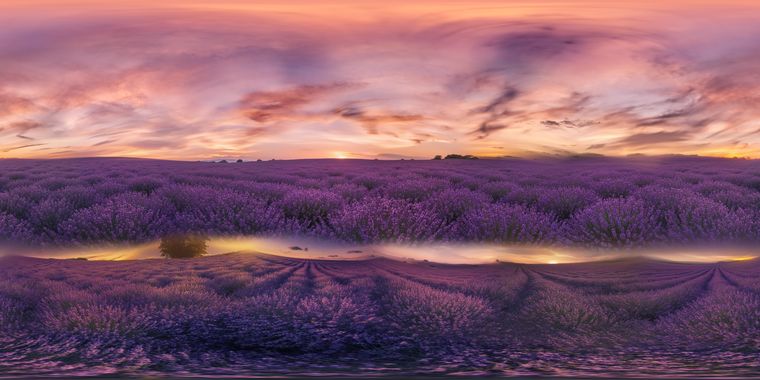}\\[-1pt]{\tiny Lavender field}\end{tabular} & \begin{tabular}[t]{@{}c@{}}\includegraphics[width=0.196\textwidth]{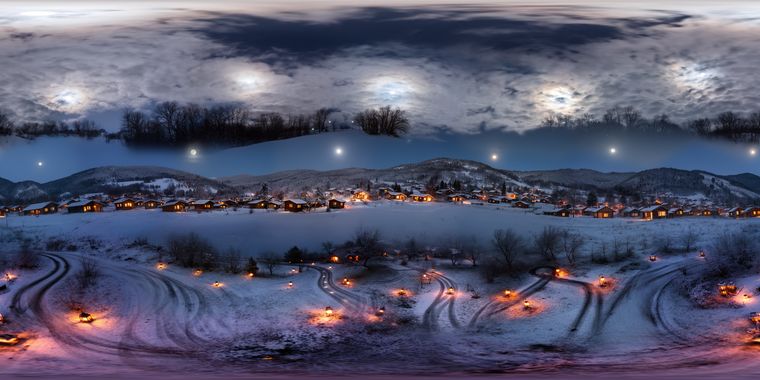}\\[-1pt]{\tiny Moonlit snowy village}\end{tabular} & \begin{tabular}[t]{@{}c@{}}\includegraphics[width=0.196\textwidth]{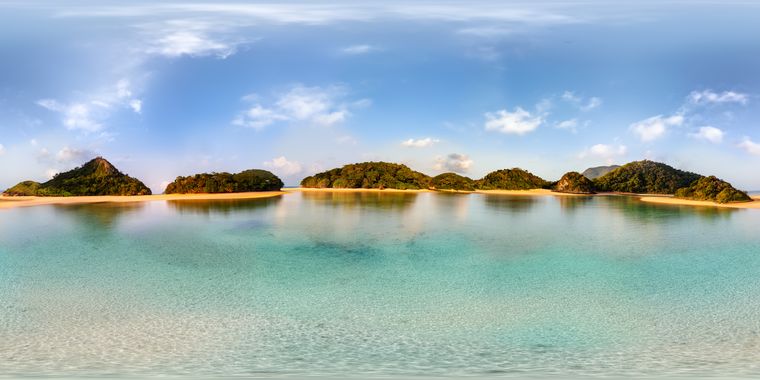}\\[-1pt]{\tiny Island in the sea}\end{tabular} & \begin{tabular}[t]{@{}c@{}}\includegraphics[width=0.196\textwidth]{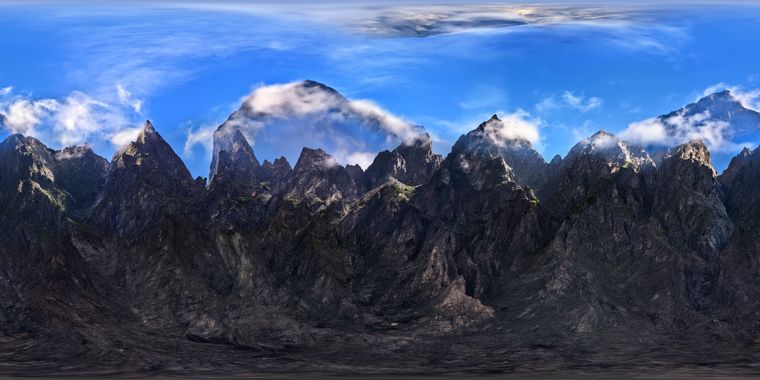}\\[-1pt]{\tiny Rocky mountains}\end{tabular} \\
  \begin{tabular}[t]{@{}c@{}}\includegraphics[width=0.196\textwidth]{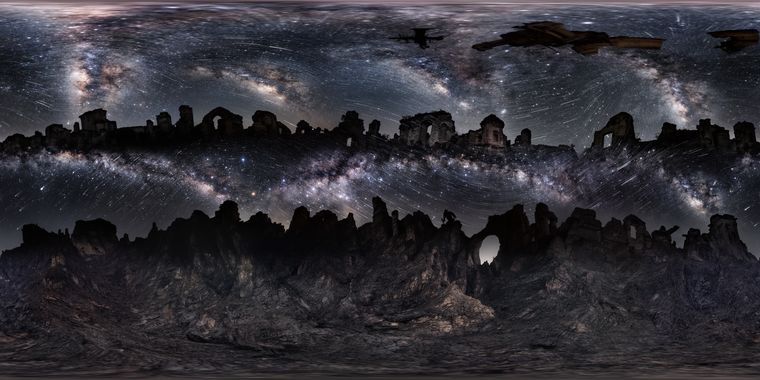}\\[-1pt]{\tiny Rocky mountains, stars}\end{tabular} & \begin{tabular}[t]{@{}c@{}}\includegraphics[width=0.196\textwidth]{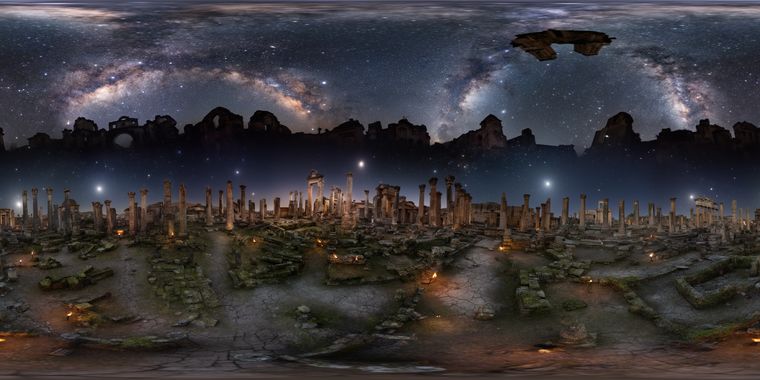}\\[-1pt]{\tiny Ruins at night}\end{tabular} & \begin{tabular}[t]{@{}c@{}}\includegraphics[width=0.196\textwidth]{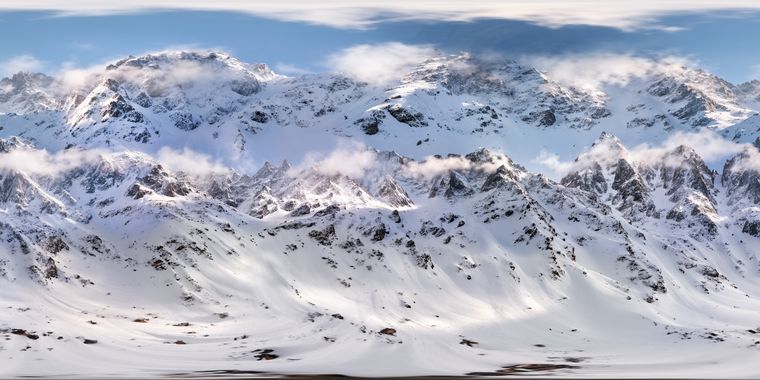}\\[-1pt]{\tiny Snowy mountains}\end{tabular} & \begin{tabular}[t]{@{}c@{}}\includegraphics[width=0.196\textwidth]{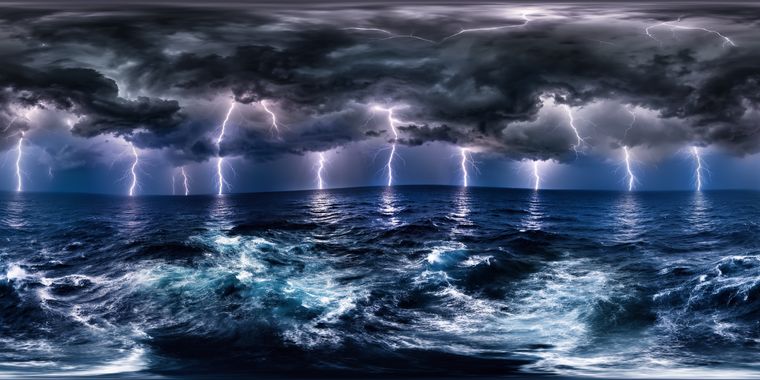}\\[-1pt]{\tiny Storm over the ocean}\end{tabular} & \begin{tabular}[t]{@{}c@{}}\includegraphics[width=0.196\textwidth]{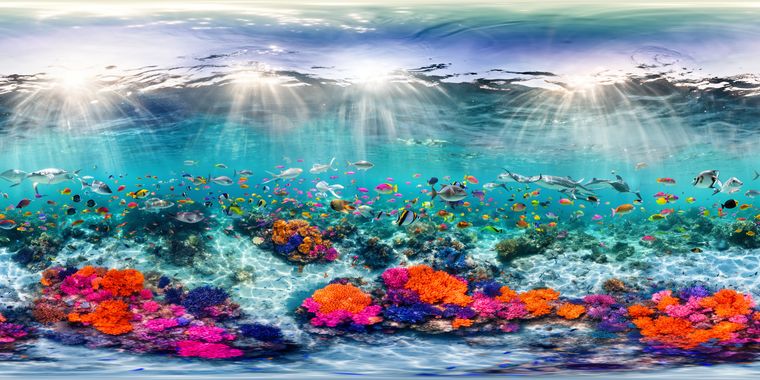}\\[-1pt]{\tiny Underwater}\end{tabular}
  \end{tabular}
  \caption{\method{} on the 20 prompt sets of SphereDiff \citep{park2026spherediff}, which describe the sphere band by band, from the zenith to the nadir, on FLUX.1 (top) and FLUX.2 (bottom), without selection.
    In three sets (city, forest, lavender field), the prompt of the band below the horizon repeats the prompt of the horizon; the views of that band do not reach the horizon in our rig and can draw one of their own, as in the lavender field.}
  \label{fig:bands}
\end{figure}

With seed $0$: every method on the prompts of \cref{sec:experiments}, on FLUX.1 and FLUX.2 (\cref{fig:comparison_flux1,fig:comparison_flux2}), the poles on FLUX.1 (\cref{fig:poles_flux1}), and \method{} on SphereDiff's 20 per-band prompt sets, without selection (\cref{fig:bands}).

\end{document}